\documentclass[10pt,twocolumn,letterpaper]{article}

\usepackage[pagenumbers]{cvpr}

\usepackage{cuted}    %
\usepackage{currfile} %
\usepackage{caption}  %
\usepackage{needspace}
\usepackage{afterpage}

\usepackage{amsmath,amssymb}
\usepackage{bm}
\usepackage{array}
\usepackage{booktabs}
\usepackage{pifont}
\usepackage{colortbl}
\usepackage{multirow}
\usepackage{makecell}
\usepackage{xspace}
\usepackage{enumitem}
\usepackage{tikz}
\usetikzlibrary{arrows.meta,positioning,fit,calc,shapes.geometric,backgrounds}
\usepackage{pgfplots}
\pgfplotsset{compat=1.17}

\newcommand{\ours}{BEEP\xspace}                  %
\newcommand{\oursfull}{\textbf{B}elief over \textbf{E}ntities for \textbf{E}mbodied Spatial \textbf{P}erception}  %
\newcommand{\bench}{BEEP-Bench\xspace}           %

\newcommand{\rcal}{r_{95}}

\DeclareMathOperator*{\argmax}{arg\,max}

\definecolor{statecol}{HTML}{A23BB5}
\definecolor{actcol}{HTML}{E0561F}
\definecolor{figblue}{HTML}{1A73E8}
\definecolor{figsoft}{HTML}{F3F7FE}
\definecolor{figgrid}{HTML}{E8EAED}
\definecolor{figline}{HTML}{9AA0A6}
\definecolor{figink}{HTML}{202124}
\definecolor{figgrey}{HTML}{5F6368}
\definecolor{inkcol}{HTML}{14213D}
\definecolor{mutedcol}{HTML}{6B7385}
\definecolor{seencol}{HTML}{2E6FB0}
\definecolor{unseencol}{HTML}{C8601A}

\newif\ifdraft
\draftfalse
\ifdraft

  \newcommand{\TODO}[1]{\textbf{\color{red}[TODO: #1]}}
\else

  \newcommand{\TODO}[1]{}
\fi

\newcommand{\best}[1]{\textbf{#1}}
\newcommand{\second}[1]{\underline{#1}}
\newcommand{\muted}[1]{\textcolor{mutedcol}{#1}}

\definecolor{dropcol}{HTML}{C5221F}
\definecolor{rowshade}{HTML}{EEF0F3}
\newcommand{\drop}[1]{\,\textcolor{dropcol}{\scriptsize$\downarrow$#1}}
\definecolor{gaincol}{HTML}{1E8E3E}
\newcommand{\cmark}{\textcolor{gaincol}{\ding{51}}}
\newcommand{\xmark}{\textcolor{dropcol}{\ding{55}}}
\newcommand{\incr}[1]{\,\textcolor{gaincol}{\scriptsize$+$#1}}
\newcommand{\decr}[1]{\,\textcolor{dropcol}{\scriptsize$-$#1}}
\definecolor{colorFst}{HTML}{F59194}
\definecolor{colorSnd}{HTML}{FAC791}

\newcommand{\tok}[1]{\texttt{<#1>}}
\usepackage{algorithm}
\usepackage{algpseudocode}
\usepackage{placeins}  %
\usepackage{fontawesome5}
\newcommand{\beepicon}{\texorpdfstring{\raisebox{-0.12em}{\includegraphics[height=0.95em]{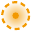}}}{}}

\definecolor{cvprblue}{rgb}{0.21,0.49,0.74}
\usepackage[pagebackref,breaklinks,colorlinks,allcolors=cvprblue]{hyperref}

\def\confName{CVPR}
\def\confYear{2027}

\title{Follow the BEEP~\beepicon:\\
\textbf{B}elief over \textbf{E}ntities for \textbf{E}mbodied Spatial \textbf{P}erception}

\author{
Daniel Wang$^{1,2}$ \quad Lan Wang$^{2}$ \quad Yu-Jhe Li$^{2}$ \quad Ayush Jain$^{2,3}$ \quad Phillip Lee$^{2,4}$ \quad Ruxiao Duan$^{1,2}$\\
Patrick Rim$^{1}$ \quad Jui-Hsin Lai$^{2}$ \quad Leonidas Guibas$^{2}$ \quad Alex Wong$^{1}$ \quad Ming-Hsuan Yang$^{2}$\\[0.5em]
$^{1}$Yale University \qquad $^{2}$Google \qquad $^{3}$Carnegie Mellon University \qquad $^{4}$KAIST
}

\begin{document}
\maketitle
\afterpage{\begin{figure}[t]
  \centering
  \includegraphics[width=\linewidth]{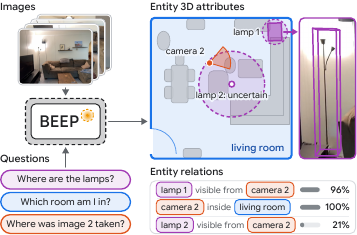}
  \vspace{-1.4em}
  \caption{\textbf{\ours} predicts the estimated belief of 3D scene entities.}
  \label{fig:teaser}
  \vspace{-0.8em}
\end{figure}
}
\begin{abstract}
We introduce \ours (\oursfull), a spatial model that predicts the state of a scene as a belief over its entities directly from RGB views.
Given a query that specifies sets of objects, rooms or cameras, \ours estimates metric 3D attribute distributions of every matching entity, such as the position, size and orientation of an object, including entities that the views show only in part or not at all.
A frozen vision-language model (VLM) agent uses this belief as its single interface for spatial reasoning and active exploration, and the distribution spreads quantify estimation uncertainty, telling it where to look and when to stop.
Trained on 3D annotations alone, \ours leads twelve of thirteen benchmarks of passive spatial question answering, 3D grounding from unposed RGB, and active embodied question answering and goal navigation, including our new \bench, and improves on the best prior method by $8.1$ points on ReVSI, $5.5$ on Multi3DRefer and $24.9$ on \bench.
\end{abstract}

\needspace{5\baselineskip}
\section{Introduction}
\label{sec:intro}

Embodied spatial perception~\cite{majumdar2024openeqa} is the ability of an agent to tell where things are, how large they are, and how they relate to each other in 3D from the views it has, whether the views are given (passive) or gathered by the agent itself (active).
It is crucial for applications such as robotics and is now routinely benchmarked on methods built from vision-language models (VLMs)~\cite{yang2025thinkinginspace,zhang2026revsi,chen2020scanrefer,majumdar2024openeqa}, for which the metric 3D structure of a scene remains challenging.

The most intuitive way to address this is directly fine-tuning a VLM end-to-end on spatial tasks~\cite{chen2024spatialvlm,zhang2025spar,li2026geothinker,zhang2026spatialstack,zhang2025uninavid,zhu2025mtu3d}, but with spatial data of limited scale the models risk overfitting~\cite{zhang2026revsi,brown2026testset,ma2026real3dqa} and catastrophic forgetting~\cite{zhai2024forgetting,fan2026vlm3r,driess2025knowledge}.
As a popular alternative, agentic approaches keep the VLM frozen and invoke specialized perception models as tools~\cite{gupta2023visprog,suris2023vipergpt,marsili2025vadar,cho2026spatialclaw}.
However, the capability of such an agent is bounded by the context that its tools provide.

Spatial questions are about entities: the objects, rooms and cameras of a scene.
Today the agent gets them in one of three ways: it composes them itself from per-pixel tools for masks, depth and points~\cite{marsili2025vadar,chen2026spacetools,cho2026spatialclaw}; a mapping pipeline detects objects in each view and lifts them into an object map or a scene graph~\cite{gu2024conceptgraphs,hughes2022hydra,saxena2025grapheqa,yang2025threedmem}; or a trained model writes the observed objects as 3D boxes~\cite{avetisyan2024scenescript,mao2025spatiallm,chen2026gsreasoner}.
All three build an entity from a representation that corresponds directly to the pixels showing its surface.
Yet much of a scene has never been in the agent's line of sight, and for that part these methods hold nothing: the occluded sections of an entity are not represented, nor is an entity that is entirely out of sight.
An agent that relies on them therefore has 3D estimates only for what it has already seen.

Classical formulations of embodied agency impose no such restriction.
Under partial observability, an agent maintains a belief: a probability distribution over the full state of the world, observed or unobserved, conditioned on its history~\cite{astrom1965optimal,kaelbling1998pomdp}.
Historically, however, computing this belief required recursive Bayesian updates over a pre-specified state space using a hand-crafted sensor model.
In 3D vision, feed-forward reconstruction has recently shown that scene geometry, once recovered via triangulation and bundle adjustment~\cite{hartley2004multiview,snavely2006phototourism,schoenberger2016sfm}, can instead be predicted directly from images~\cite{wang2024dust3r,wang2025vggt,wang2026vggtomega}.
We ask whether the same shift is possible for belief estimation: \emph{can a single trained model predict a belief over the entities of a scene directly from RGB views, without being limited to what the views show?}

To this end, we propose \ours (\oursfull), a single spatial model that predicts a belief over scene entities directly from RGB views based on a VLM backbone with feed-forward 3D features without external detection, tracking, or mapping pipelines.
Given an open-vocabulary query, \ours estimates matching objects, rooms, and cameras, predicting each entity's metric 3D attributes as probability distributions, whose spread directly captures estimation uncertainty, alongside pairwise relations.
Architecturally, \ours decodes each entity as a compact token sequence, generating its name as text for open-vocabulary semantics while regressing attribute distributions from latent features.
Trained by maximizing the log-likelihood of ground-truth 3D annotations across all scene entities, this belief naturally extends beyond visible surfaces, inferring plausible placements for occluded or unseen entities with wider distributions.

\begin{figure*}[t]
  \centering
  \includegraphics[width=\linewidth]{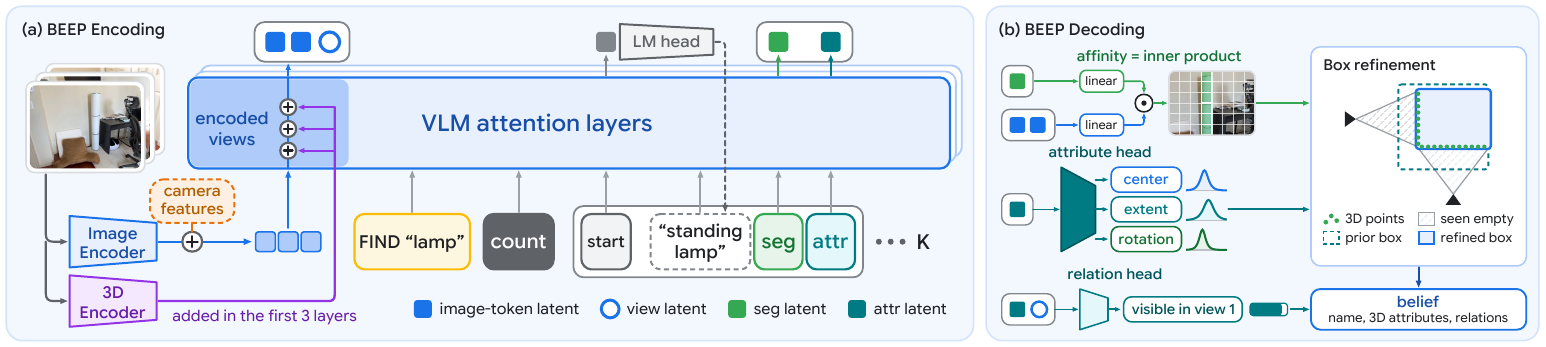}
  \vspace{-0.6em}
  \caption{\textbf{\ours overview.} (a)~Encoding: the views are encoded once, and a query and the tokens of $K$ entities (one shown) are appended, giving the entity latents $z_k$. (b)~Decoding: the \tok{seg} latent's inner product with each image-token latent gives the affinity, heads give attribute distributions and relation probabilities, and box refinement (Eq.~\eqref{eq:map_align}) updates the 3D box of the belief $\hat{\mathbf{e}}_k$ (illustrative values).}
  \label{fig:otp_heads}
  \label{fig:tokens}
  \vspace{-0.8em}
\end{figure*}

Because training uses no question-answer pairs, \ours pairs directly with a frozen VLM agent for downstream tasks without task-specific overfitting or forgetting.
The agent uses \ours as its only learned perception tool for passive QA, 3D grounding and active QA.
It receives the quantities that a question asks about without composing them, and their uncertainties tell it how far to trust each estimate, where to look next and when to stop.
Our contributions are:
\begin{itemize}[leftmargin=1.2em, itemsep=1pt, topsep=2pt]
  \item We introduce \ours, a spatial model that predicts a belief over the observed and unobserved entities of a scene directly from RGB views, with names decoded as text and attributes as distributions from regression heads, trained on 3D annotations alone (Fig.~\ref{fig:tokens}).
  \item We formulate embodied spatial perception as estimating this belief, which one frozen agent uses as its single interface for passive QA, 3D grounding and active QA.
  \item We design \bench, a benchmark for the active setting in which the agent has to search the scene before it can answer a metric or relational 3D question, and achieve state-of-the-art results in all three settings.
\end{itemize}

\section{Related Work}
\label{sec:related}

\noindent\textbf{Spatial reasoning with VLMs.}
Most spatial QA methods adapt a VLM on question-answer pairs, through fine-tuning on synthetic or scan-derived QA data~\cite{chen2024spatialvlm,cheng2024spatialrgpt,zhang2025spar,yang2026cambrians}, by injecting multi-view 3D features into its visual tokens~\cite{zheng2025vgllm,fan2026vlm3r,li2026geothinker,zhang2026spatialstack}, or by supervising layouts, cognitive maps or 3D boxes as chain-of-thought prefixes~\cite{wang2026mindcube,chen2026gsreasoner}, which leaves them sensitive to shifts in phrasing or reference frame~\cite{zhang2026revsi,brown2026testset}.
In the active setting, training-free methods pair a frozen VLM agent with frontier exploration~\cite{yokoyama2024vlfm,zhang2026fasteqa}, snapshot or scene-graph memory~\cite{yang2025threedmem,saxena2025grapheqa} or predict-then-correct planning~\cite{yuan2026predeqa}, and learned methods train navigation policies~\cite{zhang2025uninavid,zhu2025mtu3d,wang2026lmee}.
Their benchmarks~\cite{majumdar2024openeqa,ren2024exploreeqa,jiang2025expressbench} mainly test 2D recognition, motivating recent spatial active benchmarks~\cite{wei2026s3bench,hong2026esibench,sakamoto2026e3vs}.

\noindent\textbf{Scene state and uncertainty.}
Agents compose the state of a scene from per-pixel tools~\cite{gupta2023visprog,suris2023vipergpt,marsili2025vadar,cho2026spatialclaw}, mapping pipelines lift the detections of each view into object maps or scene graphs~\cite{gu2024conceptgraphs,hughes2022hydra}, and single models predict objects as structured language or box tokens~\cite{avetisyan2024scenescript,mao2025spatiallm,zhu2025llava3d,lazarow2025cubify} or regress them from a fixed set of queries~\cite{carion2020detr,misra2021threedetr}, mostly from point clouds or posed depth, with one value per observed object.
Uncertainty is predicted for reconstructed pixels~\cite{wang2024dust3r,wang2025vggt}, for 2D masks~\cite{kaiser2025uncertainsam,zhou2026ruac} and for observed 3D structure~\cite{detone2026boxer,ali2026psg}, and 3D-Belief~\cite{yin2026threedbelief} samples generative 3D completions.
Token likelihoods and verbalized confidence of VLMs are poorly calibrated~\cite{kadavath2022know,tian2023just,xiong2024can,wang2026vlmuqbench}, semantic entropy needs several samples~\cite{kuhn2023semantic,farquhar2024detecting}, and such scores decide when a robot asks, stops or looks again~\cite{ren2023knowno,ren2024exploreeqa,yuan2026ups,choi2026scale}.
Perception uncertainty informs the planner in object navigation~\cite{prasanna2024perceptionmatters,ko2024care}, and rarely a VLM agent.
Building on heteroscedastic regression~\cite{nix1994meanvariance,kendall2017uncertainties,seitzer2022betanll}, the belief state of partially observable decision processes~\cite{astrom1965optimal,kaelbling1998pomdp} and active perception~\cite{bajcsy1988active,wandzel2019oopomdp,zheng2021multires}, \ours predicts uncertainty at the level of 3D entities, observed or not.

\section{Method}
\label{sec:method}

We define the inputs, the entities and the beliefs of \ours (Sec.~\ref{sec:belief}), its architecture (Sec.~\ref{sec:arch}), how the belief is used in the agent loop (Sec.~\ref{sec:reading}), and its training configurations (Sec.~\ref{sec:training}). Implementation details are given in Appendix~\ref{sec:supp_belief}.

\subsection{Entity Belief Formulation}
\label{sec:belief}

\noindent\textbf{Inputs.}
The input is a sequence of RGB views $h_t = (I_1, \dots, I_t)$, optionally provided with camera parameters. If not provided, \ours jointly estimates the camera parameters as part of the scene's entities.
A \emph{query} $\mathcal{Q}$ is a set of specifications. Each specification $\mathbf{s} = (\mathbf{w}, K)$ consists of a sequence of text tokens $\mathbf{w}$ that specifies a set of entities $\mathbf{e}$, \textit{e.g.,} \texttt{FIND(lamp)} for all lamps inside the scene, or \texttt{ROOM()} for these rooms, while $K$ denotes the number of entities to be estimated.

\noindent\textbf{Entities.}
We define an \emph{entity} $\mathbf{e} = (\mathbf{y}, \mathbf{a})$, where each entity corresponds to an object, a room, or a camera in the scene. Here, $\mathbf{y}$ is the name of the entity in text tokens and $\mathbf{a}$ denotes its 3D attributes defined in the metric from the first gravity-aligned frame. The attributes of an object are its 3D bounding box $\mathbf{b} \in \mathbb{R}^{7}$, representing its center, log extent, and yaw, those of a room are its floor center, area and orientation, and those of a camera are its position, heading, pitch, roll and focal length.
Additionally, a \emph{relation} $r_{k,m} \in \{0, 1\}$ states whether a spatial predicate holds between two entities $\mathbf{e}_k$ and $\mathbf{e}_m$, such as an object lying inside a room or being visible in the view of a camera.
Entities, attributes and relations are true quantities of the scene, which \ours estimates.

\noindent\textbf{Belief.}
For a specification $\mathbf{s} = (\mathbf{w}, K)$, the \emph{belief} of \ours is the output of a learned model $f_\theta$ on the views so far, a count distribution and $K$ entity beliefs:
\begin{equation}
  \begin{aligned}
  f_\theta &: (h_t, \mathbf{s}) \mapsto \bigl(\bm{\eta},\, \{\hat{\mathbf{e}}_k\}_{k=1}^{K}\bigr),\\
  \hat{\mathbf{e}}_k &= \bigl(\hat{\mathbf{y}}_k,\, \bm{\phi}_k,\, \{\rho_{k,m}\}_{m}\bigr).
  \end{aligned}
\label{eq:model}
\end{equation}
The parameters $\bm{\eta}$ give a distribution $p(N;\, \bm{\eta})$ over the unknown number $N \in \mathbb{N}_0$ of entities that satisfy the specification. Each entity belief $\hat{\mathbf{e}}_k$ estimates one of these entities: it consists of the predicted name $\hat{\mathbf{y}}_k$, the parameters $\bm{\phi}_k$ of a distribution over the true attributes $\mathbf{a}_k$, and the probability $\rho_{k,m} \in [0, 1]$ of each true relation $r_{k,m}$ to another entity $\mathbf{e}_m$ of the query.

Given the views and the specification, we model attributes and relations as conditionally independent. Each attribute follows a Student's $t$-distribution, $a_{k,j} \sim t_{\nu_j}(\mu_{k,j}, \sigma_{k,j})$, whose location $\mu_{k,j}$ is the estimate and whose scale $\sigma_{k,j}$ is its uncertainty. \ours predicts only $\mu_{k,j}$ and $\sigma_{k,j}$ for each entity; the degrees of freedom $\nu_j$ are not predicted but learned as one parameter per attribute, which keeps the likelihood a well-defined training objective. Together they form $\bm{\phi}_{k,j} = (\mu_{k,j}, \sigma_{k,j}, \nu_j)$. For the yaw, the density is wrapped onto the circle with the period of the entity's symmetry. Each relation $r_{k,m}$ is binary and follows a Bernoulli distribution with parameter $\rho_{k,m}$. The count distribution $p(N;\, \bm{\eta})$ is a Bernoulli on $N > 0$ and a Student's $t$ on $\log N$, binned to the integers (Appendix~\ref{sec:supp_densities}).

\subsection{Model Architecture}
\label{sec:arch}

\begin{table*}[t]
  \centering
  \caption{\textbf{Active embodied QA and goal navigation.} All methods use the same agent (Qwen3.8-27B), except $\dagger$, which answers with its own 7B VLM. Corr.: correctness of each benchmark (\%); $C^{*}$: accuracy without the visibility weight; SR: goals reached (\%); SPL and $E_{\text{path}}$: path-weighted scores; Views: mean per episode (per goal on GOAT-Bench). Best in bold, second underlined.}
  \vspace{-0.5em}
  \footnotesize
  \setlength{\tabcolsep}{5.4pt}
  \resizebox{\linewidth}{!}{\begin{tabular}{@{}l ccc ccc ccc cccc ccc@{}}
\toprule
& \multicolumn{3}{c}{\textbf{\bench} ($1{,}101$)} & \multicolumn{3}{c}{\textbf{ReVSI-Active} ($932$)} & \multicolumn{3}{c}{\textbf{A-EQA} ($184$)} & \multicolumn{4}{c}{\textbf{EXPRESS-Bench} ($2{,}044$)} & \multicolumn{3}{c}{\textbf{GOAT-Bench} ($2{,}669$)} \\
\cmidrule(lr){2-4}\cmidrule(lr){5-7}\cmidrule(lr){8-10}\cmidrule(lr){11-14}\cmidrule(l){15-17}
\textbf{Method} & Corr. & SPL & Views${\downarrow}$ & Corr. & SPL & Views${\downarrow}$ & Corr. & SPL & Views${\downarrow}$ & Corr. & $C^{*}$ & $E_{\text{path}}$ & Views${\downarrow}$ & SR & SPL & Views${\downarrow}$ \\
\midrule
MemoryExplorer$^{\dagger}$~\cite{wang2026lmee} & 30.5 & 25.8 & 42.2 & 22.5 & 22.5 & 23.6 & 34.5 & 30.5 & 45.7 & 28.9 & 35.3 & 17.3 & 46.3 & 32.8 & 20.4 & 25.3 \\
EUC~\cite{ren2024exploreeqa} & 38.1 & 19.8 & 18.5 & 30.3 & 29.5 & \best{8.8} & 42.1 & 27.9 & 19.2 & 39.3 & 47.1 & 14.4 & 21.1 & 33.2 & 15.6 & 14.1 \\
3D-Mem~\cite{yang2025threedmem} & 37.9 & 37.1 & 20.0 & 45.5 & 45.5 & 12.7 & 47.4 & 47.1 & 17.5 & 35.5 & 44.6 & 34.9 & 21.1 & 52.5 & 37.4 & 20.9 \\
Pred-EQA~\cite{yuan2026predeqa} & 39.0 & 37.4 & 27.6 & 44.0 & 44.0 & 16.1 & 54.3 & 54.3 & 23.0 & 47.7 & 58.7 & 46.0 & 26.7 & 38.1 & 24.7 & 25.1 \\
\midrule
Ours & \best{63.9} & \best{53.1} & \best{14.8} & \second{67.4} & \second{67.4} & \second{10.6} & \second{58.0} & \second{56.0} & \best{14.0} & \second{59.2} & \second{63.9} & \second{48.3} & \best{16.3} & \second{70.3} & \best{54.0} & \best{4.0} \\
Ours (RGB only) & \second{62.3} & \second{50.9} & \second{15.6} & \best{70.3} & \best{70.3} & 11.1 & \best{59.8} & \best{58.3} & \second{14.1} & \best{59.5} & \best{64.3} & \best{48.6} & \second{17.3} & \best{70.6} & \second{51.8} & \second{4.9} \\
\bottomrule
\end{tabular}
}
  \label{tab:active}
  \vspace{-0.6em}
\end{table*}

We instantiate the model described in Sec.~\ref{sec:belief} with a VLM backbone, Qwen3.5-4B~\cite{qwen2026qwen35}. The backbone's attention layers encode the input views $h_t$ and a query into the entity latents $z_k$ (Fig.~\ref{fig:tokens}a), while the lightweight decoders turn them into beliefs (Fig.~\ref{fig:tokens}b).
For clarity, we describe the encoding and decoding for object entities; rooms and cameras are handled analogously, with the details in Appendices~\ref{sec:object_pipeline} and~\ref{sec:supp_decoding}.

\noindent\textbf{Encoding.}
We first employ the frozen vision encoder of the VLM to encode the patch features from each view $I_v$, and add Pl\"ucker ray embeddings~\cite{sitzmann2021lfn} when camera poses are given. Following SpatialStack~\cite{zhang2026spatialstack}, we add the frozen features of VGGT-Omega~\cite{wang2025vggt,wang2026vggtomega} to the first 3 layers of attention for the image tokens. The views are encoded once, which yields the image-token states $\{v_n\}$ and one latent per view.
The tokens $\mathbf{w}$ of each specification, \textit{e.g.,} \texttt{FIND(lamp)}, are appended on their own after the views, followed by a \tok{count} token, whose last-layer feature is $z^{\text{cnt}}$. Following that, $K$ token sequences are further appended one after another, each representing one entity that satisfies the specification. Each sequence consists of a \tok{start} token, the name of the entity as text tokens, a \tok{seg} token~\cite{lai2024lisa}, an \tok{attr} token and an \tok{end} token. The name $\hat{\mathbf{y}}_k$ is the only part that is generated: after \tok{start}, the language model head of the VLM writes it token by token, as in ordinary text generation. All other tokens are placed deterministically, and the last-layer features of the \tok{seg} and \tok{attr} tokens form the entity latent $z_k = (z_k^{\text{seg}}, z_k^{\text{attr}})$.

\noindent\textbf{Decoding.}
\ours uses lightweight decoder heads that turn the latents into the remaining parts of the beliefs of Sec.~\ref{sec:belief}:
\begin{equation}
  \scalebox{0.84}{$\bm{\phi}_k = g_{\text{attr}}(z_k^{\text{attr}}),\; \bm{\eta} = g_{\text{cnt}}(z^{\text{cnt}}),\; \rho_{k,m} = g_{\text{rel}}(z_k^{\text{attr}}, z_m^{\text{attr}}).$}
\label{eq:decoders}
\end{equation}
The attribute decoder $g_{\text{attr}}$ gives the location and scale of the distribution over each of the entity's own attributes (Sec.~\ref{sec:belief}), and the relation decoder $g_{\text{rel}}$ reads two latents: $z_k^{\text{attr}}$ and $z_m^{\text{attr}}$, and gives the parameter $\rho_{k,m}$ of their relation.
The count decoder $g_{\text{cnt}}$ then gives the parameters $\bm{\eta}$ of the distribution over the number $N$ from $z^{\text{cnt}}$.

\noindent\textbf{Box refinement.}
Regressing each box from a single latent suffices for question answering, but 3D grounding, which is scored by IoU, benefits from geometric alignment (Sec.~\ref{sec:exp_arch}). At inference, \ours therefore refines the box $\mathbf{b}_k$ of every decoded object to its maximum a posteriori estimate,
\begin{equation}
  \hat{\mathbf{b}}_k = \argmax_{\mathbf{b}}\; \log p_k(\mathbf{b}) + \mathcal{J}_k(\mathbf{b}),
  \label{eq:map_align}
\end{equation}
with L-BFGS~\cite{liu1989lbfgs} from the decoder's estimate. Here $p_k(\mathbf{b})$ is the Student's $t$ prior that the decoder predicts, and the log-likelihood $\mathcal{J}_k(\mathbf{b})$ rewards a box that contains the 3D points of the image tokens matched to the entity and penalizes one that reaches into observed free space. The points come from the depth of the 3D encoder, and a point is matched by the regressed box and by its affinity, the inner product of the linearly projected $z_k^{\text{seg}}$ and image-token state $v_n$. The refinement updates only the estimate of the box and keeps the decoder's uncertainty $\sigma$. The full objective is given in Appendix~\ref{sec:app_fnc2}.

\subsection{Inference in the Agent Loop}
\label{sec:reading}
\begin{figure}[t]
  \centering
  \includegraphics[width=\linewidth]{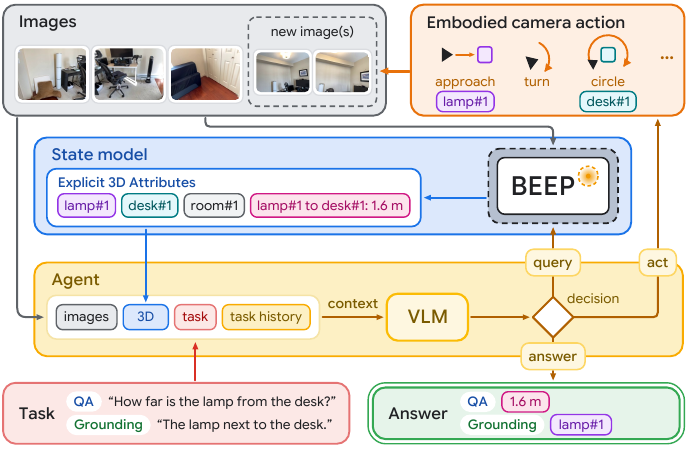}
  \vspace{-1.4em}
  \caption{\textbf{Agent loop.} The agent, a frozen VLM, uses \ours as its state model and at every step queries it, acts or answers (all values are illustrative).}
  \label{fig:agent_loop}
  \vspace{-0.8em}
\end{figure}

We design a simple agentic framework that uses \ours as the scene state model: a frozen VLM acts as the agent and queries \ours through tool calls (Fig.~\ref{fig:agent_loop}).
The agent's context holds the task, the views and the replies of \ours, and at every step the agent takes one of three actions.
It can query \ours with new specifications. \ours replies in text with the count and $K$ entity beliefs, each giving the estimated 3D attributes of an entity with their uncertainty $\sigma$ and its relations, where $K$ is always the $50$th percentile of the predicted count distribution. Helper functions compute derived quantities, such as the distance between two objects.
In active tasks, it can move the camera: walk up to or around an entity that \ours returned, step in a direction, turn, or look around. The new views are added to the input, and \ours updates its beliefs.
Finally, it can answer, in words or by selecting an entity.
When the views come without camera poses, the position and heading of each view are those of the camera entities of \ours, with their uncertainty. The tool-call schema, the camera moves and the agent settings are listed in Appendix~\ref{sec:supp_loop}.

\subsection{Training Data and Objective}
\label{sec:training}

\noindent\textbf{Data.}
\ours is trained on $642$k multi-view sequences of $1$ to $64$ views from the simulated houses of MolmoSpaces~\cite{kim2026molmospaces,deitke2022procthor}, real RGB-D scans (ScanNet~\cite{dai2017scannet}, ScanNet++~\cite{yeshwanth2023scannetpp}, CA-1M~\cite{lazarow2025cubify}, MultiScan~\cite{mao2022multiscan}) and 3DGS~\cite{kerbl20233dgs} reconstructions. Camera poses are given for half of the sequences, so one model serves posed and unposed inputs. No training sequence shares a scene with any benchmark we evaluate on.
All targets come from the 3D annotations of the scene. For each specification, they are the count and every matching entity with its name, box, image mask and relations. Each query matches with true targets inside the entire scene. Appendix~\ref{sec:supp_data} describes the data sources, their construction and the sampling of specifications.

\noindent\textbf{Objective.}
Each specification is trained with teacher forcing on its ground-truth entity sequence, with $K$ set to the true count $N$, and ground-truth entities that share a name are matched to the decoded ones by Hungarian matching~\cite{kuhn1955hungarian}.
The loss of a specification sums one term per decoded quantity,
\begin{equation}
  \mathcal{L}_{\mathbf{s}} = \mathcal{L}_{\text{count}} + \sum_{k=1}^{K} \bigl[\mathcal{L}^{k}_{\text{name}} + \mathcal{L}^{k}_{\text{seg}} + \mathcal{L}^{k}_{\text{attr}}\bigr] + \sum_{k, m} \mathcal{L}^{km}_{\text{rel}}.
  \label{eq:loss}
\end{equation}
$\mathcal{L}_{\text{count}}$ is the negative log-likelihood (NLL) of the true count, $\mathcal{L}^{k}_{\text{name}}$ the cross-entropy of the name tokens, $\mathcal{L}^{k}_{\text{seg}}$ a mask loss between the affinities of the \tok{seg} token and the image mask of the entity, $\mathcal{L}^{k}_{\text{attr}}$ the NLL of the entity's attributes, and $\mathcal{L}^{km}_{\text{rel}}$ the NLL of the true relation. The terms are weighted, and further terms supervise the cameras, the frame and the image-token features (Appendix~\ref{sec:app_loss}).
We train for one epoch from the pretrained VLM: its vision encoder and VGGT-Omega stay frozen, and the language model is fine-tuned in full together with the decoders and the 3D fusion layers (Appendix~\ref{sec:app_optim}).

\section{Experiments}
\label{sec:exp}

We evaluate \ours in three settings: active embodied QA, where the belief guides the search of the agent (Sec.~\ref{sec:exp_active}), passive spatial QA, where it is all that the agent receives beyond the given views (Sec.~\ref{sec:exp_passive}), and 3D grounding, where its boxes are scored directly (Sec.~\ref{sec:exp_state}).
We then analyze its uncertainty (Sec.~\ref{sec:exp_unc}) and ablate its design (Sec.~\ref{sec:exp_arch}).
\ours is trained on no benchmark data, and in all experiments the agent is one frozen VLM, Qwen3.8-27B~\cite{qwen2026qwen38} with thinking enabled, in a single configuration.
Wherever camera poses are not given, the cameras are those that \ours predicts. Further qualitative examples and failure cases are shown in Appendix~\ref{sec:gallery}.

\subsection{Active Embodied Tasks}
\label{sec:exp_active}

\begin{figure*}[t]
  \centering
  \includegraphics[width=\linewidth]{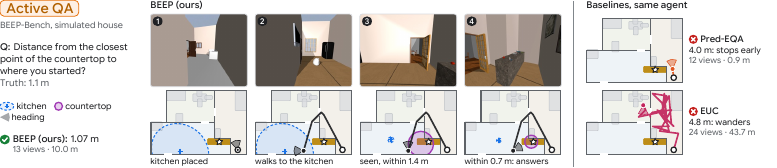}\par
  \vspace{0.15em}{\color{black!40}\hrule height 0.5pt}\vspace{0.35em}
  \includegraphics[width=\linewidth]{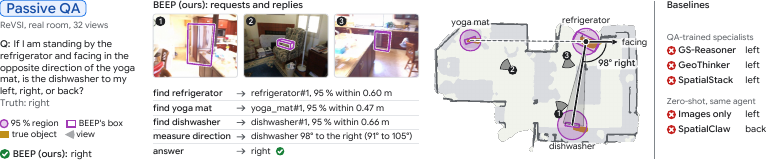}\par
  \vspace{0.15em}{\color{black!40}\hrule height 0.5pt}\vspace{0.35em}
  \includegraphics[width=\linewidth]{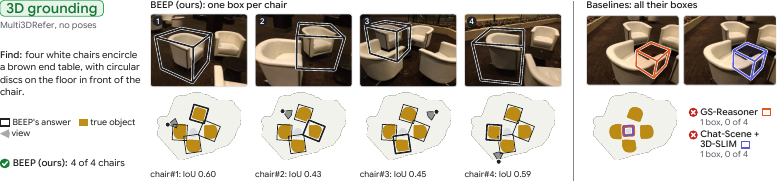}
  \vspace{-1.6em}
  \caption{\textbf{Qualitative examples.} Top: \ours places the kitchen (blue) before any view shows it, and its $95\%$ region of the countertop (purple) tightens as the agent approaches the target. Middle: the agent answers from the direction that \ours returns with its range while four of the five baselines answer the opposite. Bottom: \ours returns one box per chair, whereas the baselines return a single box.}
  \label{fig:qual}
  \vspace{-0.8em}
\end{figure*}

\noindent\textbf{\bench.}
To measure scene-wide search for questions that require explicit 3D knowledge, we build \bench, which complements recent spatial active benchmarks~\cite{wei2026s3bench,hong2026esibench,sakamoto2026e3vs}.
Its $1{,}101$ questions cover the seven question families of ReVSI~\cite{zhang2026revsi} and relative size, and are generated from the 3D annotations of $269$ simulated multi-room houses of MolmoSpaces~\cite{kim2026molmospaces} and $66$ 3DGS reconstructions of ScanNet++~\cite{yeshwanth2023scannetpp} scenes, none of which is used in training.
Each question starts from a view that shows none of the objects it needs, and is graded into six levels by the shortest walk that brings all of them into view.
The agent is given the question and the start view and answers with an option or a number, scored by ReVSI's rule (exact match for options, mean relative accuracy for numbers). Appendix~\ref{sec:supp_bench_build} describes its construction.

\noindent\textbf{Settings.}
Besides \bench, we evaluate on A-EQA~\cite{majumdar2024openeqa}, EXPRESS-Bench~\cite{jiang2025expressbench}, and the goal-oriented navigation benchmark GOAT-Bench~\cite{khanna2024goatbench}. We also introduce ReVSI-Active, which poses the $932$ ReVSI~\cite{zhang2026revsi} questions on ScanNet++ scenes as the same task with the same metric: the agent is given only the first view and pose and moves through a 3DGS reconstruction of the scene (Appendix~\ref{sec:supp_revsi_active}). 
We compare with the training-free EQA baselines EUC~\cite{ren2024exploreeqa}, 3D-Mem~\cite{yang2025threedmem} and Pred-EQA~\cite{yuan2026predeqa}, run with the same agent as \ours, and with MemoryExplorer~\cite{wang2026lmee}, a trained explorer that answers with its own 7B VLM.
The baselines receive the simulator's poses and depth, as in their original design; we run \ours with the simulator poses (Ours) and with the cameras it estimates itself (Ours, RGB only).
We report the correctness metric of each benchmark (Gemini~3.5 Flash judges A-EQA and EXPRESS-Bench) and its path-weighted form SPL~\cite{anderson2018evaluation}. The evaluation data, the baseline protocol and the judge are detailed in Appendices~\ref{sec:supp_evaldata}--\ref{sec:supp_express_judge}.

\noindent\textbf{Results.}
\ours achieves the highest correctness and the highest SPL on all five benchmarks (Table~\ref{tab:active}), with fewer views than any baseline on four of them.
\ours's belief states which of the objects a question needs are settled and which are still to be found, so the agent moves only toward what is missing and answers once nothing is.
In Fig.~\ref{fig:qual} (top), \ours places the kitchen before any view shows it, and the agent walks there and answers once the region of the countertop has tightened, whereas Pred-EQA stops within a meter of its start and EUC wanders through the house.
From RGB only, \ours stays within $3$ points of its run with simulator poses and ahead of every baseline with GT camera pose, which shows \ours's estimation on camera poses is accurate during active exploration (Appendix~\ref{sec:supp_rgbonly}).
The lead is largest on \bench and ReVSI-Active, whose questions need explicit 3D: once the objects are found, a baseline still has to read their distance or size from pixels, whereas with \ours the agent receives each quantity with its uncertainty. Notably, on ReVSI-Active \ours scores above SpatialStack (Table~\ref{tab:passive}), the best QA-trained model, while using only one-third of the views on the same questions.
On GOAT-Bench, the belief keeps the entities seen during the earlier goals of an episode, so by directly approaching the goal entity, \ours reaches the most goals with a fifth of the new views of the best baseline. Appendix~\ref{sec:extended} adds published results and per-family breakdowns, and Appendix~\ref{sec:supp_active_budget} the scores within smaller view budgets.

\begin{table}[t]
  \centering
  \caption{\textbf{Quantitative results on passive benchmarks} without camera poses, by the metric of each benchmark (\%). ReVSI$_{932}$: the ReVSI questions that ReVSI-Active asks; VSI-D.: VSI-Debiased; MC-Alt: MindCube-Alt.}
  \vspace{-0.5em}
  \footnotesize
  \setlength{\tabcolsep}{2.4pt}
  \resizebox{\linewidth}{!}{%
  \begin{tabular}{@{}lccccccc@{}}
    \toprule
    \textbf{Method} & ReVSI & ReVSI$_{932}$ & VSI-D. & MindCube & MC-Alt & Real-3DQA & MMSI \\
    \midrule
    GS-Reasoner~\cite{chen2026gsreasoner} & 57.6 & 60.5 & 60.7 & 32.8 & 24.0 & 29.3 & 26.4 \\
    GeoThinker~\cite{li2026geothinker} & 54.3 & 61.4 & \second{66.6} & \best{93.7} & 61.7 & 16.9 & 30.4 \\
    SpatialStack~\cite{zhang2026spatialstack} & 54.0 & 62.3 & 60.7 & 39.3 & 44.5 & 33.3 & 27.7 \\
    SpatialClaw~\cite{cho2026spatialclaw} & \second{74.5} & \second{76.4} & 63.9 & 85.3 & \second{78.8} & \second{48.4} & \second{62.6} \\
    Ours & \best{82.6} & \best{84.4} & \best{71.7} & \second{86.4} & \best{81.7} & \best{53.7} & \best{64.2} \\
    \bottomrule
  \end{tabular}}
  \label{tab:passive}
  \vspace{-0.8em}
\end{table}

\subsection{Passive Spatial QA}
\label{sec:exp_passive}

\noindent\textbf{Settings.}
In passive QA the views are given and the agent has no camera action: it queries \ours for the entities that a question names and answers from their beliefs and relations.
We evaluate on ReVSI~\cite{zhang2026revsi}, VSI-Debiased~\cite{yang2025thinkinginspace,brown2026testset}, MindCube-Tiny~\cite{wang2026mindcube}, Real-3DQA~\cite{ma2026real3dqa} and MMSI-Bench~\cite{yang2026mmsibench}, without camera poses, from $32$ views or from the images of a question (MindCube, MMSI-Bench).
We also introduce MindCube-Alt, which rewrites $605$ questions of MindCube-Tiny into logically equivalent ones on the same views, with the inputs, options and accuracy metric of MindCube, to separate spatial understanding from familiarity with a question format (Appendix~\ref{sec:supp_passive}).
We compare with GS-Reasoner~\cite{chen2026gsreasoner}, GeoThinker~\cite{li2026geothinker} and SpatialStack~\cite{zhang2026spatialstack}, which are fine-tuned on spatial QA, and with SpatialClaw~\cite{cho2026spatialclaw}, which gives the same agent as \ours segmentation and depth tools.

\noindent\textbf{Results.}
\ours achieves the highest score on every benchmark except MindCube-Tiny (Table~\ref{tab:passive}), without having seen a question in training.
The lead is largest on ReVSI, whose questions ask for metric quantities and relative positions that the images do not state: we lead the best QA-trained model by $25.0$ and SpatialClaw by $8.1$.
With the same agent, SpatialClaw has to assemble each quantity from masks and depth over many tool calls, whereas \ours returns it in one query with its uncertainty.
In Fig.~\ref{fig:qual} (middle), the agent receives the direction of the dishwasher from \ours as an angle with its range, while four of the five baselines answer left, which holds only for a viewer who faces the yoga mat: they lose the turn of the reference frame, a step that is plain arithmetic on explicit positions.
GeoThinker leads MindCube-Tiny, as it is trained on MindCube-style questions, but it loses $31$ points on the rewritten questions of MindCube-Alt and \ours less than one, which shows that it mainly learned the format of its training questions while \ours avoids this issue. Results on the full VSI-Bench and with fewer input views are in Appendices~\ref{sec:supp_vsibench} and~\ref{sec:supp_passive_views}.

\subsection{RGB-only 3D Visual Grounding}
\label{sec:exp_state}

\begin{table}[t]
  \centering
  \caption{\textbf{3D grounding from RGB only.} ScanRefer accuracy and Multi3DRefer F1 at IoU $0.25$ / $0.5$, without camera poses or depth. $\dagger$: as published, with estimated camera poses; not ranked.}
  \vspace{-0.5em}
  \footnotesize
  \setlength{\tabcolsep}{5pt}
  \resizebox{\linewidth}{!}{%
  \begin{tabular}{@{}lcccccccc@{}}
    \toprule
    & \multicolumn{4}{c}{\textbf{ScanRefer}} & \multicolumn{4}{c}{\textbf{Multi3DRefer}} \\
    \cmidrule(lr){2-5}\cmidrule(lr){6-9}
    & \multicolumn{2}{c}{32 views} & \multicolumn{2}{c}{8 views} & \multicolumn{2}{c}{32 views} & \multicolumn{2}{c}{8 views} \\
    \textbf{Method} & .25 & .5 & .25 & .5 & .25 & .5 & .25 & .5 \\
    \midrule
    Chat-Scene + 3D-SLIM~\cite{huang2024chatscene,jeon2026masking} & 22.4 & 9.2 & -- & -- & 27.6 & 15.9 & -- & -- \\
    Z3D (30B)~\cite{yuan2025z3d} & 33.0 & 14.0 & -- & -- & 34.9 & 17.9 & -- & -- \\
    Z3D (Qwen3.8-27B)~\cite{yuan2025z3d} & 34.0 & 14.1 & 18.8 & 7.6 & 33.7 & 15.8 & 20.9 & 10.2 \\
    VG LLM~\cite{zheng2025vgllm} & 34.9 & 11.1 & -- & -- & 30.7 & 9.4 & -- & -- \\
    Qwen-3D (7B)~\cite{lin2026qwen3d} & 41.2 & 17.6 & -- & -- & 38.0 & 16.8 & -- & -- \\
    GAP-MLLM~\cite{zhang2026gapmllm} & 42.5 & 16.3 & -- & -- & 37.6 & 14.3 & -- & -- \\
    GS-Reasoner~\cite{chen2026gsreasoner} & \second{44.4} & \second{21.9} & \second{29.8} & \second{12.9} & \second{47.1} & \second{27.0} & \second{33.9} & \second{19.0} \\
    \muted{CoordRefer$^{\dagger}$~\cite{li2026coordrefer}} & \muted{49.3} & \muted{20.7} & \muted{--} & \muted{--} & \muted{--} & \muted{--} & \muted{--} & \muted{--} \\
    Ours & \best{52.6} & \best{24.4} & \best{39.0} & \best{16.4} & \best{52.6} & \best{27.1} & \best{40.4} & \best{19.9} \\
    \bottomrule
  \end{tabular}}
  \label{tab:grounding}
  \vspace{-0.8em}
\end{table}

\noindent\textbf{Settings.}
In grounding the boxes of the belief are scored directly: the agent queries \ours for the objects that an expression names and selects among the returned entities.
We evaluate on ScanRefer~\cite{chen2020scanrefer} and Multi3DRefer~\cite{zhang2023multi3drefer}, from $32$ and from $8$ RGB views without camera poses or depth.
We compare with methods that predict boxes from the same views, most of which are trained on referring expressions, while \ours has seen none. The boxes of every method are placed by the ground-truth pose of the first camera and the method's own metric scale.

\noindent\textbf{Results.}
\ours achieves the highest score on both benchmarks at both IoU thresholds (Table~\ref{tab:grounding}), which shows that the estimates behind its answers are accurate as metric 3D boxes.
Its lead over the best baseline grows in every column when the views drop from $32$ to $8$, because its entities are predicted directly from the views rather than from a reconstruction.
In Fig.~\ref{fig:qual} (bottom), the expression refers to four chairs, and \ours returns one box on each, since its count estimate sets how many entities a query decodes, whereas GS-Reasoner and Chat-Scene with 3D-SLIM each return one box, on the table between the chairs. Appendix~\ref{sec:supp_grounding_gt} repeats the comparison with ground-truth poses and depth.

\subsection{Analysis}
\label{sec:exp_unc}

\begin{figure}[t]
  \centering
  \includegraphics[width=\linewidth]{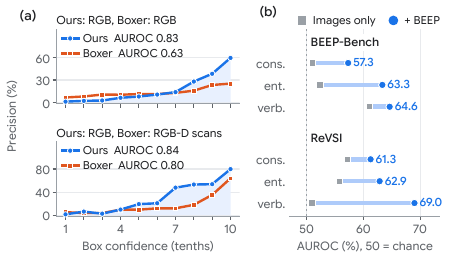}
  \vspace{-1.4em}
  \caption{\textbf{Uncertainty and accuracy.} (a) Precision of the returned boxes by tenth of confidence: \ours and Boxer~\cite{detone2026boxer} from the same RGB views (top), and Boxer from the full RGB-D scans of ScanNet (bottom). (b) AUROC of the agent's own confidence for a right answer, on the images alone and with \ours.}
  \label{fig:unc}
  \vspace{-0.8em}
\end{figure}

\noindent\textbf{Box accuracy and confidence.}
We first test whether the $\sigma$ that \ours predicts for an entity correctly predicts its true error. 
We compare with Boxer~\cite{detone2026boxer}, which attaches a confidence to each box it lifts from a 2D detection, in two settings. In our setting, both methods receive the same input: $356$ sets of $1$ to $64$ RGB views from held-out scenes of five datasets, without sensor depth. In the setting Boxer is built for, we take the $79$ of these sets that come from ScanNet: Boxer receives additional sensor depth and camera poses, while \ours still receives only the RGB views of the set. In both, we query each set by object name (the labels of its annotated objects, and of absent ones) and count a returned box as correct if its IoU with an annotated object of that name is at least $0.25$.
The radius $r_q$ of an object is that of the horizontal circle around its predicted center that holds the true center with probability $q$,
\begin{equation}
  r_q = \bar{\sigma} \sqrt{\nu \bigl((1-q)^{-2/\nu} - 1\bigr)},
  \label{eq:rq}
\end{equation}
which treats the horizontal center as an isotropic Student-$t$ with scale $\bar{\sigma}$, the root mean square of its two $\sigma$, and $\nu$ degrees of freedom.
We rank the boxes of \ours by their $95\%$ radius $\rcal$, a smaller radius meaning a more confident box, and those of Boxer by its confidence, and report the precision of the boxes in each tenth of confidence (Fig.~\ref{fig:unc}a; top: our setting, bottom: Boxer's).
In our setting, the precision of \ours rises with every tenth, from $1.1\%$ to $59.5\%$ (AUROC $0.83$), whereas Boxer reaches $25.2\%$ and an AUROC of $0.63$. In Boxer's setting, \ours stays ahead from its few RGB views ($0.84$ against $0.80$). The predicted $\sigma$ thus tells the agent which entities to rely on. Appendix~\ref{sec:supp_unc_quality} examines the Student-$t$ likelihood and the calibration of $\rcal$.

\noindent\textbf{Uncertainty and answer accuracy.}
We then test whether the uncertainty of \ours reaches the answers of the agent. On \bench and on $1{,}000$ ReVSI questions, the agent answers once on the images alone and once with \ours, and we measure its own confidence in each answer by three training-free measures~\cite{xiong2024can,wang2026vlmuqbench}: self-consistency (the agreement among five further samples of its answer), the token entropy of these samples, and verbal confidence (the probability of being right that it states when asked). Fig.~\ref{fig:unc}b reports the AUROC of each measure for telling its right answers from its wrong ones.
With \ours, the AUROC rises in all six cases, and verbal confidence goes from chance on ReVSI to the best measure on both benchmarks. The agent sees the range of each quantity and can tell when its answer rests on a wide one, which shows that the uncertainty of \ours carries through to the answers of the agent itself.

\begin{figure}[t]
  \centering
  \resizebox{\linewidth}{!}{%
  \begin{tikzpicture}
  \pgfplotsset{unseenax/.style={
    scale only axis, width=2.15cm, height=1.15cm, anchor=south west,
    xmin=-2.45, xmax=2.45, ymin=0, ymax=6.45, xtick={-2,-1,0,1,2}, ytick={0,2,4,6}, yticklabel={\pgfmathprintnumber[assume math mode=true]{\tick}},
    xticklabels={\textminus2,,0,,+2},
    tick label style={font=\scriptsize\sffamily, text=figgrey}, axis lines*=left, ymajorgrids, grid style={draw=figgrid},
    major tick length=0pt, axis line style={draw=figline},
    title style={font=\scriptsize\sffamily, text=figink, align=left, at={(0,1)}, anchor=south west, inner sep=0pt, yshift=3pt}}}
  \begin{axis}[unseenax, at={(0.10cm,0cm)}, title={Unrelated\\content}]
    \draw[figblue!10, line width=3.2pt] (axis cs:0,0) -- (axis cs:0,6.45);
    \addplot[statecol, line width=1.1pt, mark=*, mark size=1.2pt, mark options={draw=white, line width=0.3pt, fill=statecol}] coordinates {(-2,5.69) (-1,5.65) (0,5.79) (1,5.76) (2,5.80)};
    \addplot[actcol, line width=1.1pt, mark=square*, mark size=1.2pt, mark options={draw=white, line width=0.3pt, fill=actcol}] coordinates {(-2,4.82) (-1,4.83) (0,4.77) (1,4.79) (2,4.78)};
  \end{axis}
  \begin{axis}[unseenax, at={(2.675cm,0cm)}, title={Related\\\smash[b]{object}}, yticklabels={}]
    \draw[figblue!10, line width=3.2pt] (axis cs:0,0) -- (axis cs:0,6.45);
    \addplot[statecol, line width=1.1pt, mark=*, mark size=1.2pt, mark options={draw=white, line width=0.3pt, fill=statecol}] coordinates {(-2,6.15) (-1,6.17) (0,4.96) (1,4.91) (2,4.75)};
    \addplot[actcol, line width=1.1pt, mark=square*, mark size=1.2pt, mark options={draw=white, line width=0.3pt, fill=actcol}] coordinates {(-2,4.13) (-1,3.91) (0,3.24) (1,2.94) (2,2.63)};
  \end{axis}
  \begin{axis}[unseenax, at={(5.25cm,0cm)}, title={The object\\itself}, yticklabels={}]
    \draw[figblue!10, line width=3.2pt] (axis cs:0,0) -- (axis cs:0,6.45);
    \addplot[statecol, line width=1.1pt, mark=*, mark size=1.2pt, mark options={draw=white, line width=0.3pt, fill=statecol}] coordinates {(-2,5.29) (-1,5.17) (0,1.52) (1,1.28) (2,1.18)};
    \addplot[actcol, line width=1.1pt, mark=square*, mark size=1.2pt, mark options={draw=white, line width=0.3pt, fill=actcol}] coordinates {(-2,3.34) (-1,3.07) (0,0.63) (1,0.54) (2,0.51)};
  \end{axis}
  \node[font=\scriptsize\sffamily] at (3.75,-0.58) {views before ($-$) and after ($+$) view 0, the first view that shows this content};
  \node[font=\scriptsize\sffamily, rotate=90] at (-0.48,0.57) {meters};
  \begin{scope}[yshift=0cm]
  \draw[statecol, line width=1.1pt] (1.05,2.25) -- (1.55,2.25);
  \node[statecol, circle, fill, draw=white, line width=0.3pt, inner sep=1.1pt] at (1.30,2.25) {};
  \node[anchor=west, font=\scriptsize\sffamily] at (1.60,2.25) {predicted radius $\rcal$};
  \draw[actcol, line width=1.1pt] (4.35,2.25) -- (4.85,2.25);
  \node[actcol, rectangle, fill, draw=white, line width=0.3pt, inner sep=1.1pt] at (4.60,2.25) {};
  \node[anchor=west, font=\scriptsize\sffamily] at (4.90,2.25) {true center error};
  \begin{scope}\clip[rounded corners=2pt] (-0.55,2.59) rectangle (3.38,5.54);
  \node[anchor=south west, inner sep=0pt] at (-0.55,2.59) {\includegraphics[width=3.93cm]{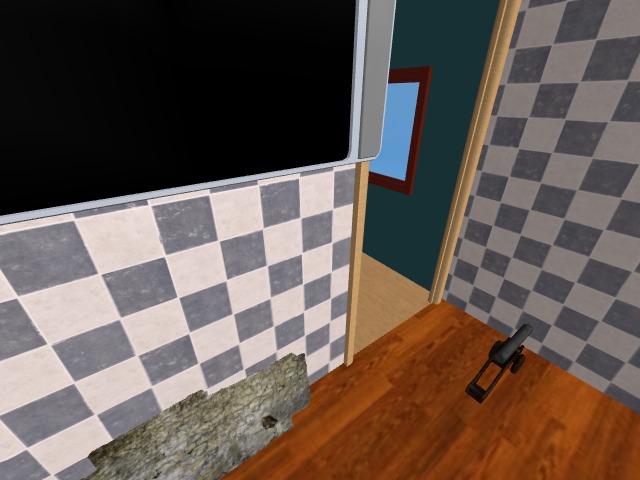}};\end{scope}
  \node[anchor=base west, font=\scriptsize\sffamily, inner sep=0pt] at (-0.55,5.64) {\textbf{Before:} nothing related in view};
  \begin{scope}[shift={(1.905cm,3.69cm)}, x=0.2127cm, y=0.2127cm]
    \clip[rounded corners=1.5pt] (0,0) rectangle (6.70,8.46);
    \fill[figgrid] (0,0) rectangle (6.70,8.46);
    \fill[white] (-3.85,0.15) -- (-3.85,4.26) -- (0.26,4.26) -- (0.26,0.15) -- cycle;
    \fill[white] (2.31,4.26) -- (2.31,8.36) -- (6.42,8.36) -- (6.42,4.26) -- cycle;
    \fill[white] (0.26,0.15) -- (0.26,4.26) -- (2.31,4.26) -- (6.42,4.26) -- (6.42,0.15) -- cycle;
    \fill[statecol, fill opacity=0.13] (6.61,6.63) circle [radius=4.34];
    \draw[statecol, line width=0.6pt, dash pattern=on 1.6pt off 1pt] (6.61,6.63) circle [radius=4.34];
    \fill[statecol, fill opacity=0.13] (6.61,6.63) circle [radius=3.50];
    \draw[statecol, line width=0.35pt] (6.61,6.63) circle [radius=3.50];
    \fill[statecol, fill opacity=0.13] (6.61,6.63) circle [radius=2.94];
    \draw[statecol, line width=0.35pt] (6.61,6.63) circle [radius=2.94];
    \draw[figline, line width=0.4pt] (-3.85,0.15) -- (-3.85,4.26) -- (0.26,4.26) -- (0.26,0.15) -- cycle;
    \draw[figline, line width=0.4pt] (2.31,4.26) -- (2.31,8.36) -- (6.42,8.36) -- (6.42,4.26) -- cycle;
    \draw[figline, line width=0.4pt] (0.26,0.15) -- (0.26,4.26) -- (2.31,4.26) -- (6.42,4.26) -- (6.42,0.15) -- cycle;
    \node[font=\tiny\sffamily, text=figgrey, inner sep=0pt, anchor=north] at (4.36,8.11) {kitchen};
    \node[font=\tiny\sffamily, text=figgrey, inner sep=0pt, anchor=south] at (3.34,0.40) {living room};
    \fill[figline] (2.37,6.97) rectangle (3.07,7.67);
    \fill[figink, fill opacity=0.22] (4.43,3.30) -- (5.79,3.94) -- (4.63,4.79) -- cycle;
    \fill[figink] (4.43,3.30) circle [radius=0.2];
    \fill[statecol] (6.61,6.63) circle [radius=0.16];
    \node[actcol, star, star points=5, star point ratio=2.3, fill, draw=white, line width=0.25pt, inner sep=0.9pt] at (2.64,4.97) {};
  \end{scope}
  \draw[figblue, line width=0.7pt, rounded corners=1.5pt] (1.905,3.69) rectangle (3.33,5.49);
  \begin{scope}\clip[rounded corners=2pt] (3.47,2.59) rectangle (7.40,5.54);
  \node[anchor=south west, inner sep=0pt] at (3.47,2.59) {\includegraphics[width=3.93cm]{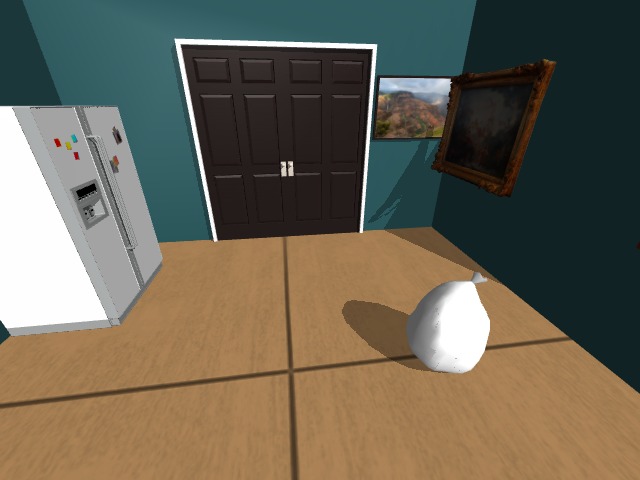}};\end{scope}
  \node[anchor=base west, font=\scriptsize\sffamily, inner sep=0pt] at (3.47,5.64) {\textbf{Event:} the fridge comes into view};
  \node[font=\tiny\sffamily, text=actcol, fill=white, fill opacity=0.9, text opacity=1, draw=actcol, line width=0.4pt, rounded corners=2pt, inner sep=1.3pt] at (4.16,4.90) {fridge};
  \begin{scope}[shift={(5.925cm,3.69cm)}, x=0.2127cm, y=0.2127cm]
    \clip[rounded corners=1.5pt] (0,0) rectangle (6.70,8.46);
    \fill[figgrid] (0,0) rectangle (6.70,8.46);
    \fill[white] (-3.85,0.15) -- (-3.85,4.26) -- (0.26,4.26) -- (0.26,0.15) -- cycle;
    \fill[white] (2.31,4.26) -- (2.31,8.36) -- (6.42,8.36) -- (6.42,4.26) -- cycle;
    \fill[white] (0.26,0.15) -- (0.26,4.26) -- (2.31,4.26) -- (6.42,4.26) -- (6.42,0.15) -- cycle;
    \fill[statecol, fill opacity=0.13] (2.81,5.20) circle [radius=2.76];
    \draw[statecol, line width=0.6pt, dash pattern=on 1.6pt off 1pt] (2.81,5.20) circle [radius=2.76];
    \fill[statecol, fill opacity=0.13] (2.81,5.20) circle [radius=2.23];
    \draw[statecol, line width=0.35pt] (2.81,5.20) circle [radius=2.23];
    \fill[statecol, fill opacity=0.13] (2.81,5.20) circle [radius=1.87];
    \draw[statecol, line width=0.35pt] (2.81,5.20) circle [radius=1.87];
    \draw[figline, line width=0.4pt] (-3.85,0.15) -- (-3.85,4.26) -- (0.26,4.26) -- (0.26,0.15) -- cycle;
    \draw[figline, line width=0.4pt] (2.31,4.26) -- (2.31,8.36) -- (6.42,8.36) -- (6.42,4.26) -- cycle;
    \draw[figline, line width=0.4pt] (0.26,0.15) -- (0.26,4.26) -- (2.31,4.26) -- (6.42,4.26) -- (6.42,0.15) -- cycle;
    \node[font=\tiny\sffamily, text=figgrey, inner sep=0pt, anchor=north] at (4.36,8.11) {kitchen};
    \node[font=\tiny\sffamily, text=figgrey, inner sep=0pt, anchor=south] at (3.34,0.40) {living room};
    \fill[figline] (2.37,6.97) rectangle (3.07,7.67);
    \fill[figink, fill opacity=0.22] (4.38,5.01) -- (5.27,6.22) -- (3.84,6.41) -- cycle;
    \fill[figink] (4.38,5.01) circle [radius=0.2];
    \fill[statecol] (2.81,5.20) circle [radius=0.16];
    \node[actcol, star, star points=5, star point ratio=2.3, fill, draw=white, line width=0.25pt, inner sep=0.9pt] at (2.64,4.97) {};
  \end{scope}
  \draw[figblue, line width=0.7pt, rounded corners=1.5pt] (5.925,3.69) rectangle (7.35,5.49);
  \end{scope}
  \end{tikzpicture}}
  \vspace{-0.8em}
  \caption{\textbf{Belief about an object before it is seen.} Top: on a walk queried for the bread, the fridge comes into view: the belief over the position of the still unseen bread ($\star$) closes in on it (rings: its $85$, $75$ and $65\%$ regions). Bottom: medians of the predicted $95\%$ radius \textcolor{statecol}{(purple)} and the true center error \textcolor{actcol}{(orange)} on the two views before and the two after view $0$, the first view of a walk that shows the content named above each plot.}
  \label{fig:unseen}
  \vspace{-0.8em}
\end{figure}
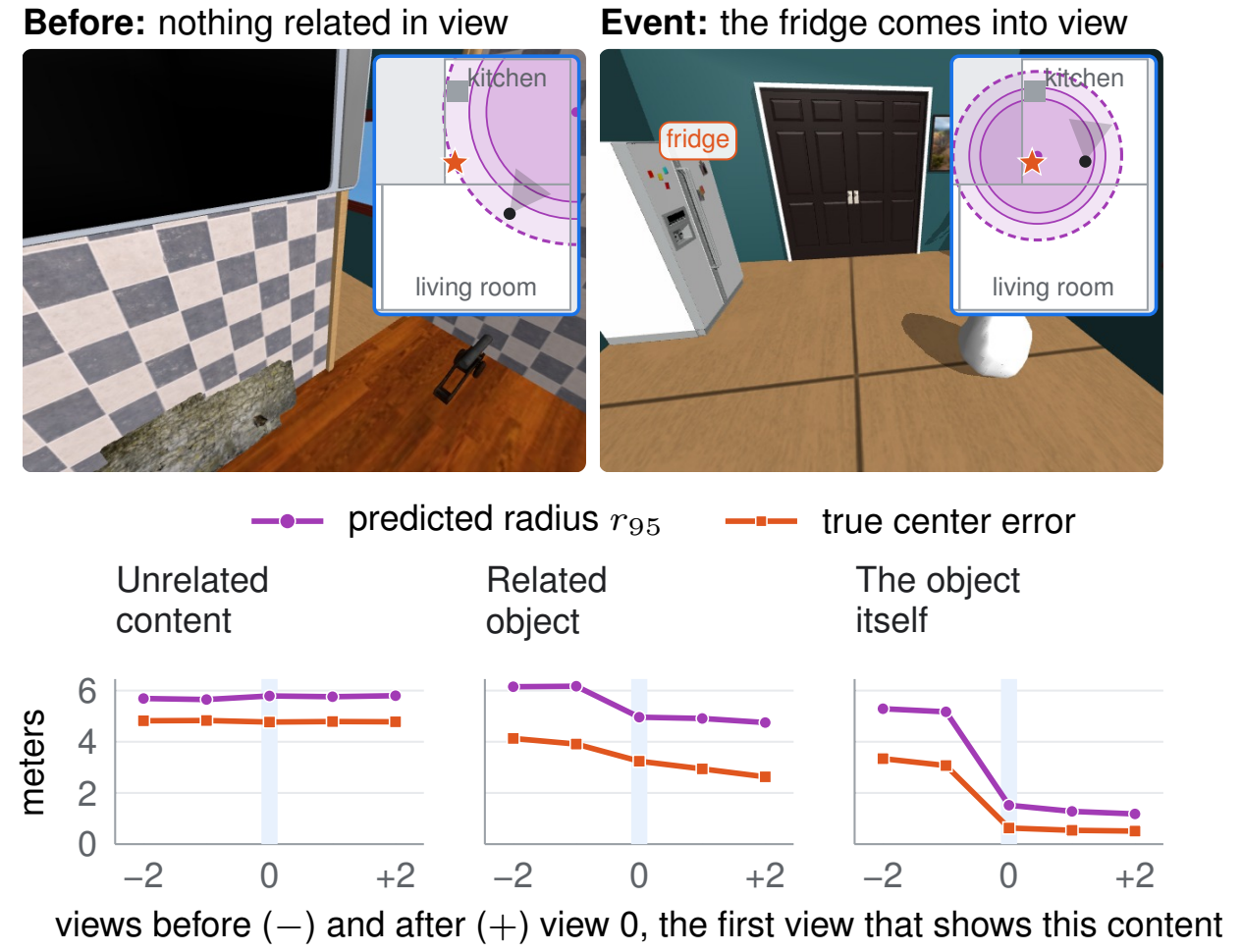

\noindent\textbf{Beliefs about unseen objects.}
Finally, we test whether the uncertainty about an object responds to evidence before the object is seen. On $720$ random walks through $120$ held-out simulated houses, we query objects that have no pixel in any view so far and align each walk at view $0$, the first view that shows one of three kinds of new content: content unrelated to the object, a related object, or the object itself (Fig.~\ref{fig:unseen}, bottom).
Two object categories $a$ and $b$ are related if their pointwise mutual information $\ln\frac{P(a,b)}{P(a)\,P(b)}$ is at least $1$, where $P(a)$ is the fraction of rooms in the training houses that contain $a$ and $P(a,b)$ the fraction that contain both, as for fridge and bread.
A view of content unrelated to the object and outside its room leaves the $95\%$ radius $\rcal$ and the center error almost unchanged.
When a related object comes into view, such as the fridge for the bread in Fig.~\ref{fig:unseen} (top), both fall by a sixth or more while the object is still unseen, and both collapse once the object itself is visible.
The predicted radius thus falls together with the true error, as in Fig.~\ref{fig:qual} (top). Appendix~\ref{sec:supp_detail} shows how the agent uses the entities that \ours holds to be unobserved.

\subsection{Ablation}
\label{sec:exp_arch}

\begin{table}[t]
  \centering
  \caption{\textbf{Architecture and training ablation.} Each ``$-$'' row removes one more component. mAP at IoU $0.25$ (\%) on the fully visible and on all queries; time in seconds per entity.}
  \vspace{-0.5em}
  \footnotesize
  \setlength{\tabcolsep}{5.7pt}
  \begin{tabular}{@{}lllll@{}}
    \toprule
    & \multicolumn{2}{c}{\textbf{mAP}} & & \\
    \cmidrule(lr){2-3}
    & \textbf{Visible} & \textbf{All} & \textbf{QA} & \textbf{Time}\,$\downarrow$ \\
    \midrule
    \rowcolor{rowshade}Ours & 31.6 & 17.0 & 84.0 & 0.27 \\
    \;$-$ box refinement & 22.5\drop{9.1} & 12.3\drop{4.7} & 83.8\drop{0.2} & 0.23 \\
    \;$-$ full training data & 18.8\drop{3.7} & 10.1\drop{2.2} & 81.8\drop{2.0} & -- \\
    \;$-$ unseen-object targets & 17.4\drop{1.4} & 9.3\drop{0.8} & 81.4\drop{0.4} & -- \\
    \;$-$ uncertainty heads & 15.8\drop{1.6} & 8.0\drop{1.3} & 80.7\drop{0.7} & -- \\
    \;$-$ query-based input & 15.7\drop{0.1} & 7.6\drop{0.4} & 74.4\drop{6.3} & -- \\
    \midrule
    Affinity-only assignment & 28.7 & 15.0 & 83.3 & 0.26 \\
    Text-only decoding & 11.2 & 5.5 & 62.7 & 2.10 \\
    QA fine-tuning & -- & -- & 51.9 & -- \\
    \muted{Ours, 9B backbone} & \muted{32.5} & \muted{17.2} & \muted{84.1} & \muted{0.30} \\
    \bottomrule
  \end{tabular}
  \label{tab:ablation}
  \vspace{-0.8em}
\end{table}

\begin{table}[t]
  \centering
  \caption{\textbf{Heads and unseen-object targets}, on the model without the full training data. Columns as in Table~\ref{tab:ablation}.}
  \vspace{-0.5em}
  \footnotesize
  \setlength{\tabcolsep}{3pt}
  \resizebox{\linewidth}{!}{%
  \begin{tabular}{@{}lllllll@{}}
    \toprule
    & \multicolumn{3}{c}{\textbf{Point heads}} & \multicolumn{3}{c}{\textbf{Uncertainty heads}} \\
    \cmidrule(lr){2-4}\cmidrule(l){5-7}
    \textbf{Training targets} & Vis. & All & QA & Vis. & All & QA \\
    \midrule
    Visible only & 15.8 & 8.0 & 80.7 & 17.4 & 9.3 & 81.4 \\
    All objects & 14.7\decr{1.1} & 7.1\decr{0.9} & 81.6\incr{0.9} & 18.8\incr{1.4} & 10.1\incr{0.8} & 81.8\incr{0.4} \\
    \bottomrule
  \end{tabular}}
  \label{tab:twobytwo}
  \vspace{-0.8em}
\end{table}

\begin{table}[t]
  \centering
  \caption{\textbf{Agent ablation} over what the agent receives. QA: ReVSI. Active: mean over \bench and ReVSI-Active, path in meters. Grounding: mean over ScanRefer and Multi3DRefer. Observed only: \ours without the entities it holds to be unobserved.}
  \vspace{-0.5em}
  \footnotesize
  \setlength{\tabcolsep}{3pt}
  \resizebox{\linewidth}{!}{%
  \begin{tabular}{@{}lccccccccc@{}}
    \toprule
    \textbf{State} & \textbf{Uncert.} & \textbf{Box} & \textbf{Passive} & \multicolumn{4}{c}{\textbf{Active}} & \multicolumn{2}{c}{\textbf{Grounding}} \\
    \cmidrule(lr){4-4}\cmidrule(lr){5-8}\cmidrule(l){9-10}
    \textbf{model} & \textbf{context} & \textbf{refin.} & \textbf{QA} & \textbf{Corr.} & \textbf{SPL} & \textbf{Path} & \textbf{Views} & \textbf{IoU .25} & \textbf{IoU .5} \\
    \midrule
    \rowcolor{rowshade}\cmark & \cmark & \cmark & 84.0 & 65.9 & 60.4 & 5.4 & 12.8 & 53.2 & 25.2 \\
    \cmark & \xmark & \cmark & 83.7 & 63.1 & 59.4 & 4.1 & 11.0 & 52.1 & 24.2 \\
    \cmark & \cmark & \xmark & 83.8 & 67.2 & 61.5 & 5.3 & 12.7 & 41.4 & 16.4 \\
    \cmark & \xmark & \xmark & 82.8 & 61.5 & 57.6 & 4.1 & 11.1 & 40.8 & 16.5 \\
    \xmark & \xmark & \xmark & 66.4 & 51.7 & 41.0 & 12.7 & 28.3 & 6.8 & 3.0 \\
    \midrule
    Observed only & \cmark & \cmark & 84.0 & 64.4 & 58.6 & 5.7 & 13.4 & 52.9 & 25.3 \\
    GS-Reasoner & \xmark & \xmark & 76.3 & 47.6 & 46.2 & 2.4 & 11.0 & 42.7 & 22.3 \\
    Boxer & \cmark & \xmark & 76.1 & 53.5 & 48.2 & 5.8 & 13.7 & 41.5 & 17.2 \\
    \bottomrule
  \end{tabular}}
  \label{tab:infer}
  \vspace{-0.8em}
\end{table}

\noindent\textbf{Architecture and training.}
Table~\ref{tab:ablation} starts from the full model and removes one component at a time. Without box refinement, the same model returns the boxes of its attribute decoder. The next row is trained on a stratified quarter of the sequences ($160$k), and every row below it is trained on these sequences from the same initialization with the same settings. We then remove the targets for objects that no view shows, replace the uncertainty heads by point heads with one output per attribute and an L1 loss, and replace the query-based input by natural-language questions. Four variants stand beside this chain: box refinement that matches points by affinity alone; the same VLM trained to write the boxes as text or to write the answers; and the full model with a 9B backbone. We report the mAP at IoU $0.25$ over the queries by object name of Sec.~\ref{sec:exp_unc}, the QA score of the agent on $1{,}000$ ReVSI questions from $32$ unposed views, and the time per returned entity. The trained models are specified in Appendix~\ref{sec:app_ablmodels}.
Every component adds to the mAP, box refinement and the training data the most, and the query-based input adds the most to the QA score. Decoding with heads is more accurate than writing the boxes as text and about eight times faster, and a 9B backbone scores about the same, so the gains come from the design rather than from model size.

\noindent\textbf{Heads and unseen-object targets.}
Table~\ref{tab:twobytwo} crosses the two kinds of heads with the two sets of training targets, on the models trained on a quarter of the data: point or uncertainty heads, trained on the visible objects only or on all objects of a scene.
With point heads, the targets for unseen objects lower the mAP, because a point head has to commit to one position for an object it has not seen. With uncertainty heads they raise it, because the head can widen its estimate. The uncertainty is thus what allows training on unseen entities.

\noindent\textbf{Agent.}
Table~\ref{tab:infer} keeps the model, the agent and its loop fixed and changes what the agent receives. Without the uncertainty context, it receives the same entities as point estimates. Without box refinement, it receives the boxes of the attribute decoder. Without a state model, it works on the images alone. In the observed-only row, the entities that \ours holds to be unobserved are withheld, and in the last two rows GS-Reasoner or Boxer answers the requests of the agent in place of \ours. We report ReVSI for passive QA, the mean over \bench and ReVSI-Active for the active tasks, and the mean over $500$ expressions each of ScanRefer and Multi3DRefer for grounding.
The state model matters most: on the images alone, the agent needs more than twice as many views and scores lower on every task. The uncertainty context and the unobserved entities raise the accuracy on the active tasks, where the agent has to decide whether it has seen enough, and leave passive QA unchanged. Box refinement matters for grounding only. With GS-Reasoner or Boxer in place of \ours every score is lower. Appendix~\ref{sec:supp_statemodels} compares further state models, Appendix~\ref{sec:supp_agents} other agents, and Appendix~\ref{sec:timing} the inference time.

\section{Conclusion}
\label{sec:conclusion}

We introduce \ours, a spatial model that predicts a belief with uncertainty over the 3D entities of a scene.
Trained on 3D annotations alone and queried by a frozen VLM agent, it leads five of six passive QA benchmarks, 3D grounding from unposed RGB and all five active benchmarks, and its uncertainty tells the agent where to look and when to stop. Currently, \ours assumes a static scene within an episode and re-encodes accumulated views jointly; extending the belief to dynamic entities and recurrent streaming updates is a natural next step for future works.

{
    \small
    \FloatBarrier  %
    \bibliographystyle{ieeenat_fullname}
    \bibliography{main}
}

\appendix
\onecolumn
\raggedbottom
\begin{center}
{\Large\bfseries Appendix}
\end{center}

\subsection*{Contents}
\newcolumntype{L}[1]{>{\raggedright\arraybackslash}p{#1}}
\providecommand{\idxsec}[1]{\par\smallskip\noindent\hyperref[#1]{\textbf{\ref*{#1}\quad\nameref*{#1}}}\dotfill\pageref{#1}\par}
\providecommand{\idxsub}[1]{\noindent\hspace{1.4em}\hyperref[#1]{\ref*{#1}\quad\nameref*{#1}}\dotfill\pageref{#1}\par}
{\footnotesize
\noindent\begin{minipage}[t]{.485\linewidth}
\idxsec{sec:supp_belief}
\idxsub{sec:supp_specs}
\idxsub{sec:object_pipeline}
\idxsub{sec:supp_decoding}
\idxsub{sec:supp_densities}
\idxsub{sec:app_fnc2}
\idxsub{sec:app_loss}
\idxsub{sec:app_optim}
\idxsub{sec:app_ablmodels}
\idxsec{sec:supp_data}
\idxsub{sec:supp_sources}
\idxsub{sec:supp_seq}
\idxsub{sec:supp_naming}
\idxsub{sec:supp_specsample}
\idxsec{sec:supp_bench}
\idxsub{sec:supp_bench_build}
\idxsub{sec:supp_revsi_active}
\idxsub{sec:supp_passive}
\idxsec{sec:supp_loop}
\idxsub{sec:supp_belief_text}
\idxsub{sec:supp_settings}
\idxsub{sec:supp_evaldata}
\idxsub{sec:supp_baselines}
\idxsub{sec:supp_express_judge}
\idxsub{sec:supp_grounding}
\end{minipage}\hfill
\begin{minipage}[t]{.485\linewidth}
\idxsec{sec:extended}
\idxsub{sec:supp_published}
\idxsub{sec:supp_vsibench}
\idxsub{sec:supp_grounding_gt}
\idxsub{sec:supp_breakdowns}
\idxsec{sec:supp_analyses}
\idxsub{sec:supp_unc_quality}
\idxsub{sec:supp_detail}
\idxsub{sec:supp_statemodels}
\idxsub{sec:supp_active_budget}
\idxsub{sec:supp_passive_views}
\idxsub{sec:supp_rgbonly}
\idxsub{sec:supp_renderers}
\idxsub{sec:supp_openvocab}
\idxsub{sec:supp_agents}
\idxsub{sec:timing}
\idxsub{sec:supp_runs}
\idxsec{sec:gallery}
\idxsub{sec:qual_trace}
\idxsub{sec:qual_active}
\idxsub{sec:qual_passive}
\idxsub{sec:qual_ground}
\idxsub{sec:qual_seg}
\idxsub{sec:supp_failures}
\end{minipage}\par}

\section{Implementation Details}
\label{sec:supp_belief}

\subsection{Query Specifications and Coordinate Frame}
\label{sec:supp_specs}\label{sec:supp_frame}

\paragraph{Coordinate convention.}
As stated in Sec.~\ref{sec:belief}, all 3D quantities are expressed in meters in a gravity-aligned frame anchored at view~$1$. The origin sits at camera~$1$, $+z$ points up against gravity, $+y$ aligns with the horizontal heading of $I_1$ ($90^\circ$, with headings and yaws measured counterclockwise from $+x$), and the floor lies at $z = -h_1$, where $h_1$ is the height of camera~$1$ above the floor.

\paragraph{Specification types.}
Over a view sequence $h_t = (I_1, \ldots, I_t)$, \ours exposes three specification types (\texttt{FIND} for objects, \texttt{ROOM} for rooms, and \texttt{CAM} for cameras). Specifically, \texttt{FIND} and \texttt{ROOM} compose three optional arguments:
\begin{itemize}[leftmargin=1.4em,itemsep=1.5pt,topsep=2pt]
  \item \texttt{name}: free-text category or room label.
  \item \texttt{view}: a one-based view index $v \in \{1,\ldots,t\}$ or an inclusive interval $[v_1, v_2]$ restricting targets to visible entities.
  \item \texttt{box}: a 2D image region $(x_1, y_1), (x_2, y_2) \in [0, 1000]^2$ (top-left origin) paired with a single \texttt{view}.
\end{itemize}
The target of a specification is the set of true entities in the full scene that match it. Table~\ref{tab:supp_specs} lists all defined argument combinations. Every object or room is identified by its name $\mathbf{y}_k \in \mathcal{V}^*$ and entity index $k$, and a camera is identified by its view index $v$.

\begin{center}
\begin{minipage}{\linewidth}
\captionsetup{hypcap=false}
\captionof{table}{\textbf{Defined query specifications and their return scopes.} }
\label{tab:supp_specs}
\centering
\renewcommand{\arraystretch}{1.15}\footnotesize
\begin{tabular}{@{}lL{0.24\linewidth}L{0.58\linewidth}@{}}
\toprule
\textbf{Type} & \textbf{Defined combinations} & \textbf{Target scope} \\
\midrule
\texttt{FIND} & \texttt{FIND(name)} & Matching objects in the full scene. \\
 & \texttt{FIND(view)} & All objects visible in view $v$ or in any view of interval $[v_1, v_2]$. \\
 & \texttt{FIND(name, view)} & Matching objects visible in view $v$. \\
 & \texttt{FIND(view, box)} & All objects visible inside the 2D box of a single view. \\
 & \texttt{FIND(name, view, box)} & Matching objects visible inside the 2D box of a single view. \\
\midrule
\texttt{ROOM} & \texttt{ROOM()} & Rooms occupied by the input cameras, in order of first visit. \\
 & \texttt{ROOM(name)} & Every room of that name in the scene, including unvisited rooms. \\
\midrule
\texttt{CAM} & \texttt{CAM(view)}, \texttt{CAM()} & One indexed camera belief or all cameras in view order (position, heading, pitch, roll, focal length, and uncertainty). \\
\bottomrule
\end{tabular}
\end{minipage}
\end{center}

\subsection{Encoding Details}
\label{sec:object_pipeline}\label{sec:supp_typed}
For a specification, let $N$ denote the true count of matching entities. During training the entity loop decodes $K = N$ slots under teacher forcing, while at inference it decodes $K_{\text{dec}} = \min(q_{0.95}(N), 64)$ candidate slots from which the top $K = q_{0.50}(N)$ ranked beliefs are listed in the summary reply and all $K_{\text{dec}}$ remain accessible (Sec.~\ref{sec:supp_belief_text}). Figures~\ref{fig:steps_enc} and~\ref{fig:loops} illustrate how the views and a specification are encoded into latents, and Table~\ref{tab:supp_arch} summarizes the encoder, fusion, and backbone architectures:
\begin{enumerate}[leftmargin=1.5em,itemsep=2pt,topsep=3pt]
    \item \textbf{Encode the views once.} Each input view is passed through the image and 3D encoders, with 3D features injected into the early VLM layers following SpatialStack~\cite{zhang2026spatialstack} before continuing through layers $4$ to $L$. When camera poses and intrinsics are supplied, each image token's viewing ray is expressed in the frame of view 1 as Plücker coordinates (its direction and moment), passed through a sinusoidal encoding and a zero-initialized three-layer MLP, and added to that token's embedding before the backbone. Each view ends with an image-end token, whose final-layer state is the camera latent $z_c^{\text{attr}}$ of that view. This produces a shared KV cache of encoded image-token states and camera latents $\{z_c^{\text{attr}}\}$ that is reused across all subsequent queries.
    \item \textbf{Query and count.} Append the specification tokens and a fixed \tok{count} token after the encoded views and pass them through the VLM backbone. The final-layer state of \tok{count} is the count latent $z^{\text{cnt}}$.
    \item \textbf{Start token and name.} Deterministically append \tok{start}, then pass tokens through the VLM backbone and greedily decode the entity name tokens $\hat{\mathbf{y}}_k$ with the LM head $g_{\text{LM}}$ until the name ends.
    \item \textbf{Append \tok{seg}, \tok{attr}, and \tok{end}.} Deterministically append \tok{seg}, \tok{attr}, and \tok{end} and pass them through the VLM backbone. The final-layer states of \tok{seg} and \tok{attr} form the entity latent $z_k = (z_k^{\text{seg}}, z_k^{\text{attr}})$.
    \item \textbf{Entity loop.} For \texttt{FIND} and \texttt{ROOM} specifications, steps 3 and 4 repeat $N$ times during training and $K_{\text{dec}}$ times at inference to produce one entity latent per decoded candidate (Fig.~\ref{fig:loops}A--B).
    \item \textbf{Camera and frame latents.} Because each camera already has a corresponding token, \texttt{CAM(view)} and \texttt{CAM()} are encoded differently, without appending the specification tokens. They read the cached camera latents $\{z_c^{\text{attr}}\}$ of the requested views (Fig.~\ref{fig:loops}C). To place the cameras in the metric frame of view~1, a single frame query token \tok{frame} is appended after the encoded views as its own sequence, once per set of views. Its final-layer state is the frame latent $z^{\text{frm}}$ (Fig.~\ref{fig:loops}C).
\end{enumerate}

\noindent\begin{minipage}{\linewidth}\centering
\includegraphics[width=.92\linewidth]{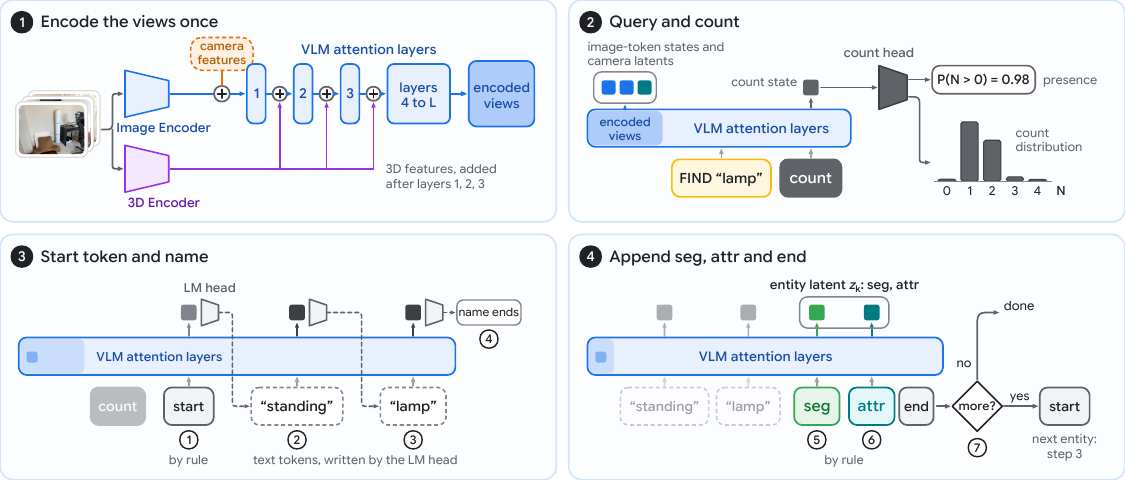}
\captionsetup{hypcap=false}\captionof{figure}{\textbf{Encoding input views and decoding the first entity.}}
\label{fig:steps_enc}
\end{minipage}

\smallskip
\noindent\begin{minipage}{\linewidth}\centering
\includegraphics[width=.94\linewidth]{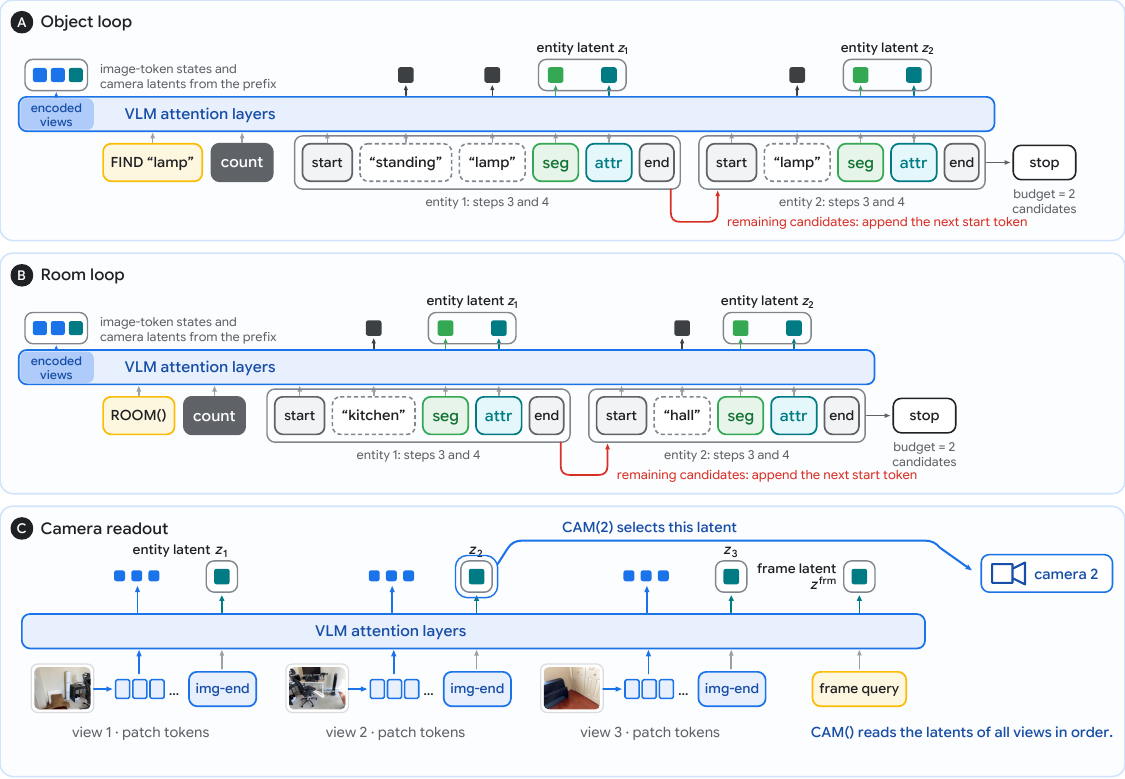}
\captionsetup{hypcap=false}\captionof{figure}{\textbf{Three specification traces.} (A, B)~Examples of object and room decoding with $K=2$, where the red arrow initiates the next entity slot. (C)~Each view's image-end token supplies the camera latent $z_c^{\rm attr}$ of that view ($z_1$ to $z_3$), and a frame query after the views supplies the frame latent $z^{\rm frm}$. \texttt{CAM(2)} selects $z_2$ and \texttt{CAM()} reads all camera latents in view order before decoding as in Fig.~\ref{fig:heads}b.}
\label{fig:loops}
\end{minipage}

\paragraph{Shared prefix cache and independent query branches.}
\label{sec:supp_encoding}\label{sec:query_cache}
Because the Qwen3.5-4B backbone interleaves $24$ linear-attention and $8$ full-attention layers (Table~\ref{tab:supp_arch}), the shared view prefix cache stores full-attention key--value pairs at the $8$ full-attention layers and convolution contexts plus recurrent states at the $24$ linear-attention layers. A query $\mathcal{Q} = \{\mathbf{s}_1, \ldots, \mathbf{s}_B\}$ bundles $B$ specifications over the same view history $h_t$: each list specification (and the single-token frame query) executes as an independent branch continuing from the cached prefix with rotary positions restarting immediately after the prefix (Fig.~\ref{fig:query_cache}). Within the causal attention mask, tokens of a branch attend to all prefix tokens and earlier tokens of their own branch while other branches are masked out (in both training and inference), so decoding \texttt{ROOM()} does not affect \texttt{FIND(lamp)}. Once list branches complete, pairwise relation heads score cross-branch predicates (e.g., object--room membership), and subsequent queries reuse the prefix cache unchanged until a camera move adds new views to $h_t$.

\begin{center}
\begin{minipage}{\linewidth}\centering
\includegraphics[width=.98\linewidth]{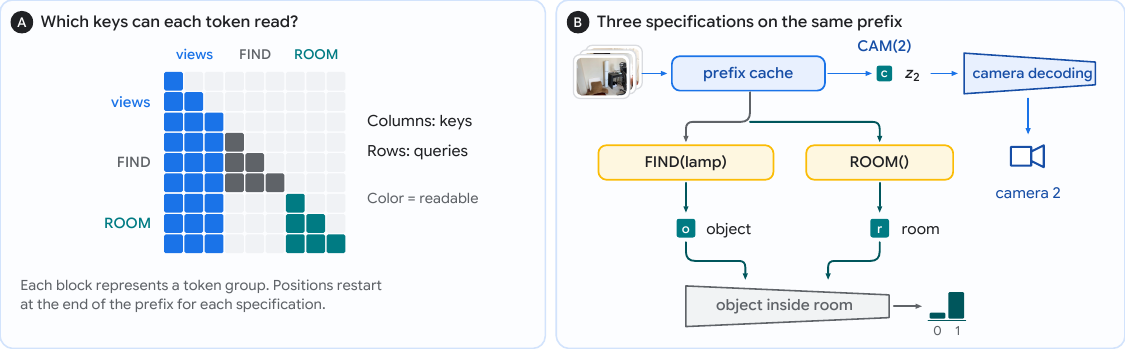}
\captionsetup{hypcap=false}\captionof{figure}{\textbf{Independent specification branches over a shared view prefix.} (A)~Block-structured attention mask, where every list branch attends to the full view prefix and its own earlier tokens, with rotary positions restarting after the prefix. (B)~Multiple specifications evaluate from the same cached prefix. Object and room attribute latents meet in the object membership head, while \texttt{CAM(2)} reads the cached view-end latent $z_2$ directly.}
\label{fig:query_cache}
\end{minipage}
\end{center}

\clearpage
\subsection{Decoding Details}
\label{sec:supp_decoding}
Each latent, a final-layer state in $\mathcal{Z} = \mathbb{R}^{2560}$, is decoded by a lightweight head into the parameters of a distribution. Table~\ref{tab:supp_symbols} lists every head with its input latent, predicted quantities, distribution family, output parameterization, and scalar output dimensions. Table~\ref{tab:supp_arch} summarizes the architectures, frozen or trained status, and parameter counts of all encoders, backbone layers, and decoder heads, illustrated in Fig.~\ref{fig:heads} and detailed below.

\begin{center}
\begin{minipage}{\linewidth}
\captionsetup{hypcap=false}\captionof{table}{\textbf{Decoder heads, output dimensions, and distributions.} Each head (matching Fig.~\ref{fig:heads}, architectures in Table~\ref{tab:supp_arch}) maps its input latent(s) in $\mathcal{Z} = \mathbb{R}^{2560}$ to the listed distribution parameters (Sec.~\ref{sec:supp_densities}), with \textbf{Dims} giving the scalar output count per prediction. Continuous attributes predict a location and log scale per coordinate (or a 2D direction and log scale for wrapped angles, with periods in parentheses), and each continuous attribute group shares a learned tail parameter $\nu$. The superscript $\lambda \in \{\text{oc}, \text{rc}, \text{cr}, \text{or}\}$ indexes the four ordered relation pairs (object--camera, room--camera, camera--room, object--room). Lengths are in meters and angles in radians. $^{\dagger}$For unposed inference, predicted camera locations come from VGGT-Omega aligned by $g_{\rm attr}^{\rm f}$ (Eq.~\eqref{eq:cam_align}) while $g_{\rm attr}^{\rm c}$ supplies their uncertainty scales.}
\label{tab:supp_symbols}
\centering\footnotesize
\setlength{\tabcolsep}{3.5pt}\renewcommand{\arraystretch}{1.24}\setlength{\extrarowheight}{0pt}
\setlength{\aboverulesep}{0pt}\setlength{\belowrulesep}{0pt}
\begin{tabular}{@{}L{0.190\linewidth}L{0.090\linewidth}!{\color{black!15}\vrule}L{0.185\linewidth}L{0.170\linewidth}L{\dimexpr 0.305\linewidth-10\tabcolsep-0.4pt\relax}>{\raggedleft\arraybackslash}p{0.060\linewidth}@{}}
\toprule
\multicolumn{2}{@{}l!{\color{black!15}\vrule}}{\textbf{Decoder head}} & \multicolumn{4}{l@{}}{\textbf{Predicted belief}} \\
\cmidrule(r){1-2}\cmidrule(l){3-6}
\textbf{Head} & \textbf{Input} & \textbf{Predicted quantity} & \textbf{Distribution} & \textbf{Predicted outputs} & \textbf{Dims} \\
\midrule
Object $g_{\rm attr}^{\rm o}$ & $z_o^{\rm attr}$ & 3D box center & Student-$t$ & location, log scale ($\times 3$) & $6$ \\
 & & log box extents & Student-$t$ & location, log scale ($\times 3$) & $6$ \\
 & & box yaw & wrapped Student-$t$ ($\pi$) & 2D direction, log scale & $3$ \\
\rowcolor{rowshade!60}
Room $g_{\rm attr}^{\rm r}$ & $z_r^{\rm attr}$ & 2D floor center & Student-$t$ & location, log scale ($\times 2$) & $4$ \\
\rowcolor{rowshade!60}
 & & log floor area & Student-$t$ & location, log scale & $2$ \\
\rowcolor{rowshade!60}
 & & wall orientation & wrapped Student-$t$ ($\pi/2$) & 2D direction, log scale & $3$ \\
Camera uncertainty$^{\dagger}$ $g_{\rm attr}^{\rm c}$ & $z_c^{\rm attr}$ & 3D position & Student-$t$ & location, log scale ($\times 3$) & $6$ \\
 & & heading & wrapped Student-$t$ ($2\pi$) & 2D direction, log scale & $3$ \\
 & & pitch, roll & Student-$t$ & location, log scale ($\times 2$) & $4$ \\
 & & log focal ratio ($f_x / W_{\rm img}$) & Student-$t$ & location, log scale & $2$ \\
\rowcolor{rowshade!60}
Frame $g_{\rm attr}^{\rm f}$ & $z^{\rm frm}$ & log metric scale & Student-$t$ & location, log scale & $2$ \\
\rowcolor{rowshade!60}
 & & view-1 pitch, roll & Student-$t$ & location, log scale ($\times 2$) & $4$ \\
\rowcolor{rowshade!60}
 & & view-1 floor height & Student-$t$ & location, log scale & $2$ \\
\midrule
Count $g_{\rm cnt}$ & $z^{\rm cnt}$ & matching entity count & count, Eq.~\eqref{eq:supp_count} & presence, log-count loc., log scale & $3$ \\
\rowcolor{rowshade!60}
LM $g_{\rm LM}$ & name context & next name token & categorical & vocabulary logits & $248{,}320$ \\
Affinity $g_{\rm aff}$ & $z_o^{\rm seg}, v_n$ & token mask share & Bernoulli & logit per image token & $1$ \\
\rowcolor{rowshade!60}
Relation $g_{\rm rel}^{\lambda}$ & $z_k^{\rm attr}, z_m^{\rm attr}$ & 4 predicates (oc, rc, cr, or) & Bernoulli & probability per entity pair & $1$ each \\
\bottomrule
\end{tabular}
\end{minipage}

\vspace{10pt}
\begin{minipage}{\linewidth}
\captionsetup{hypcap=false}\captionof{table}{\textbf{Model architecture, trainability, and parameter counts} for the $4$B \ours model. The \textbf{Functions} column links each decoder head architecture to its predicted outputs in Table~\ref{tab:supp_symbols} and Fig.~\ref{fig:heads}. Trainable counts match the optimizer groups of Table~\ref{tab:optim} ($4.37$B trained, $1.48$B frozen in total). Zero-init initializes the final linear weights and biases to zero so residual injections start as no-ops.}
\label{tab:supp_arch}
\centering\footnotesize
\setlength{\tabcolsep}{3.5pt}\renewcommand{\arraystretch}{1.28}\setlength{\extrarowheight}{0pt}
\setlength{\aboverulesep}{0pt}\setlength{\belowrulesep}{0pt}
\begin{tabular}{@{}L{0.175\linewidth}>{\linespread{1.25}\selectfont}L{0.126\linewidth}!{\color{black!15}\vrule}L{\dimexpr 0.523\linewidth-8\tabcolsep-0.8pt\relax}!{\color{black!15}\vrule}L{0.118\linewidth}>{\raggedleft\arraybackslash}p{0.058\linewidth}@{}}
\toprule
\textbf{Component} & \textbf{Functions} & \textbf{Architecture} & \textbf{Status (init)} & \textbf{Params} \\
\midrule
\rowcolor{figsoft}
\multicolumn{5}{@{}l@{}}{\textbf{Encoders, fusion, and backbone}} \\
VLM vision encoder & --- & Qwen3.5-4B ViT ($24$L, $h{=}1024$, $16{\times}16$ patch, $2{\times}2$ merge $\to 2560$) & Frozen (pretr.) & $334$M \\
\rowcolor{rowshade!60}
3D encoder & --- & VGGT-Omega ($16{\times}16$ patch, $24$L, $2048$-d feats, cam./depth heads) & Frozen (pretr.) & $1.14$B \\
Pl\"ucker ray MLP & --- & $42$-d Fourier ray $\to$ $3$-layer GELU MLP ($1024, 1024, 2560$; zero-init) & Trained (scratch) & $3.7$M \\
\rowcolor{rowshade!60}
3D feature fusion ($\times 3$) & --- & VGGT layers $11,17,23 \to \mathrm{RMSNorm}(2048)$, $2{\times}2$ concat ($8192$) $\to$ $2$-layer GELU MLP ($4096, 2560$; zero-init), added after LM layers $1$--$3$ & Trained (scratch) & $132$M \\[2.5pt]
VLM language backbone & --- & Qwen3.5-4B ($32$L: $24$ linear + $8$ full attention, $d{=}2560$) & Trained (pretr.) & $4.21$B \\
\midrule
\rowcolor{figsoft}
\multicolumn{5}{@{}l@{}}{\textbf{Decoder heads}} \\
MLP heads ($\times 5$) & $g_{\rm attr}^{\rm o}, g_{\rm attr}^{\rm r}, g_{\rm attr}^{\rm c},$\newline $g_{\rm attr}^{\rm f}, g_{\rm cnt}$ & $5$ independent MLPs: $\mathrm{LN}(2560) \to$ $3$-layer GELU MLP ($1024, 1024, \text{Dims}$) + learned $\nu$ & Trained (scratch) & $18.4$M \\[2.5pt]
\rowcolor{rowshade!60}
LM head & $g_{\rm LM}$ & $\mathrm{Linear}(2560, 248{,}320)$, tied to backbone token embeddings & Trained (pretr.) & tied \\
Affinity head & $g_{\rm aff}$ & Dual $\mathrm{LN}(2560) \to \mathrm{Linear}(2560, 256)$, scaled dot product + bias (Eq.~\eqref{eq:supp_aff}) & Trained (scratch) & $1.3$M \\[2.5pt]
\rowcolor{rowshade!60}
Relation heads ($\times 4$) & $g_{\rm rel}^{\rm oc}, g_{\rm rel}^{\rm rc},$\newline $g_{\rm rel}^{\rm cr}, g_{\rm rel}^{\rm or}$ & $4$ independent heads: dual $\mathrm{LN}(2560) \to \mathrm{Linear}(2560, 256)$, bilinear-GELU + $\mathrm{Linear}(256, 1)$ (Eq.~\eqref{eq:supp_rel}) & Trained (scratch) & $5.3$M \\[3pt]
\bottomrule
\end{tabular}
\end{minipage}
\end{center}

\begin{center}\begin{minipage}{\linewidth}\centering
\includegraphics[width=.86\linewidth]{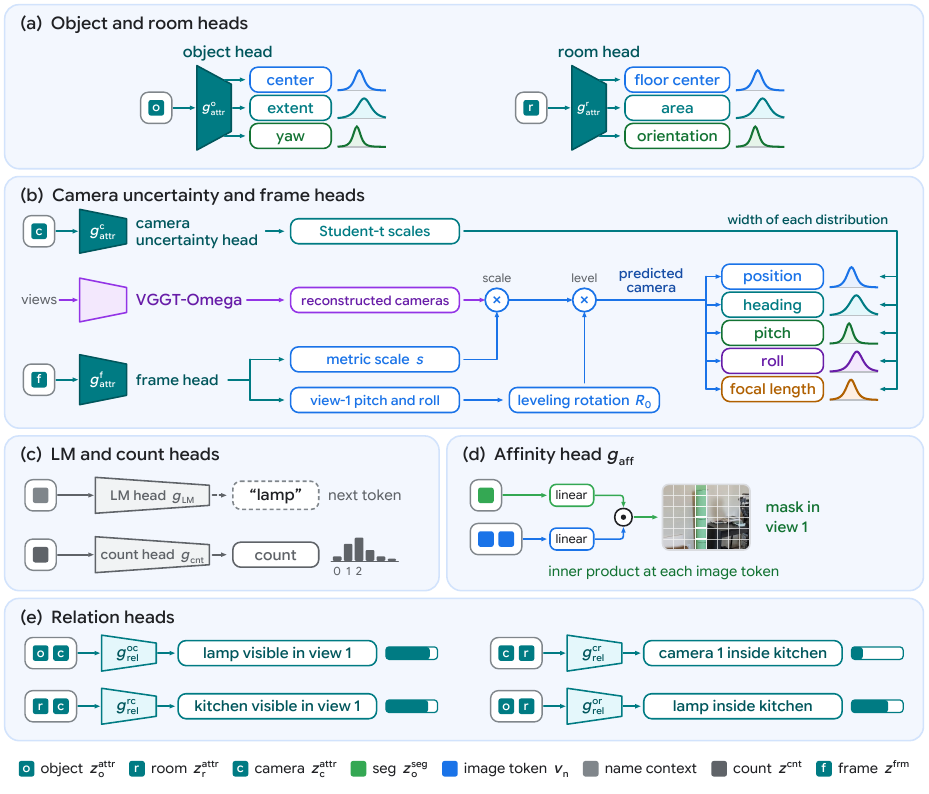}
\captionsetup{hypcap=false}\captionof{figure}{\textbf{BEEP decoder heads.} Following Fig.~\ref{fig:tokens}b, each lane maps its input latent(s) through a lightweight head to structured belief outputs. (a)~Object and room MLP heads predict continuous Student-$t$ marginals. (b)~For unposed views, VGGT-Omega reconstructs cameras in view~$1$'s frame without metric scale or gravity direction. The frame head predicts the metric scale $s$ and view~$1$'s pitch and roll (giving the leveling rotation $R_0$), Eq.~\eqref{eq:cam_align} yields the predicted camera, and the camera uncertainty head supplies its per-attribute scales. (c)~The LM and count heads decode entity names and the count distribution. (d)~The affinity head scores per-token 2D instance masks. (e)~Four relation heads score pairwise visibility and room membership. Curves, bars, and masks are illustrative.}
\label{fig:heads}
\end{minipage}\end{center}

\paragraph{Objects and rooms.}
The object head $g_{\rm attr}^{\rm o}$ maps $z_o^{\rm attr}$ to the Student-$t$ parameters of box center, log extents, and yaw, and the room head $g_{\rm attr}^{\rm r}$ maps $z_r^{\rm attr}$ to those of floor center, log area, and wall orientation (Fig.~\ref{fig:heads}a). Both use the MLP head architecture in Table~\ref{tab:supp_arch}, predicting each attribute's location $\mu$ and log scale $\log\sigma$ alongside a learned degrees-of-freedom parameter $\nu_j$ per attribute group.

\paragraph{Frame and cameras.}
\label{sec:supp_camera}
When camera poses are supplied as input, camera queries return the given poses directly.
Without input poses, frozen VGGT-Omega~\cite{wang2026vggtomega} reconstructs the camera-to-world rotation $\tilde{R}_v \in \mathrm{SO}(3)$ and camera center $\tilde{\mathbf{C}}_v \in \mathbb{R}^3$ of each view~$v$ in the coordinate frame of view~$1$, up to an unknown scale and without a gravity direction.
We pass the frame latent $z^{\rm frm}$ through the frame head $g_{\rm attr}^{\rm f}$ to predict the metric scale $s > 0$, the pitch and roll of view~$1$---which define the gravity-leveling rotation $R_0 \in \mathrm{SO}(3)$---and the height $h_1$ of camera~$1$ above the floor.
We then center at view~$1$ ($\tilde{\mathbf{C}}_1$), scale, and level the reconstructed cameras to obtain the aligned camera-to-world rotation $R_v$ and metric center $\mathbf{C}_v$ of each view~$v$ in the metric, gravity-aligned frame of view~$1$ (Fig.~\ref{fig:heads}b):
\begin{equation}
    \mathbf{C}_v = s\, R_0 \bigl(\tilde{\mathbf{C}}_v - \tilde{\mathbf{C}}_1\bigr),
    \qquad
    R_v = R_0\, \tilde{R}_v.
    \label{eq:cam_align}
\end{equation}
Throughout the paper, we refer to $(R_v, \mathbf{C}_v)$ as the \emph{predicted camera} of \ours, taking its focal length directly from VGGT-Omega. 

Because VGGT-Omega does not output calibrated Student-$t$ scales in our metric frame, we also pass each view's camera latent $z_c^{\rm attr}$ through the camera uncertainty head $g_{\rm attr}^{\rm c}$, trained with the Student-$t$ likelihood of the ground-truth camera (position, heading, pitch, roll, and focal length). At inference, its predicted locations are superseded by the lower-error aligned VGGT-Omega cameras $(R_v, \mathbf{C}_v)$, while its learned scales supply the reported uncertainty and $95\%$ horizontal radius $\rcal$ of the predicted camera (Table~\ref{tab:camera}). Sec.~\ref{sec:supp_camacc} evaluates our camera predictions.

\paragraph{Names and counts.}
The LM head $g_{\rm LM}$ maps the state of the last name token to next-token logits, and the count head $g_{\rm cnt}$ maps $z^{\rm cnt}$ to the parameters $\bm{\eta}$ of the count distribution $p(N;\,\bm{\eta})$ of Eq.~\eqref{eq:supp_count} (Fig.~\ref{fig:heads}c).

\paragraph{Mask affinity.}\label{sec:supp_aff}
The affinity head $g_{\rm aff}$ predicts the 2D mask affinity of an object $o$ across all image tokens $v_n$ by projecting $z_o^{\rm seg}$ and $v_n$ via $Q, D : \mathcal{Z} \to \mathbb{R}^{d_p}$ ($d_p = 256$, Table~\ref{tab:supp_arch}) and taking their scaled inner product (Fig.~\ref{fig:heads}d):
\begin{equation}
    A_{o,n} = \frac{Q(z_o^{\rm seg})^\top D(v_n)}{\sqrt{d_p}} + b_{\rm aff},
    \qquad
    p_{o,n} = \operatorname{sigmoid}(A_{o,n}),
    \label{eq:supp_aff}
\end{equation}
where $b_{\rm aff}$ is a learned scalar bias, $A_{o,n}$ is the affinity logit, and $p_{o,n}$ is the probability that image token $n$ belongs to the mask of object $o$.

\paragraph{Relations.}
We pass the attribute latents $(z_k^{\rm attr}, z_m^{\rm attr})$ of two entities, in order, through the relation head $g_{\rm rel}^{\lambda}$ of their relation $\lambda$ to predict the probability $\rho^\lambda_{k,m}$ that the relation holds (Fig.~\ref{fig:heads}e). The head applies separate LayerNorm-and-linear projections $L_\lambda, R_\lambda : \mathcal{Z} \to \mathbb{R}^{d_p}$ and combines them:
\begin{equation}
  \mathbf{u}_k = L_\lambda(z_k^{\rm attr}), \qquad \mathbf{v}_m = R_\lambda(z_m^{\rm attr}), \qquad
  \rho^\lambda_{k,m} = \operatorname{sigmoid}\!\left(w_\lambda^\top \operatorname{GELU}\!\Bigl(\mathbf{u}_k + \mathbf{v}_m + \frac{\mathbf{u}_k \odot \mathbf{v}_m}{\sqrt{d_p}}\Bigr) + b_\lambda\right),
  \label{eq:supp_rel}
\end{equation}
with $w_\lambda \in \mathbb{R}^{d_p}$, $b_\lambda \in \mathbb{R}$, and elementwise product $\odot$. The four relations are an object visible in a view (oc), a room visible in a view (rc), a camera inside a room (cr), and an object inside a room (or). Visibility and room membership are separate relations because a camera in a hallway can see into a kitchen through a doorway without standing inside it.

\paragraph{Observed probability.}\label{sec:supp_pobs}
Combining the visibility relations of an entity $k$ over the $t$ views gives the probability that at least one view shows it,
\begin{equation}
  p^{\rm obs}_k = 1 - \prod_{v=1}^{t} \bigl(1 - \rho_{k,v}\bigr),
  \label{eq:supp_pobs}
\end{equation}
where $\rho_{k,v}$ is the probability that entity $k$ is visible in view $v$. Throughout the paper we define an entity to be observed when $p^{\rm obs}_k \ge 0.5$.

\subsection{Output Distributions}
\label{sec:supp_densities}\label{sec:supp_count}

\paragraph{Real-valued attributes.}
Each real-valued attribute $a \in \mathbb{R}$ is modeled by a Student-$t$ density with predicted location $\mu \in \mathbb{R}$, predicted scale $\sigma > 0$, and a learned per-group degrees-of-freedom parameter $\nu > 2$ (ensuring finite variance):
\begin{equation}
  t_{\nu}(a;\, \mu, \sigma) = \frac{\Gamma\bigl(\frac{\nu + 1}{2}\bigr)}{\Gamma\bigl(\frac{\nu}{2}\bigr) \sqrt{\nu \pi}\, \sigma} \Bigl(1 + \frac{(a - \mu)^2}{\nu \sigma^2}\Bigr)^{-\frac{\nu + 1}{2}}.
  \label{eq:supp_student}
\end{equation}
The scale is predicted as a bounded $\log\sigma$, which keeps it positive over uncertainties from centimeters to meters. Extents, areas, the focal ratio and the metric scale are themselves modeled in log space, because they are positive and their errors are relative. Sec.~\ref{sec:supp_unc_quality} compares Student-$t$ with a Gaussian likelihood and evaluates $\rcal$ calibration.

\paragraph{Periodic angles.}
Object yaw, room orientation, and camera heading are periodic with periods $P = \pi$, $\pi/2$, and $2\pi$, respectively. Each head predicts a 2D direction vector $\mathbf{u} = (u_1, u_2)$ and a scale smoothly bounded below $P/2$, paired with a learned per-group tail parameter $\nu > 1$. Wrapping $t_\nu$ onto the circle of period $P$ sums its density over all periodic shifts (evaluated in practice by centering at the principal residual $d(\theta, \mu) = ((\theta - \mu + P/2) \bmod P) - P/2$ and truncating to $|n| \le 8$):
\begin{equation}
  \mu = \frac{P}{2\pi}\operatorname{atan2}(u_2, u_1),
  \qquad
  p_{\rm wrap}(\theta;\, \mu, \sigma, \nu, P) = \sum_{n \in \mathbb{Z}} t_{\nu}\bigl(\theta - \mu + nP;\, 0, \sigma\bigr).
  \label{eq:supp_wrapped}
\end{equation}
Camera pitch and roll are unwrapped and follow Eq.~\eqref{eq:supp_student}.

\paragraph{Count distribution.}
For a specification $\mathbf{s}$ with true count $N \in \mathbb{N}_0$, the count head outputs $\bm{\eta} = (\pi_{\mathbf{s}}, \mu_{\mathbf{s}}, \sigma_{\mathbf{s}})$: the presence probability $\pi_{\mathbf{s}} = \Pr(N > 0)$ together with the location and scale of a continuous log-count Student-$t$ variable $X \sim t_{\nu_N}(\mu_{\mathbf{s}}, \sigma_{\mathbf{s}})$ with shared learned $\nu_N > 2$ ($\nu_N = 4.00$ in the trained model). Discretizing $X$ at half-integers defines the count distribution:
\begin{equation}
    p(N = n;\, \bm{\eta}) =
    \begin{cases}
        1 - \pi_{\mathbf{s}}, & n = 0, \\[4pt]
        \displaystyle \pi_{\mathbf{s}}\,
        \frac{\Pr\bigl[\log(n - \tfrac12) < X \le \log(n + \tfrac12)\bigr]}{\Pr\bigl[X > \log\tfrac12\bigr]}, & n \ge 1.
    \end{cases}
    \label{eq:supp_count}
\end{equation}

\subsection{Box Refinement}
\label{sec:app_fnc2}
Regressing a 3D box directly from a single entity latent $z_o^{\rm attr}$ captures semantics and coarse placement accurately enough for question answering, but tight 3D IoU in 3D grounding benefits from snapping each box onto pixel-accurate 3D surfaces observed in the views. Because frozen VGGT-Omega already runs during view encoding, its depth maps and camera rays supply dense 3D geometry at inference with no additional backbone pass.

For each decoded candidate $k$ of a \texttt{FIND} query, the object head predicts a Student-$t$ box distribution $p_k(\mathbf{b})$ over the 7-DoF box $\mathbf{b} = (\mathbf{c}, \boldsymbol{\ell}, \psi)$ (with location $\bm{\mu}_k$ and scales $\bm{\sigma}_k$, playing the role of the prior in Eq.~\eqref{eq:map_align}), and the affinity head predicts a per-token appearance logit $A_{k,n}$ (Eq.~\eqref{eq:supp_aff}). Inference-time refinement proceeds in four stages matching Fig.~\ref{fig:steps_dec}: (a)~lift image tokens to 3D points, (b)~carve observed free space from camera rays, (c)~assign 3D points exclusively to candidates using appearance affinity and the head-predicted box distribution, and (d)~optimize each candidate's box location $\bm{\mu}_k$ while leaving its predicted scales unchanged.

\begin{center}
\begin{minipage}{\linewidth}\centering
\includegraphics[width=.97\linewidth,trim=0 0 0 19bp,clip]{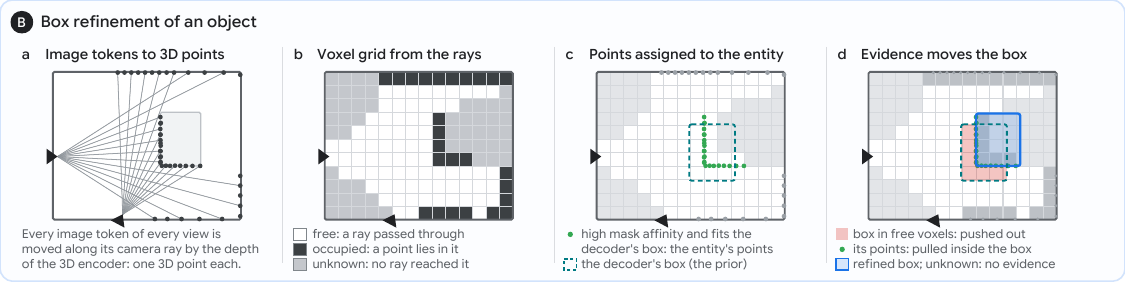}
\captionsetup{hypcap=false}\captionof{figure}{\textbf{Inference-time box refinement.} (a)~Image tokens are lifted to 3D points via VGGT-Omega depth. (b)~Camera rays carve observed free space $\mathcal{F}$ (white), leaving occluded/unseen space unknown (gray). (c)~Candidates compete for 3D points using patch affinity and the head-predicted box distribution. (d)~Each box location is refined by maximizing Eq.~\eqref{eq:map_obj}, combining the head's Student-$t$ distribution, assigned 3D points, and free-space penalty.}
\label{fig:steps_dec}
\end{minipage}
\end{center}

\paragraph{(a)~Lifting image tokens to 3D points.}
To align boxes with observed surfaces in \ours's metric frame, each image token $n$ in view $v$ is lifted to a single 3D point (Fig.~\ref{fig:steps_dec}a):
\begin{equation}
  \mathbf{x}_n = \mathbf{C}_v + s\, R_v\, \tilde{\mathbf{x}}_n,
  \label{eq:lift}
\end{equation}
where $\tilde{\mathbf{x}}_n$ is the token's 3D position in camera~$v$'s frame, taken as the per-axis median of its back-projected VGGT-Omega depth pixels for robustness to depth noise. When input camera poses are provided, $(R_v, \mathbf{C}_v)$ are the given cameras and $s$ is fitted by least squares to their centers (falling back to the frame head's scale for a single view or pure rotation). Without input poses, $(R_v, \mathbf{C}_v)$ and $s$ are the predicted cameras and metric scale of Eq.~\eqref{eq:cam_align}. When ground-truth sensor depth is supplied with poses, both the 3D points and free space are built from sensor depth.

\paragraph{(b)~Carving observed free space.}
Camera depth rays provide negative geometric evidence: any 3D point that lies strictly in front of a view's measured depth by more than a small depth margin was seen through by that camera and cannot lie inside a solid object. Voxels passing this ray test in any view form the observed free-space set $\mathcal{F}$ on a $10$\,cm voxel grid (white in Fig.~\ref{fig:steps_dec}b). Because voxels behind measured surfaces or outside all camera frustums are unknown (gray in Fig.~\ref{fig:steps_dec}b) and excluded from $\mathcal{F}$, occluded back faces of visible objects and unseen objects behind walls incur zero penalty.

\paragraph{(c)~Assigning 3D points to candidates.}
To identify which lifted 3D points belong to candidate $k$, we combine its 2D mask affinity $A_{k,n}$ (which separates nearby clutter) with the log-probability that $\mathbf{x}_n$ falls inside its head-predicted box distribution (which disambiguates same-category instances and depth outliers, Fig.~\ref{fig:steps_dec}c):
\begin{equation}
  \gamma_{k,n} = \operatorname{sigmoid}\!\Bigl(A_{k,n} + \sum_{j=1}^{3} \log \Phi\!\Bigl(\frac{h_{k,j} - |q_{k,n,j}|}{\tau_{k,j}}\Bigr)\Bigr),
  \qquad
  \tau_{k,j} = s_p + \sqrt{(\sigma_{k,j}^c)^2 + (h_{k,j}\,\sigma_{k,j}^\ell)^2},
  \label{eq:assign}
\end{equation}
where $\Phi$ is the standard normal CDF, $\mathbf{q}_{k,n} = R_z(\psi_k)^\top (\mathbf{x}_n - \mathbf{c}_k)$ and $\mathbf{h}_k = \tfrac{1}{2}\exp(\boldsymbol{\ell}_k)$ are the point coordinates and half-extents in the predicted box $\bm{\mu}_k = (\mathbf{c}_k, \boldsymbol{\ell}_k, \psi_k) = (\bm{\mu}^c_k, \bm{\mu}^\ell_k, \mu^\psi_k)$'s frame, and $\tau_{k,j}$ combines the $2$\,cm point-noise scale $s_p$ with the predicted center and half-extent scales. Each token is assigned exclusively to the candidate with the largest $\gamma_{k,n} \ge 0.5$, forming its assigned point set $\mathcal{I}_k$. Candidates with fewer than $2$ assigned tokens take $\mathcal{I}_k = \emptyset$, keep their predicted extents, and refine only center and yaw.

\paragraph{(d)~MAP box optimization.}
Each candidate's box $\mathbf{b} = (\mathbf{c}, \boldsymbol{\ell}, \psi)$ is refined independently as a maximum a posteriori (MAP) estimate, by maximizing the objective of Eq.~\eqref{eq:map_align} (Fig.~\ref{fig:steps_dec}d):
\begin{equation}
  \hat{\mathbf{b}}_k = \argmax_{\mathbf{b}}\bigl\{\log p_k(\mathbf{b}) + \mathcal{J}_k(\mathbf{b})\bigr\},
  \qquad
  \mathcal{J}_k(\mathbf{b}) = \sum_{n \in \mathcal{I}_k} \gamma_{k,n} \log P_{\text{in}}(\mathbf{x}_n \mid \mathbf{b}) \;-\; w_{\text{free}}\, d_{\text{free}}(\mathbf{b}),
  \label{eq:map_obj}
\end{equation}
where:

  \begin{equation}
    \log p_k(\mathbf{b}) = \sum_{j=1}^{3} \log t_{\nu^c}\!\bigl(c_j;\, \mu^c_{k,j}, \sigma^c_{k,j}\bigr) + \sum_{j=1}^{3} \log t_{\nu^\ell}\!\bigl(\ell_j;\, \mu^\ell_{k,j}, \sigma^\ell_{k,j}\bigr) + \log t_{\nu^\psi}\!\bigl(d(\psi, \mu^\psi_k);\, 0, \sigma^\psi_k\bigr).
    \label{eq:box_prior}
  \end{equation}
  Here $t_\nu$ and $d(\psi, \mu^\psi_k)$ are the Student-$t$ density and wrapped residual ($P = \pi$) of Sec.~\ref{sec:supp_densities} (using the $n = 0$ principal-branch approximation around $\mu^\psi_k$). Each coordinate is anchored to its predicted location $\mu$ inversely weighted by its predicted scale $\sigma$, while heavy Student-$t$ tails allow genuine geometric shifts without exploding gradients.
  \begin{equation}
    P_{\text{in}}(\mathbf{x} \mid \mathbf{b}) = \prod_{j=1}^{3} \Phi\!\Bigl(\frac{h_j - q_j}{s_p}\Bigr)\,\Phi\!\Bigl(\frac{h_j + q_j}{s_p}\Bigr).
    \label{eq:soft_box}
  \end{equation}
  Here $\mathbf{q} = R_z(\psi)^\top (\mathbf{x} - \mathbf{c})$ and $\mathbf{h} = \tfrac{1}{2}\exp(\boldsymbol{\ell})$ are the point coordinates and half-extents in the candidate box's local frame. The two factors relax $|q_j| \le h_j$ into smooth tests for $q_j \le h_j$ and $q_j \ge -h_j$ under the point-noise scale $s_p = 2$\,cm (keeping gradients smooth at $q_j = 0$), pulling the box around its assigned 3D points weighted by $\gamma_{k,n}$.

  \begin{equation}
    d_{\text{free}}(\mathbf{b}) = \frac{1}{|\mathcal{G}(\mathbf{b})|} \sum_{\mathbf{g} \in \mathcal{G}(\mathbf{b})} \mathbb{I}\bigl[\mathbf{g} \notin \mathcal{E}_k\bigr]\, \phi_{\text{free}}(\mathbf{g}).
    \label{eq:dfree}
  \end{equation}
  $\mathcal{G}(\mathbf{b})$ is a regular $3{\times}3{\times}3$ sample grid inside the box, $\phi_{\text{free}}(\mathbf{g})$ is the distance from $\mathbf{g}$ to the nearest non-free voxel, weighted in Eq.~\eqref{eq:map_obj} by $w_{\text{free}} = 10\,\text{m}^{-1}$, and $\mathcal{E}_k$ is the bounding box spanning candidate $k$'s assigned 3D points in the predicted box's frame. Exempting samples inside $\mathcal{E}_k$ prevents camera rays passing through open or hollow furniture.

Eq.~\eqref{eq:map_obj} is maximized with L-BFGS~\cite{liu1989lbfgs} (up to $50$ iterations) starting from $\bm{\mu}_k$. Log extents are smoothly bounded via $\tanh$ to stay near $\bm{\mu}_k$, which prevents single-sided views of partially seen or thin objects from stretching unobserved dimensions unboundedly. Because the object head is already conditioned on all input views, refinement updates only the box location $\hat{\mathbf{b}}_k$ and leaves the head's predicted scales $\bm{\sigma}_k$ and tail parameters $\nu$ unchanged.

\subsection{Training Loss Details}
\label{sec:app_loss}
Given views $h_t = (I_1, \dots, I_t)$ and a query $\mathcal{Q}$ of \texttt{FIND} and \texttt{ROOM} specifications $\mathbf{s} = (\mathbf{w}, K)$ (trained with $K = N$), the training objective extends the specification loss $\mathcal{L}_{\mathbf{s}}$ of Eq.~\eqref{eq:loss} with camera, frame, and image-token losses:
\begin{align}
  \mathcal{L} &= \frac{1}{|\mathcal{Q}|} \sum_{\mathbf{s} \in \mathcal{Q}} \mathcal{L}_{\mathbf{s}}
    + 0.5\, \mathcal{L}_{\text{cam}} + \mathcal{L}_{\text{frame}} + \mathcal{L}_{\text{key}},
  \label{eq:loss_full} \\[4pt]
  \mathcal{L}_{\mathbf{s}} &= \mathcal{L}_{\text{count}}
    + \sum_{k=1}^{K} \bigl[\mathcal{L}^{k}_{\text{name}} + \mathcal{L}^{k}_{\text{seg}} + \mathcal{L}^{k}_{\text{attr}}\bigr]
    + \sum_{k, m} \mathcal{L}^{km}_{\text{rel}}.
  \label{eq:loss_spec}
\end{align}
Each sum over tokens, entities, coordinates, or pairs is normalized by the number of supervised entries, and loss terms apply only where ground truth is defined (masks for objects only, and camera position and heading for views $v > 1$, since view~$1$ defines the coordinate frame).

\paragraph{Same-name Hungarian matching.}
When a scene contains multiple objects of the same name (e.g., several chairs), there is no canonical ordering among them, and supervising them in a fixed order would penalize valid permutations of the decoded slots. Because teacher forcing fixes every slot's name $\mathbf{y}_k$, this ambiguity arises only among objects sharing a name within a \texttt{FIND} specification, while rooms retain their data order. For each same-name group, we score every candidate pairing between a decoded slot and a ground-truth object by how well the slot's predicted 3D box (center and log-extent Student-$t$ NLL, Eq.~\eqref{eq:supp_student}), 2D mask (Eq.~\eqref{eq:supp_seg_loss}), and per-view visibility (mean BCE across the $t$ views) fit that target. Under detached predictions, the Hungarian algorithm~\cite{kuhn1955hungarian} selects the one-to-one assignment with the lowest total pairing cost, and all entity losses below evaluate each slot against its assigned target.

\paragraph{Count and name losses.}
From $\bm{\eta} = (\pi_{\mathbf{s}}, \mu_{\mathbf{s}}, \sigma_{\mathbf{s}})$ predicted by $g_{\text{cnt}}(z^{\text{cnt}})$ (Eq.~\eqref{eq:supp_count}) and the learned degrees of freedom $\nu_N$, the count loss supervises presence and continuous log-count:
\begin{equation}
  \mathcal{L}_{\text{count}} =
  \begin{cases}
    -\log(1 - \pi_{\mathbf{s}}), & N = 0, \\[4pt]
    -\log\pi_{\mathbf{s}} - \log t_{\nu_N}(\log N;\, \mu_{\mathbf{s}}, \sigma_{\mathbf{s}}), & N \ge 1,
  \end{cases}
  \label{eq:supp_count_loss}
\end{equation}
keeping only the presence term $-\log\pi_{\mathbf{s}}$ when a matching entity carries a group or uncountable label (Sec.~\ref{sec:supp_naming}). The name loss $\mathcal{L}^{k}_{\text{name}}$ is the teacher-forced token cross-entropy of $g_{\text{LM}}$ over the ground-truth name tokens $\mathbf{y}_k$ in fixed data order (Sec.~\ref{sec:supp_specsample}).

\paragraph{Attribute, camera, and frame losses.}
For a continuous scalar attribute $a$ with predicted parameters $\bm{\phi} = (\mu, \sigma, \nu)$, and a periodic angle $\theta$ of period $P$, we apply the $\beta$-weighted Student-$t$ NLL~\cite{seitzer2022betanll} with $\beta = 0.5$:
\begin{align}
  \ell_{\beta}(a;\, \bm{\phi}) &= -\operatorname{sg}(\sigma^{2\beta})\log t_{\nu}(a;\, \mu, \sigma),
  \label{eq:tnll} \\[4pt]
  \ell^{\rm wrap}_{\beta}(\theta;\, \bm{\phi}, P) &= -\operatorname{sg}(\sigma^{2\beta})\log p_{\rm wrap}(\theta;\, \mu, \sigma, \nu, P),
  \label{eq:tnll_wrap}
\end{align}
where $\operatorname{sg}$ stops gradients through $\sigma^{2\beta}$ while keeping gradients through $\sigma$ inside $t_\nu$ and $p_{\rm wrap}$ (Eqs.~\eqref{eq:supp_student}--\eqref{eq:supp_wrapped}). Using the attributes of Table~\ref{tab:supp_symbols}, the entity, camera, and frame losses are
\begin{align}
  \mathcal{L}^{k}_{\text{attr}} &=
  \begin{cases}
    \ell_{\text{ctr}} + \ell_{\text{ext}} + 0.5\,\ell_{\text{yaw}}, & \text{object}, \\[4pt]
    \ell_{\text{ctr}} + \ell_{\text{area}} + 0.5\,\ell_{\text{ori}}, & \text{room},
  \end{cases}
  \label{eq:loss_branch} \\[6pt]
  \mathcal{L}_{\text{cam}} &= \ell_{\text{pos}} + \ell_{\text{head}} + \ell_{\text{pitch}} + \ell_{\text{roll}} + \ell_{\text{focal}},
  \label{eq:loss_cam} \\[4pt]
  \mathcal{L}_{\text{frame}} &= \ell_{\text{scale}} + \ell_{\text{pitch}} + \ell_{\text{roll}} + \ell_{\text{height}},
  \label{eq:loss_frame}
\end{align}
where real-valued terms use $\ell_{\beta}$ and periodic-angle terms ($\ell_{\text{yaw}}, \ell_{\text{ori}}, \ell_{\text{head}}$ with periods $\pi, \pi/2, 2\pi$) use $\ell^{\rm wrap}_{\beta}$. The target for $s$ is the median ratio of ground-truth depth to VGGT-Omega depth, over the image tokens of the sequence where both depths are valid. For object boxes with horizontal extents $(L, W)$ and yaw $\psi$, extent and yaw losses account for the $90^\circ$ symmetry $(L, W, \psi) \equiv (W, L, \psi + \pi/2)$ by weighting both equivalent forms by their detached extent likelihoods.

\paragraph{Mask loss.}
For each object slot $k$, the predicted \tok{seg} mask $p_k = \{p_{k,n}\}$ with $p_{k,n} = \operatorname{sigmoid}(A_{k,n})$ (Eq.~\eqref{eq:supp_aff}) is supervised against the ground-truth per-token pixel-coverage mask $M_k = \{M_{k,n}\}$ ($M_{k,n} \in [0, 1]$):
\begin{equation}
  \mathcal{L}^{k}_{\text{seg}} = \operatorname{BCE}\bigl(p_k,\, M_k\bigr) + \operatorname{Dice}\bigl(p_k,\, M_k\bigr),
  \label{eq:supp_seg_loss}
\end{equation}
with BCE averaged over image tokens and Dice averaged over views in which object $k$ is visible.

\paragraph{Relation loss.}
For each supervised ordered pair $(k, m)$---entities paired with view cameras $v \in \{1, \dots, t\}$ for object/room visibility (\text{oc}, \text{rc}) and camera-in-room membership (\text{cr}), and objects paired with rooms from \texttt{ROOM()} in $\mathcal{Q}$ for object-in-room membership (\text{or})---let $\lambda = \lambda(k, m) \in \{\text{oc}, \text{rc}, \text{cr}, \text{or}\}$ denote the unique predicate matching their entity types (Eq.~\eqref{eq:supp_rel}) with true label $r^{\lambda}_{k,m} \in \{0, 1\}$:
\begin{equation}
  \mathcal{L}^{km}_{\text{rel}} = 0.3\, \operatorname{BCE}\bigl(\rho^{\lambda}_{k,m},\, r^{\lambda}_{k,m}\bigr).
  \label{eq:supp_rel_loss}
\end{equation}

\paragraph{Contrastive key loss.}
To encourage multi-view consistency in patch keys $\hat{\mathbf{k}}_n = D(v_n) / \|D(v_n)\|_2$ (Eq.~\eqref{eq:supp_aff}), a contrastive loss pulls together tokens from the same instance and pushes apart tokens from different instances (sampled balanced across instances, up to $1{,}024$ tokens per sequence):
\begin{equation}
  \mathcal{L}_{\text{key}} = 2\, \mathbb{E}_{\text{same}}\!\bigl[\|\hat{\mathbf{k}}_i - \hat{\mathbf{k}}_j\|_2^2\bigr]
  + \mathbb{E}_{\text{diff}}\!\bigl[\max\bigl(0,\, 1 - \|\hat{\mathbf{k}}_i - \hat{\mathbf{k}}_j\|_2\bigr)^2\bigr].
  \label{eq:supp_key_loss}
\end{equation}

\subsection{Optimization Settings}
\label{sec:app_optim}
Table~\ref{tab:optim} summarizes the optimization hyperparameters, parameter groups, and compute budget of the trained $4$B \ours model. Training runs for a single epoch ($10{,}024$ updates) over the $641{,}533$ sequences, bucketed by similar view counts (bucket width $4$ views) to minimize padding overhead. All specifications of a sequence are evaluated in one forward pass over the shared view prefix.

\begin{center}
\begin{minipage}{\linewidth}
\captionsetup{hypcap=false}\captionof{table}{\textbf{Optimization settings} for the $4$B \ours model. Parameter counts report trainable parameters per optimizer group, matching the module breakdown in Table~\ref{tab:supp_arch} ($4.37$B trained, $1.48$B frozen).}
\label{tab:optim}
\centering\footnotesize
\setlength{\tabcolsep}{4pt}\renewcommand{\arraystretch}{1.20}\setlength{\extrarowheight}{0pt}
\setlength{\aboverulesep}{0pt}\setlength{\belowrulesep}{0pt}
\begin{tabular}{@{}L{0.28\linewidth}!{\color{black!15}\vrule}L{\dimexpr 0.72\linewidth-2\tabcolsep-0.4pt\relax}@{}}
  \toprule
  \textbf{Setting} & \textbf{Value} \\
  \midrule
  \multicolumn{2}{@{}l@{}}{\textbf{Model and parameter groups}} \\[1pt]
  Initialization & Pretrained Qwen3.5-4B, with all new heads and 3D fusion layers from scratch \\
  \rowcolor{rowshade!60}
  Frozen modules & VLM vision encoder ($334$M), VGGT-Omega ($1.14$B) \\
  Trained, lr $10^{-5}$, wd $0.01$ & Language-model backbone ($4.21$B), 3D feature fusion ($132$M) \\
  \rowcolor{rowshade!60}
  Trained, lr $10^{-4}$, wd $0$ & Decoder heads ($g_{\rm attr}^{\rm o,r,c,f}$, $g_{\rm cnt}$, $g_{\rm rel}^{\lambda}$) and Pl\"ucker MLP ($27.4$M) \\
  Trained, lr $3 \times 10^{-4}$, wd $0$ & Affinity head $g_{\rm aff}$ ($1.3$M) \\
  \midrule
  \multicolumn{2}{@{}l@{}}{\textbf{Optimization}} \\[1pt]
  Optimizer & AdamW ($\beta_1 = 0.9$, $\beta_2 = 0.999$, $\epsilon = 10^{-8}$) \\
  \rowcolor{rowshade!60}
  Schedule & Linear warm-up over $300$ updates, cosine decay to $0$ \\
  Updates & $10{,}024$ (one epoch over $641{,}533$ sequences) \\
  \rowcolor{rowshade!60}
  Batch size & $64$ sequences per update ($32$ GPUs $\times$ $1$ sequence $\times$ $2$ accumulation steps) \\
  Gradient clipping & Global norm $1.0$ \\
  \rowcolor{rowshade!60}
  Precision & bfloat16, gradient checkpointing, ZeRO stage~2 \\
  \midrule
  \multicolumn{2}{@{}l@{}}{\textbf{Inputs and compute}} \\[1pt]
  Input views & $1$ to $64$ views, long edge $512$\,px ($192$ image tokens per $4{:}3$ view) \\
  \rowcolor{rowshade!60}
  Context limit & $32{,}768$ tokens (shared view prefix plus longest specification branch) \\
  Hardware and compute & $32$ H100 ($80$\,GB) GPUs across $4$ nodes, $\approx 23$ hours of active updates, peak $32.6$\,GB/GPU \\
  \bottomrule
\end{tabular}
\end{minipage}
\end{center}

\clearpage
\subsection{Ablation Experiment Settings}
\label{sec:app_ablmodels}
Tables~\ref{tab:ablation} and~\ref{tab:twobytwo} compare separately trained models, while Table~\ref{tab:infer} holds the model fixed and varies what the agent receives.

\paragraph{Trained models.}
Table~\ref{tab:abl_models} summarizes every trained model in Tables~\ref{tab:ablation} and~\ref{tab:twobytwo} (the ``$-$ box refinement'' and ``Affinity-only assignment'' rows of Table~\ref{tab:ablation} evaluate the full \ours checkpoint at inference without retraining). Quarter-data models train for $2{,}500$ updates over $160$k sequences sampled in the domain proportions of Table~\ref{tab:data}, from the same initialization and optimization settings as Table~\ref{tab:optim}. Question-input models replace specifications with $1.24$M natural-language questions over these sequences covering counts, sizes, distances, directions, appearance order, and room areas.

\begin{center}
\begin{minipage}{\linewidth}
\captionsetup{hypcap=false}\captionof{table}{\textbf{Trained models of Tables~\ref{tab:ablation} and~\ref{tab:twobytwo}.} All quarter-data models share the same $160$k sequences and $2{,}500$-update schedule. Table~\ref{tab:twobytwo} crosses the two head types (point vs.\ uncertainty) with the two target sets (visible only vs.\ all scene objects).}
\label{tab:abl_models}
\centering\footnotesize
\setlength{\tabcolsep}{3.5pt}\renewcommand{\arraystretch}{1.22}\setlength{\extrarowheight}{0pt}
\setlength{\aboverulesep}{0pt}\setlength{\belowrulesep}{0pt}
\begin{tabular}{@{}L{0.245\linewidth}!{\color{black!15}\vrule}L{0.135\linewidth}L{0.115\linewidth}L{0.220\linewidth}L{\dimexpr 0.285\linewidth-8\tabcolsep-0.4pt\relax}@{}}
  \toprule
  \textbf{Model} & \textbf{Data} & \textbf{Input} & \textbf{Heads and loss} & \textbf{Supervision targets} \\
  \midrule
  \multicolumn{5}{@{}l@{}}{\textbf{Cumulative ablation chain (Table~\ref{tab:ablation})}} \\[1pt]
  Ours & Full ($642$k) & Specs. & Uncertainty (Student-$t$) & All scene objects \\
  \rowcolor{rowshade!60}
  \quad $-$ full training data & Quarter ($160$k) & Specs. & Uncertainty (Student-$t$) & All scene objects \\
  \quad $-$ unseen-object targets & Quarter ($160$k) & Specs. & Uncertainty (Student-$t$) & Visible objects only \\
  \rowcolor{rowshade!60}
  \quad $-$ uncertainty heads & Quarter ($160$k) & Specs. & Point ($L_1$) & Visible objects only \\
  \quad $-$ query-based input & Quarter ($160$k) & Questions & Point ($L_1$) & Question-relevant entities \\
  \midrule
  \multicolumn{5}{@{}l@{}}{\textbf{Additional variants (Tables~\ref{tab:ablation} and~\ref{tab:twobytwo})}} \\[1pt]
  Point heads, all objects (Tab.~5) & Quarter ($160$k) & Specs. & Point ($L_1$) & All scene objects \\
  \rowcolor{rowshade!60}
  Text-only decoding & Quarter ($160$k) & Questions & LM text only (no heads) & Entity name, center, size, yaw \\
  QA fine-tuning & Quarter ($160$k) & Questions & LM text only (no 3D enc.) & Direct QA answer \\
  \rowcolor{rowshade!60}
  Ours, 9B (Qwen3.5-9B) & Full ($642$k) & Specs. & Uncertainty (Student-$t$) & All scene objects \\
  \bottomrule
\end{tabular}
\end{minipage}
\end{center}

\paragraph{Evaluation protocol (Tables~\ref{tab:ablation} and~\ref{tab:twobytwo}).}
The mAP columns evaluate the object-name queries of Sec.~\ref{sec:exp_unc}, asked once with and once without input poses and scored jointly at IoU $0.25$. Question-input models receive each object query as ``How many \emph{name}(s) are there?'' and their returned entities are scored identically. Rows without box refinement return the raw attribute-head boxes, while affinity-only assignment keeps box refinement using $\gamma_{k,n} = \operatorname{sigmoid}(A_{k,n})$ in Eq.~\eqref{eq:assign}. The QA column reports agent accuracy on $1{,}000$ ReVSI questions from $32$ unposed views (question-input models answer the agent's question once, whereas QA fine-tuning answers directly without an agent). Time per entity measures query latency on one H100 excluding view encoding, divided by the number of returned entities.

\paragraph{Agent ablation protocol (Table~\ref{tab:infer}).}
All \ours rows share the full $4$B checkpoint, the agent settings of Table~\ref{tab:agent_settings}, and identical evaluation sets, varying only what the agent receives. Removing the uncertainty context strips all probabilities, percentile ranges, and $95\%$ radii from replies while keeping entity names, boxes, and point counts. Removing box refinement returns the attribute-head boxes directly, and the observed-only row withholds entities predicted as unobserved ($p^{\rm obs}_k < 0.5$). The state-model-free row runs the agent directly on the input images, and the final two rows replace \ours with GS-Reasoner or Boxer. Passive QA uses the $1{,}000$ ReVSI questions of Table~\ref{tab:ablation}, active tasks average \bench and ReVSI-Active, and grounding averages $500$ expressions each from ScanRefer and Multi3DRefer on $32$ unposed views.

\clearpage
\section{Training Data}
\label{sec:supp_data}
Each training sequence consists of $1$ to $64$ views with ground-truth annotations expressed in the View-1 frame and a set of sampled query specifications. In total, the training set has $641{,}533$ sequences and $17.18$M views ($16.50$M distinct images, as real scan frames can appear in multiple sequences) across simulated houses, real RGB-D scans, and 3DGS reconstructions (Table~\ref{tab:data}).

\begin{center}
\begin{minipage}{\linewidth}
  \captionsetup{hypcap=false}\captionof{table}{\textbf{Composition of the training dataset.} Each sequence contains $1$ to $64$ views. Scenes correspond to houses for simulated sources and captures for real scans, and every source supervises objects, counts, rooms, and cameras. ScanNet and ScanNet++ are sampled to the same number of sequences. Total scenes is omitted because ScanNet++ appears in both real scans and 3DGS.}
  \label{tab:data}
  \centering\footnotesize
  \setlength{\tabcolsep}{6pt}\renewcommand{\arraystretch}{1.15}\setlength{\extrarowheight}{0pt}
  \setlength{\aboverulesep}{0pt}\setlength{\belowrulesep}{0pt}
  \begin{tabular}{@{}l!{\color{black!15}\vrule}rrr@{}}
    \toprule
    \textbf{Source} & \textbf{Scenes} & \textbf{Sequences} & \textbf{Views} \\
    \midrule
    \rowcolor{rowshade!60}
    \textbf{Simulated houses (MolmoSpaces)} & $14{,}625$ & $371{,}486$ & $10.33$M \\
    \quad ProcTHOR-Objaverse & $12{,}624$ & $320{,}581$ & $8.90$M \\
    \quad ProcTHOR-10k & $500$ & $12{,}665$ & $0.36$M \\
    \quad Holodeck-Objaverse & $1{,}501$ & $38{,}240$ & $1.07$M \\
    \midrule
    \rowcolor{rowshade!60}
    \textbf{Real RGB-D scans} & $3{,}857$ & $167{,}587$ & $4.06$M \\
    \quad ScanNet & $833$ & $67{,}035$ & $1.62$M \\
    \quad ScanNet++ & $751$ & $67{,}035$ & $1.62$M \\
    \quad CA-1M & $2{,}107$ & $27{,}931$ & $0.68$M \\
    \quad MultiScan & $166$ & $5{,}586$ & $0.13$M \\
    \midrule
    \rowcolor{rowshade!60}
    \textbf{3DGS reconstructions} & $1{,}322$ & $102{,}460$ & $2.80$M \\
    \quad ScanNet++ & $746$ & $55{,}423$ & $1.57$M \\
    \quad InteriorGS & $576$ & $47{,}037$ & $1.22$M \\
    \midrule
    \textbf{Total} & & $641{,}533$ & $17.18$M \\
    \bottomrule
  \end{tabular}
\end{minipage}
\end{center}

\subsection{Data Sources and Scene Splits}
\label{sec:supp_sources}
Training sequences come from three domains: multi-room simulated houses from MolmoSpaces~\cite{kim2026molmospaces,deitke2022procthor}, real RGB-D scans from ScanNet~\cite{dai2017scannet}, ScanNet++~\cite{yeshwanth2023scannetpp}, CA-1M~\cite{lazarow2025cubify}, and MultiScan~\cite{mao2022multiscan}, and 3DGS reconstructions of ScanNet++ and InteriorGS~\cite{miao2026interiorgs,spatialverse2025interiorgs}. Sequence lengths have a median of $23$ views (interquartile range $12$--$40$). Every sequence carries ground-truth poses and intrinsics, which are provided to the model as input with probability $0.5$ ($49.9\%$ posed sequences) so that one model serves both posed and RGB-only inference.

\paragraph{Scene hold-out.}
No training sequence shares a scene with any benchmark in Tables~\ref{tab:active}--\ref{tab:grounding} (including both splits of \bench and the grounding validation sets), and HM3D is held out completely. For ScanNet, CA-1M, and MultiScan, exclusion covers all captures of the same physical space. An additional $3{,}479$ sequences from held-out scenes are reserved for validation.

\subsection{Data Construction}
\label{sec:supp_seq}
Table~\ref{tab:data_build} lists where the views and the annotations of each domain come from.

\begin{center}
\begin{minipage}{\linewidth}
  \captionsetup{hypcap=false}\captionof{table}{\textbf{Sources of views and annotations across the three training domains.}}
  \label{tab:data_build}
  \centering\footnotesize
  \setlength{\tabcolsep}{4pt}\renewcommand{\arraystretch}{1.20}\setlength{\extrarowheight}{0pt}
  \setlength{\aboverulesep}{0pt}\setlength{\belowrulesep}{0pt}
  \begin{tabular}{@{}L{0.15\linewidth}!{\color{black!15}\vrule}L{0.16\linewidth}L{0.20\linewidth}L{0.27\linewidth}L{\dimexpr 0.22\linewidth-8\tabcolsep-0.4pt\relax}@{}}
    \toprule
    \textbf{Domain} & \textbf{Views} & \textbf{3D boxes} & \textbf{Instance masks} & \textbf{Rooms} \\
    \midrule
    Simulated houses & Rendered camera walks & Oriented box of the asset mesh & From the renderer & House layout \\
    \rowcolor{rowshade!60}
    3DGS scenes & Rendered camera walks & Boxes of the scan (ScanNet++) or scene (InteriorGS) & Mesh ray-casting (ScanNet++), instance Gaussians (InteriorGS) & Floor regions of the scan or scene layout \\
    Real RGB-D scans & Recorded frames & Boxes of the dataset & 2D masks (ScanNet), mesh ray-casting (ScanNet++, MultiScan), depth points inside the box (CA-1M) & Floor regions of the scan \\
    \bottomrule
  \end{tabular}
\end{minipage}
\end{center}

\paragraph{Views.}
Simulated houses and 3DGS scenes are rendered at $640 \times 480$ pixels along random camera walks over the free floor space, with a horizontal field of view drawn per walk from $55^\circ$ to $110^\circ$. In $60\%$ of the walks, the step length, turning, pitch and height follow the statistics of real scan trajectories. In the other $40\%$, they are drawn from broad priors. Simulated houses are rendered by MuJoCo, Filament or Isaac in equal shares, and 3DGS scenes by \texttt{gsplat}, where a walk stays within $1.0$\,m of the capture trajectory of ScanNet++. For real RGB-D scans, the frames of a sequence are sampled from the recorded trajectory, evenly over time ($40\%$), as consecutive frames spaced by a drawn displacement or turn ($40\%$), or without order ($20\%$), skipping frames within $5$\,cm and $5^\circ$ of one already taken. A walk or recording with more than $64$ views is split into consecutive sequences of at most $64$ views.

\paragraph{Annotations.}
Structural categories (walls, floors, ceilings, door/window frames, pillars, beams, baseboards) and generic labels (\texttt{object}, \texttt{remove}, \texttt{split}) are excluded from supervision. An object is marked visible in view $I_v$ if at least $1$ pixel shows it. Rooms are floor polygons carrying a name, area, center, and wall orientation. A camera is inside a room if its position lies in the polygon, an object if its footprint lies in it, and a view shows a room if any ground-truth 3D token point falls inside it (ambiguous boundary cases are masked).

\paragraph{Photometric augmentation.}
During training, every sequence receives sequence-consistent brightness, contrast, and saturation scaling, together with random Gaussian blur, per-view Gaussian pixel noise, and JPEG re-encoding (all disabled on validation). Applying shared color jitter across all views of a sequence preserves multi-view appearance consistency while improving robustness to renderer and sensor variation.

\subsection{Entity Naming Graph}
\label{sec:supp_naming}
Object labels across real scans and simulated assets vary widely, with synonyms (\texttt{trash can}, \texttt{dustbin}), typos (\texttt{office chiar}, \texttt{dustbain}), and mixed granularity (\texttt{armchair}, \texttt{chair}, \texttt{furniture}). Matching raw strings directly during training would drop valid instances, such as leaving an \texttt{armchair} out of \texttt{FIND(chair)}, or would count zero chairs in a room that has an object labeled only as \texttt{furniture}.

\paragraph{Graph construction.}
We build a directed naming graph over the training labels in four steps:
\begin{enumerate}[leftmargin=1.4em,itemsep=1.5pt,topsep=2pt]
  \item \emph{Initial links.} Given WordNet~3.0~\cite{miller1995wordnet} synsets and hypernyms for each label, an LLM proposes its sense, synonyms, broader parent categories (\emph{is-a} links), and ambiguous pairs.
  \item \emph{Second pass.} Every proposed or flagged link ($14{,}411$ pairs) is checked in a second LLM pass, which also marks plural and group labels.
  \item \emph{Visual check.} Unresolved parents and aliases for $984$ frequent ambiguous labels are checked again using up to three image crops per label from the training views, together with a check for missing broad categories on common objects.
  \item \emph{Cleanup and guards.} Ancestor chains for labels with at least $100$ instances are checked to remove bad links. Each name is marked as a valid query wording or kept only as an object label (which keeps typos and malformed strings out of queries) and tagged with its count unit ($10{,}915$ single, $346$ group, $62$ uncountable). Look-alike ``possibly-the-same'' pairs receive directional guards.
\end{enumerate}
The resulting graph holds $11{,}323$ names ($7{,}796$ training labels plus $3{,}527$ added broader categories and spellings, of which $10{,}174$ are well-formed query wordings) merged into $6{,}359$ concepts across $2{,}626$ synonym sets, linked by $13{,}391$ accepted \emph{is-a} edges and $1{,}501$ directional guards.

\begin{center}
\begin{minipage}{\linewidth}\centering
  \includegraphics[width=\linewidth]{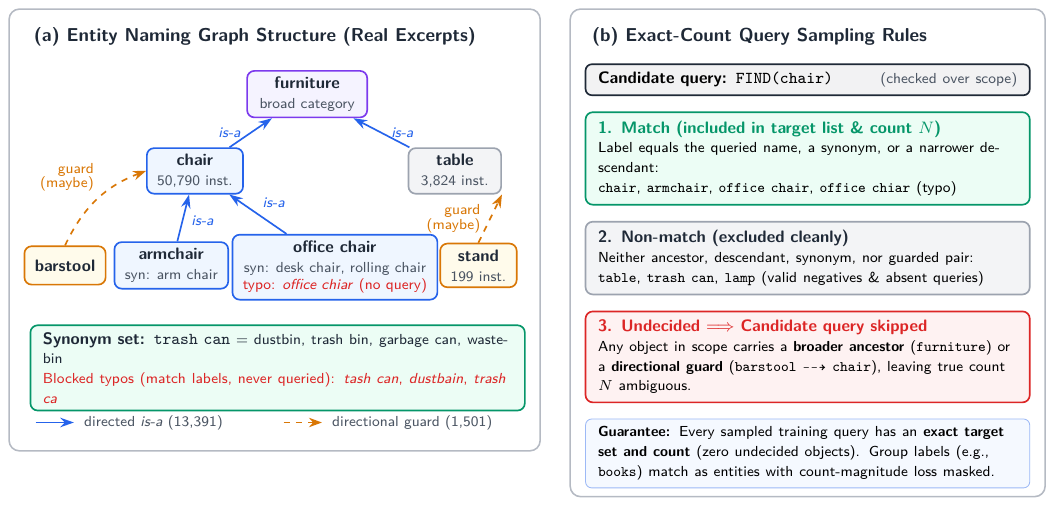}
  \captionsetup{hypcap=false}\captionof{figure}{\textbf{Entity name labeling graph and exact-count query sampling.} (a)~Real excerpts from our $11{,}323$-name graph illustrating directed \emph{is-a} hierarchies, synonym clusters with blocked typos (matched against object labels, excluded from queries), and directional ``possibly-the-same'' guards. (b)~For any candidate query in a scene, every object is classified as match, non-match, or undecided. Any undecided object (broader ancestor or guarded look-alike) causes the candidate query to be skipped so every training list and count is exact.}
  \label{fig:naming_graph}
\end{minipage}
\end{center}

\paragraph{Exact-count queries.}
As illustrated in Fig.~\ref{fig:naming_graph}b, for a candidate query name $q$ and an object with label $n$ in the scene:
\begin{itemize}[leftmargin=1.4em,itemsep=1.5pt,topsep=2pt]
  \item \emph{Match.} $n$ equals $q$, lies in $q$'s synonym set, or has $q$ as a directed \emph{is-a} ancestor (e.g., \texttt{armchair} and \texttt{office chiar} both match \texttt{FIND(chair)}).
  \item \emph{Undecided.} $n$ is a strict ancestor of $q$ (coarse label such as \texttt{furniture} when querying \texttt{chair}), or $(n, q)$ is linked by a directional guard (e.g., \texttt{barstool} $\dashrightarrow$ \texttt{chair}, or \texttt{stand} $\dashrightarrow$ \texttt{table}).
  \item \emph{Non-match.} All other objects.
\end{itemize}
We sample a query wording only when no object in the scene is undecided, so every training list and ground-truth count is exact. When a matched entity has a group or uncountable unit (e.g., \texttt{books}), it stays in the entity list while the continuous count-magnitude term in Eq.~\eqref{eq:supp_count_loss} is masked.

\subsection{Specification Sampling}
\label{sec:supp_specsample}
Table~\ref{tab:data_queries} summarizes the query specifications sampled per training sequence. Specifications with more than $64$ matches are skipped.

\begin{center}
\begin{minipage}{\linewidth}
  \captionsetup{hypcap=false}\captionof{table}{\textbf{Specifications per training sequence.} Share of sequences containing each specification (Seq.), mean target count $N$, empty-set share ($N = 0$), and sampling rule.}
  \label{tab:data_queries}
  \centering\footnotesize
  \setlength{\tabcolsep}{4pt}\renewcommand{\arraystretch}{1.18}\setlength{\extrarowheight}{0pt}
  \setlength{\aboverulesep}{0pt}\setlength{\belowrulesep}{0pt}
  \begin{tabular}{@{}L{0.23\linewidth}!{\color{black!15}\vrule}rrrL{\dimexpr 0.56\linewidth-8\tabcolsep-0.4pt\relax}@{}}
    \toprule
    \textbf{Specification} & \textbf{Seq.\ (\%)} & \textbf{Mean $N$} & \textbf{$N = 0$ (\%)} & \textbf{Target list and sampling} \\
    \midrule
    \texttt{FIND(name)} & $100.0$ & $5.2$ & $10.5$ & All matches in the scene, seen or unseen, ordered by distance to nearest camera. Four to five per sequence, with $10.5\%$ naming an absent category. \\
    \rowcolor{rowshade!60}
    \texttt{FIND(name, view)} & $49.9$ & $1.5$ & $32.3$ & A random view, named with probability $0.5$ from a category visible in that view, present elsewhere, or absent. \\
    \texttt{FIND(view)} & $49.6$ & $16.5$ & $1.1$ & All objects visible in a window of $1$--$7$ consecutive views, ordered by decreasing visible pixels. \\
    \rowcolor{rowshade!60}
    \texttt{FIND(name, view, box)} & $48.3$ & $1.2$ & $33.6$ & A 2D box in a random view, named with probability $0.5$ as above. \\
    \texttt{FIND(view, box)} & $48.2$ & $5.8$ & $4.8$ & Objects visible inside a 2D box (full image, tight single-object box, padded multi-object box, or random box). \\
    \rowcolor{rowshade!60}
    \texttt{ROOM()} & $100.0$ & $1.6$ & $0.2$ & Visited rooms in order of first visit. \\
    \texttt{ROOM(name)} & $82.6$ & $0.7$ & $38.8$ & Every matching room in the scene (visited first), with absent room names sampled on multi-room sources. \\
    \bottomrule
  \end{tabular}
\end{minipage}
\end{center}

\clearpage
\section{Benchmark Details}
\label{sec:supp_bench}
\subsection{\bench}
\label{sec:supp_bench_build}

\paragraph{Scenes and parts.}
The Sim part uses multi-room houses of MolmoSpaces~\cite{kim2026molmospaces} rendered in MuJoCo, and the 3DGS part uses 3D Gaussian Splatting reconstructions of ScanNet++~\cite{yeshwanth2023scannetpp} scenes. Both render $640\times480$ images with a focal length of $240$ pixels from a camera at a default height of $1.5$\,m. The agent walks on a grid of free cells ($0.25$\,m) on which steps through walls are blocked. No house or scene of \bench is used in training.

\paragraph{Question families.}
\bench has eight families (Table~\ref{tab:bench_families}), combining the seven families of ReVSI~\cite{zhang2026revsi} (with ReVSI's question wording) and relative size. Three families also have a subtype that uses the camera at the start as one of the objects (the distance from an object to the start camera, the object closest to or farthest from the start camera, and the direction of an object from the start pose). Questions are instantiated from templates over the annotated object instances of a scene (the asset meshes and room polygons of the house in Sim, the instance-labeled mesh of ScanNet++ in 3DGS) and must pass the margins of the table. Every object named in a question other than a counting question is the only instance with that name in its scene.

\begin{center}
\begin{minipage}{\linewidth}
  \captionsetup{hypcap=false}\captionof{table}{\textbf{Question families of \bench.} Answer format, how the ground truth is computed from the 3D annotations, and the margin a candidate question must pass. Choice questions have $2$ to $4$ options.}
  \label{tab:bench_families}
  \centering\footnotesize
  \setlength{\tabcolsep}{4pt}\renewcommand{\arraystretch}{1.18}\setlength{\extrarowheight}{0pt}
  \setlength{\aboverulesep}{0pt}\setlength{\belowrulesep}{0pt}
  \begin{tabular}{@{}L{0.15\linewidth}!{\color{black!15}\vrule}L{0.08\linewidth}L{0.42\linewidth}L{\dimexpr 0.35\linewidth-6\tabcolsep-0.4pt\relax}@{}}
    \toprule
    \textbf{Family} & \textbf{Answer} & \textbf{Ground truth} & \textbf{Required margin} \\
    \midrule
    Object counting & integer & Number of annotated instances of one category, or the sum of two, in the whole house (Sim) or scene (3DGS) & -- \\
    \rowcolor{rowshade!60}
    Absolute distance & m & Smallest 3D distance between surface points of the two objects & -- \\
    Object size & cm & Longest side of the gravity-aligned box with the smallest footprint & -- \\
    \rowcolor{rowshade!60}
    Room size & m$^2$ & Floor area of the room & -- \\
    Relative distance & choice & Option with the smallest (largest) absolute distance to the target & Best and second-best options differ by a factor of at least $1.2$ and by $0.3$\,m \\
    \rowcolor{rowshade!60}
    Relative direction & choice & Angle from the facing direction to the object, binned into left, right, back or into four quadrants & At least $15^{\circ}$ from every class boundary \\
    Route planning & choice & Turns between consecutive legs of a route over landmark objects & Turns of $30^{\circ}$ to $120^{\circ}$ (left, right) or at least $150^{\circ}$ (back), unobstructed legs of at least $1$\,m \\
    \rowcolor{rowshade!60}
    Relative size & choice & Comparison of the two object sizes & Sizes differ by at least $15\%$ and $10$\,cm \\
    \bottomrule
  \end{tabular}
\end{minipage}
\end{center}

\paragraph{Minimum walk and levels.}
Let $N(q)$ be the objects that question $q$ needs: the counted instances, the object or objects of a distance, size or direction question, the target and all options of a relative distance question, and the named object of a room size question. A subtype that uses the start camera needs only its named objects, and in Sim a counting question with answer $0$ requires every object of the house to come into view. Let $n_o(c)$ be the largest number of pixels of object $o$ in any view of a full turn at grid cell $c$. The minimum walk from a start pose $s$ is the length of the shortest walk on the grid after which every needed object has been seen,
\begin{equation}
  l(q, s) = \min_{W:\,W_0=c(s)} |W| \quad \text{s.t.} \quad \max_{c \in W} n_o(c) \ge 922 \;\; \forall o \in N(q).
  \label{eq:minwalk}
\end{equation}
Here $W$ is a walk on adjacent grid cells, $W_0$ is its first cell, $c(s)$ is the cell of the starting pose, and $|W|$ is the total distance walked in meters. The visibility threshold of $922$ pixels is $0.3\%$ of the image. Writing $l=l(q,s)$ for the minimum walk in meters, the level of a question at that start is
\begin{equation}
  \ell = \min\!\big(5, \lfloor 6\,l / x \rfloor\big) \;\; \text{for } l \ge x/6, \qquad \ell = 0 \;\; \text{for } l = 0.
  \label{eq:level}
\end{equation}
The distance scale is $x = 21$\,m in Sim and $x = 8.5$\,m in 3DGS, so that a level spans $3.5$\,m and $1.42$\,m. Starts with $0 < l < x/6$ are not used. The mean minimum walk is $9.9$\,m in Sim and $3.9$\,m in 3DGS. Questions about the room the agent starts in are at level $0$.

\paragraph{Start poses.}
For each candidate question and level, a start pose is drawn from standing poses whose minimum walk falls in that level and whose start view shows none of the needed objects (zero pixels in the instance segmentation in Sim). At level $0$, the needed objects therefore appear only after turning from the start pose.

\paragraph{Selection.}
From candidate pools of $33{,}812$ questions with starts in $415$ Sim houses and $4{,}137$ in the 3DGS scenes, $70$ questions are selected for each part and family, $7$, $14$, $14$, $14$, $14$ and $7$ at levels $0$ to $5$, with subtypes, answer values, answer letters and direction classes balanced within a level where the pool allows. Room size in 3DGS has $51$ questions, because ScanNet++ scenes are single rooms. This gives $560$ questions in $269$ houses and $541$ questions in $66$ scenes.

\paragraph{Scoring.}
An answer is reduced to its first token. A choice question scores $1$ if the letter matches, and a numeric answer $\hat{y}$ with ground truth $y$ scores the mean relative accuracy of ReVSI,
\begin{equation}
  s = \frac{1}{10} \sum_{\theta \in \{0.50, 0.55, \dots, 0.95\}} \mathbf{1}\!\left[\frac{|\hat{y} - y|}{y} \le 1 - \theta\right],
  \label{eq:mra}
\end{equation}
where $\mathbf1[\cdot]$ is one when its condition holds and zero otherwise. For a true count of zero, the score is $\mathbf1[\hat y=0]$. Scores are averaged within each subtype, then over the subtypes of a family, then over the eight families. Table~\ref{tab:active} pools the questions of the two parts before this average.

\subsection{ReVSI-Active}
\label{sec:supp_revsi_active}

ReVSI-Active keeps the $932$ ReVSI~\cite{zhang2026revsi} questions on $45$ ScanNet++ scenes with their text, options and answers. The agent moves through the 3DGS reconstruction of the scene, on a walking grid as in the 3DGS part of \bench, and views are rendered at the intrinsics of the scene's capture scaled to $640\times480$. The agent starts at the camera pose of the first of the $32$ ReVSI frames of the scene, or at the first of these frames that lies on the walking grid. The start view may show objects of the question, and there are no walk levels. Scoring is that of \bench with ReVSI's seven families, which equals ReVSI's own macro accuracy. The reference path $l$ of a scene is the horizontal distance walked by its $32$ ReVSI cameras in order (median $19.3$\,m). An episode whose walk is no longer than this path keeps its full score, so SPL equals correctness for the methods that walk less.

\subsection{MindCube-Alt}
\label{sec:supp_passive}
MindCube-Alt rewrites $605$ of the $1{,}050$ questions of MindCube-Tiny into logically equivalent questions on the same images, by the four template rules of Table~\ref{tab:mindcube_rules}. Table~\ref{tab:mindcube_matched} compares every row of Table~\ref{tab:passive} on the $605$ originals and on their rewrites, since the MindCube-Tiny scores of Table~\ref{tab:passive} cover all $1{,}050$ questions. On those $605$ pairs, \ours changes by $-0.7$ points and GeoThinker by $-31.2$, as quoted in Sec.~\ref{sec:exp_passive}.

\begin{center}
\begin{minipage}{\linewidth}
  \captionsetup{hypcap=false}\captionof{table}{\textbf{Rewrite rules of MindCube-Alt.} A question is rewritten only if its text matches the template of a rule exactly. A rewrite keeps the images, the option texts and the answer object of its original, and the options are shuffled, so that the letter of the answer changes.}
  \label{tab:mindcube_rules}
  \centering\footnotesize
  \setlength{\tabcolsep}{4pt}\renewcommand{\arraystretch}{1.18}\setlength{\extrarowheight}{0pt}
  \setlength{\aboverulesep}{0pt}\setlength{\belowrulesep}{0pt}
  \begin{tabular}{@{}L{0.34\linewidth}!{\color{black!15}\vrule}L{\dimexpr 0.56\linewidth-4\tabcolsep-0.4pt\relax}r@{}}
    \toprule
    \textbf{Original question} & \textbf{Rewrite} & \textbf{Questions} \\
    \midrule
    Facing as in image $k$, after a turn, what is on a given side? & Asked from the next image as the anchor and for a different side, with the turn solved for and written in degrees clockwise or counter-clockwise ($270^\circ$ either way, twice $90^\circ$, or $360^\circ$). & $200$ \\
    \rowcolor{rowshade!60}
    Facing as in image $k$, what is behind me? & At the spot of image $k$ but facing the opposite direction, what is directly in front of me? & $77$ \\
    I turn right (left) and move forward. Will I get closer to $X$? & The opposite turn, then a walk backward without turning again, which is the same displacement. & $153$ \\
    \rowcolor{rowshade!60}
    From the viewpoint of image $k$, what is to the left (right) of $X$? & Asked from the opposite viewpoint ($1 \leftrightarrow 3$, $2 \leftrightarrow 4$) with left and right exchanged. & $175$ \\
    \bottomrule
  \end{tabular}
\end{minipage}
\end{center}

\begin{center}
\begin{minipage}{\linewidth}
  \captionsetup{hypcap=false}\captionof{table}{\textbf{MindCube-Tiny and MindCube-Alt on matched questions.} Accuracy (\%) on all $1{,}050$ questions of MindCube-Tiny, on the $605$ that MindCube-Alt rewrites and on their $605$ rewrites, and the number of the $605$ questions answered right in both forms, only as the original (lost) and only as the rewrite (gained). Images only: the agent of \ours without \ours. The change is computed before rounding.}
  \label{tab:mindcube_matched}
  \centering\footnotesize
  \setlength{\tabcolsep}{4.5pt}\renewcommand{\arraystretch}{1.12}
  \resizebox{\ifdim\width>\linewidth\linewidth\else\width\fi}{!}{%
  \begin{tabular}{l cccc ccc}
    \toprule
    & \multicolumn{4}{c}{\textbf{Accuracy}} & \multicolumn{3}{c}{\textbf{Of the $605$ pairs}} \\
    \cmidrule(lr){2-5}\cmidrule(l){6-8}
    \textbf{Method} & All & Originals & Rewrites & Change & Both & Lost & Gained \\
    \midrule
    GS-Reasoner~\cite{chen2026gsreasoner} & 32.8 & 31.6 & 24.0 & $-7.6$ & 53 & 138 & 92 \\
    GeoThinker~\cite{li2026geothinker} & 93.7 & 92.9 & 61.7 & $-31.2$ & 366 & 196 & 7 \\
    SpatialStack~\cite{zhang2026spatialstack} & 39.3 & 42.8 & 44.5 & $+1.7$ & 164 & 95 & 105 \\
    Images only & 76.5 & 74.9 & 72.1 & $-2.8$ & 373 & 80 & 63 \\
    SpatialClaw~\cite{cho2026spatialclaw} & 85.3 & 81.0 & 78.8 & $-2.1$ & 440 & 50 & 37 \\
    \rowcolor{rowshade}Ours & 86.4 & 82.3 & 81.7 & $-0.7$ & 446 & 52 & 48 \\
    \bottomrule
  \end{tabular}}
\end{minipage}
\end{center}

\clearpage
\section{Agent and Evaluation Protocols}
\label{sec:supp_loop}
\subsection{Agent Loop, Tool Calls and Camera Moves}
\label{sec:supp_belief_text}
A frozen Qwen3.8-27B receives the question and the numbered RGB views. It first queries \ours for the entities needed to answer. Each subsequent turn takes one action. The agent can query again, move the camera in an active task, or answer. Only a move consumes new views. Table~\ref{tab:agent_settings} gives the budgets and decoding settings.

\paragraph{Queries and candidate budget.}
The agent queries entities by name, view, or image region using the specification schema of Table~\ref{tab:supp_specs}. Each \texttt{FIND} query automatically pairs with \texttt{ROOM()} to resolve object--room membership. At inference, the server sets the candidate decode budget $K_{\text{dec}}$ from the $95$th percentile of the predicted count distribution $p(N;\,\bm{\eta})$ (Eq.~\eqref{eq:supp_count}), and the summary reply lists the top $K$ (median count) ranked beliefs:
\begin{equation}
  q_\alpha(N) = \min\bigl\{\, n \in \mathbb{N}_0 : P(N \le n;\,\bm{\eta}) \ge \alpha \,\bigr\},
  \qquad
  K_{\text{dec}} = \min\bigl(q_{0.95}(N),\, K_{\max}\bigr),
  \qquad
  K = q_{0.50}(N),
  \label{eq:supp_count_quantiles}
\end{equation}
with cap $K_{\max} = 64$. Candidates with matched points (Sec.~\ref{sec:app_fnc2}) come first, by decreasing point mass $\sum_{n \in \mathcal{I}_k} \gamma_{k,n}$, followed by the others by increasing $95\%$ radius $\rcal$ (Eq.~\eqref{eq:supp_r95}). The first $K$ are listed, and the remaining decoded candidates stay accessible by identifier via \texttt{show\_details}. Each reply reports the median count, its $80\%$ ($10$th--$90$th percentile) interval, existence probability, entity identifiers, 3D positions, and qualitative position/size confidence. The agent can request full details (supporting views and numerical spreads) for any entity or call the helper function \texttt{relate}, which computes the distance and direction between entities from their returned beliefs as seen from a chosen viewpoint, together with the $10$th--$90$th percentile range over $256$ belief samples. Unlike the learned visibility and room-membership relations of Sec.~\ref{sec:belief} (which populate each entity's supporting views and room assignment), \texttt{relate} is a deterministic geometric helper over the returned beliefs.

\paragraph{Move and update.}
When a needed attribute remains uncertain, the agent can approach or circle an estimated entity, step, turn, or look around (Table~\ref{tab:agent_moves}). It chooses the action and its parameters before the simulator checks reachability. The simulator then walks the camera along a free path to the chosen point and renders the views of Table~\ref{tab:agent_moves} at its end. For an approach, the point is the reachable position at distance $d$ from the estimated center with the shortest path, tried first on the side of the agent, or else the nearest reachable position, and a correction of more than $5$\,cm is reported to the agent in the next turn. Following a move, \ours re-encodes the accumulated views, repeats earlier queries and locates objects in the new views. The next decision uses the refreshed beliefs, the action history and the remaining budget. For example, when \ours estimates four ceiling lights with a range of two to five and the initial views do not show the ceiling lights, the agent looks up. After seeing four lights it answers four (Fig.~\ref{fig:qual_more}).

\paragraph{Answer.}
The agent decides when it has sufficient evidence. A QA answer is an option, number or text. EXPRESS-Bench also requires the supporting view. For grounding, the agent selects entity identifiers and returns their refined boxes. On GOAT-Bench it declares arrival and carries its views and beliefs into the next goal.

\noindent Table~\ref{tab:tool_schema} lists the JSON requests passed inside \texttt{<beep>} tags, and Fig.~\ref{fig:beep_reply_example} shows an example query and reply trace.

\begin{center}
\begin{minipage}{\linewidth}
  \captionsetup{hypcap=false}\captionof{table}{\textbf{Agent action and \ours tool-call schema.} Each turn, the frozen VLM outputs one XML action tag: a batched JSON list of \ours queries (\texttt{<beep>}), a camera move in active tasks (\texttt{<move>}, Table~\ref{tab:agent_moves}), or a final answer (\texttt{<answer>}). Coordinates are in meters in View~1's gravity-aligned frame ($+x$ right, $+y$ forward, $+z$ up, with headings CCW from $+x$ so View~1 is $90^\circ$).}
  \label{tab:tool_schema}
  \centering\footnotesize
  \setlength{\tabcolsep}{4pt}\renewcommand{\arraystretch}{1.18}\setlength{\extrarowheight}{0pt}
  \setlength{\aboverulesep}{0pt}\setlength{\belowrulesep}{0pt}
  \begin{tabular}{@{}L{0.35\linewidth}!{\color{black!15}\vrule}L{\dimexpr 0.65\linewidth-2\tabcolsep-0.4pt\relax}@{}}
    \toprule
    \textbf{Request (inside \texttt{<beep>[...]</beep>})} & \textbf{Returned belief fields} \\
    \midrule
    \multicolumn{2}{@{}l@{}}{\textbf{\ours model queries (Table~\ref{tab:supp_specs})}} \\[1pt]
    \texttt{\{"find": "chair"\}} & Count median, $80\%$ ($10\text{th}$--$90\text{th}$) interval, $P(\text{count}\ge 1)$, and top-$K$ entity IDs (\texttt{chair\#1}, \ldots) with center and position/size confidence. \\
    \rowcolor{rowshade!60}
    \texttt{\{"find": \{"name": ..., "view": 3, "box": [x1,y1,x2,y2]\}\}} & View- or region-scoped search (\texttt{name} and \texttt{box} optional, \texttt{view} accepts an index or range \texttt{[v1,v2]}, and \texttt{box} uses $[0,1000]$ image coordinates). \\
    \texttt{\{"count": "chair"\}} & Count posterior only (median, $80\%$ interval, mode, $P(\text{count}\ge 1)$) without decoding entity boxes, with an optional \texttt{view} filter. \\
    \rowcolor{rowshade!60}
    \texttt{\{"room": \{\}\}} / \texttt{\{"room": "kitchen"\}} & Visited rooms (\texttt{\{\}}) or any named room (even unseen): room center, floor area with log-scale spread, wall orientation with spread, and views inside it. \\
    \texttt{\{"cam": \{\}\}} / \texttt{\{"cam": \{"view": 3\}\}} & 3D position, heading, pitch and (when unposed) position and orientation spreads of every (or one) view. \\
    \midrule
    \multicolumn{2}{@{}l@{}}{\textbf{Client helpers over returned beliefs}} \\[1pt]
    \texttt{\{"show\_details": "shelf\#1"\}} & Full 3D box (center, $L/W/H$, yaw), $95\%$ horizontal radius $\rcal$, turn spread, first/last and best-showing views, room probability, and prior center if shifted. \\
    \rowcolor{rowshade!60}
    \texttt{\{"relate": \{"target": "radiator\#1", "at": "shelf\#1", "facing": "cooktop\#1"\}\}} & Direction and distance of \texttt{target} seen from \texttt{at} (oriented via \texttt{facing}, \texttt{away\_from}, or \texttt{frame}): clock/angle direction, side probabilities, lateral/forward offset, center and closest-surface distances, and height difference, with $10\text{th}$--$90\text{th}$ percentile ranges. \\
    \bottomrule
  \end{tabular}
\end{minipage}
\end{center}

\begin{center}
\begin{minipage}{\linewidth}\centering
  \fboxsep=6pt
  \fbox{%
  \begin{minipage}{0.97\textwidth}
    \scriptsize
    \textbf{Concrete \ours query--reply trace} (ReVSI passive, $32$ unposed RGB views, \texttt{qid=4983}, excerpted text returned to the agent).\par\smallskip
    \textbf{Question:} \emph{``If I am standing by the shelf and facing the cooktop, is the radiator to my left, right, or back?''} \quad \textbf{Options:} \texttt{A.\,right},\; \texttt{B.\,left},\; \texttt{C.\,back}.\par\smallskip
    \hrule\smallskip
    \textbf{Turn 1 action:} \texttt{<beep>[\{"find":"shelf"\}, \{"find":"cooktop"\}, \{"find":"radiator"\}, \{"room":\{\}\}]</beep>}\par\vspace{2pt}
    \textbf{\ours reply (excerpt):}\par
    \begingroup\ttfamily\fontsize{6.8}{8.0}\selectfont
    find shelf: BEEP counts about 2 (80\% range 1 to 3), chance at least one exists ... 0.97; 2 listed of 4 decoded. BEEP is somewhat uncertain of this count.\\
    \quad shelf\#1: centre at x -2.35, y -0.14, z -0.66 m. BEEP is somewhat confident of its position and somewhat uncertain of its size.\\
    \quad shelf\#2: centre at x -0.5, y -0.54, z -0.02 m. BEEP is somewhat uncertain of its position and very uncertain of its size.\\
    find cooktop: BEEP counts about 1 (80\% range 1 to 2), chance at least one exists ... 0.96; 1 listed of 2 decoded. cooktop\#1 (stove): centre at x -0.05, y -0.95, z -0.64 m. [...]\\
    find radiator: BEEP counts about 1 (80\% range 1 to 1), chance at least one exists ... 0.94; 1 listed. radiator\#1: centre at x 0.53, y 0.7, z -0.95 m. [...]\\
    rooms: BEEP counts about 1 (80\% range 1 to 1); 1 listed.\\
    \quad room\#1: kitchen, area 9.64 m2, centre at x -0.68, y -0.1 m, walls turned 44.5 degrees. Area spread 0.12 (log scale). BEEP is somewhat confident of its area. Position spread 0.16, 0.15 m. Wall turn spread 2.8 degrees. Views inside it: 1, 2, ..., 32.
    \endgroup\par\smallskip
    \hrule\smallskip
    \textbf{Turn 2 action:} \texttt{<beep>[\{"show\_details":"shelf\#1"\}, \{"show\_details":"shelf\#2"\},}\\
    \hspace*{1.2em}\texttt{\{"relate":\{"target":"radiator\#1","at":"shelf\#1","facing":"cooktop\#1"\}\},}\\
    \hspace*{1.2em}\texttt{\{"relate":\{"target":"radiator\#1","at":"shelf\#2","facing":"cooktop\#1"\}\}]</beep>}\par\vspace{2pt}
    \textbf{\ours reply (excerpt):}\par
    \begingroup\ttfamily\fontsize{6.8}{8.0}\selectfont
    shelf\#1: centre at x -2.35, y -0.14, z -0.66 m, 0.5 m long, 0.39 m wide, 1.17 m tall, turned 132.5 degrees. First seen in View 17, last in View 23. Shows best in View 21 (0.88), View 20 (0.83), View 22 (0.81), View 17 (0.66) [...]. In kitchen (1.00). 95\% chance its horizontal position is within 0.71 m. Turn spread 4.2 degrees. [...]\\
    shelf\#2: centre at x -0.5, y -0.54, z -0.02 m, 0.49 m long, 0.33 m wide, 0.41 m tall, turned 50.8 degrees. In kitchen (1.00). 95\% chance its horizontal position is within 3.5 m. Turn spread 13.3 degrees. [...]\\
    relate radiator\#1 from shelf\#1 (facing cooktop\#1):\\
    \quad - Direction: ahead and to the left of the observer (11 o'clock), 36 deg to the left (range 29 to 47 deg to the left).\\
    \quad - Chance of each side: ahead 86\%, left 14\%, behind 0\%, right 0\%.\\
    \quad - Position: 1.77 m to the left (range 1.43 to 2.10 m to the left); 2.44 m ahead (range 1.85 to 2.91 m ahead).\\
    \quad - Distance: centre to centre 3.01 m (range 2.60 to 3.39 m); closest surfaces 2.44 m (range 1.98 to 2.82 m) apart.\\
    \quad - Height: radiator\#1 is 0.29 m lower (range 0.02 to 0.57 m lower) than shelf\#1.\\
    relate radiator\#1 from shelf\#2 (facing cooktop\#1):\\
    \quad - Direction: ahead and to the left of the observer (11 o'clock), 36 deg to the left (range 85 deg to the right to 108 deg to the left). Chance of each side: ahead 40\%, left 35\%, right 13\%, behind 12\%. [...]
    \endgroup\par\smallskip
    \hrule\smallskip
    \textbf{Camera query example} (\texttt{\{"cam":\{\}\}} in active \bench): \texttt{View 1: at x 0, y 0, z 0 m, heading 90 degrees, pitch -8 degrees. View 2: at x 0, y 0, z 0 m, heading 141.4 degrees, pitch -8 degrees. [...]}\par\smallskip
    \textbf{Turn 3 final answer:} \texttt{<answer>B</answer>} (correct, since uncertainty distinguishes the well-observed \texttt{shelf\#1}, $\rcal=0.71$\,m with narrow $29^\circ$--$47^\circ$ left bearing, from the uncertain \texttt{shelf\#2}, $\rcal=3.5$\,m).
  \end{minipage}}
  \captionsetup{hypcap=false}\captionof{figure}{\textbf{Example \ours tool call and text reply.} Counts carry $10\text{th}$--$90\text{th}$ ($80\%$) intervals, entities carry $95\%$ horizontal radius $\rcal$, rooms carry floor area and wall-turn spreads, cameras report 3D view poses in the View~1 frame, and \texttt{relate} reports distances and directions with their $10\text{th}$--$90\text{th}$ percentile ranges.}
  \label{fig:beep_reply_example}
\end{minipage}
\end{center}

\begin{center}
\begin{minipage}{\linewidth}
  \captionsetup{hypcap=false}\captionof{table}{\textbf{Camera moves} and the number of new views of each. Requested values are clipped to the ranges.}
  \label{tab:agent_moves}
  \centering\footnotesize
  \setlength{\tabcolsep}{4pt}\renewcommand{\arraystretch}{1.18}\setlength{\extrarowheight}{0pt}
  \setlength{\aboverulesep}{0pt}\setlength{\belowrulesep}{0pt}
  \begin{tabular}{@{}L{0.16\linewidth}!{\color{black!15}\vrule}L{\dimexpr 0.74\linewidth-4\tabcolsep-0.4pt\relax}c@{}}
    \toprule
    \textbf{Move} & \textbf{Effect} & \textbf{Views} \\
    \midrule
    \texttt{approach} & Walk to a point $d$ from the estimated center of an object or room ($0.6$ to $4$\,m, default $1.5$\,m) and face it, optionally adding one view $90^\circ$ to each side & 1 (3) \\
    \rowcolor{rowshade!60}
    \texttt{step} & Walk $0.4$ to $5$\,m (default $1.8$\,m) forward, left, right or back while keeping heading, optionally facing an entity at the end & 1 \\
    \texttt{turn} & Turn in place, optionally setting the pitch ($-60^\circ$ to $45^\circ$) & 1 \\
    \rowcolor{rowshade!60}
    \texttt{circle} & Walk $25^\circ$ around an object or room at the current distance, to the left or right, facing its center & 3 \\
    \texttt{look around} & Turn in place through $360^\circ$ in six turns & 6 \\
    \bottomrule
  \end{tabular}
\end{minipage}
\end{center}

\paragraph{Goal images.}
On GOAT-Bench, \ours encodes the goal image as an unposed view with up to 47 episode views (the latest 16 and an evenly spaced sample of earlier views), while every other query reads all views of the episode. The agent receives its pose and radius, the entity nearest the image center, and up to eight other entities.

\subsection{Agent Settings}
\label{sec:supp_settings}
Each active benchmark begins from its given start pose (typically a single start view). Following Pred-EQA, our agent harness executes a deterministic seven-view in-place look-around at the beginning of an episode, consisting of the given start view and six $360^\circ/7$ turns from the same position, before the agent selects its first action. These initial views count toward the view budget. Table~\ref{tab:agent_settings} lists the settings of the loop.

\begin{center}
\begin{minipage}{\linewidth}
  \captionsetup{hypcap=false}\captionof{table}{\textbf{Settings of the agent loop.}}
  \label{tab:agent_settings}
  \centering\footnotesize
  \setlength{\tabcolsep}{4pt}\renewcommand{\arraystretch}{1.18}\setlength{\extrarowheight}{0pt}
  \setlength{\aboverulesep}{0pt}\setlength{\belowrulesep}{0pt}
  \begin{tabular}{@{}L{0.23\linewidth}!{\color{black!15}\vrule}L{\dimexpr 0.77\linewidth-2\tabcolsep-0.4pt\relax}@{}}
    \toprule
    \textbf{Setting} & \textbf{Configuration} \\
    \midrule
    \multicolumn{2}{@{}l@{}}{\textbf{Agent VLM and decoding}} \\[1pt]
    Agent & Qwen3.8-27B~\cite{qwen2026qwen38}, FP8 weights, frozen, served with vLLM with a $131{,}072$-token context \\
    \rowcolor{rowshade!60}
    Thinking & Enabled at the highest effort level of the chat template \\
    Sampling & Temperature $1.0$, top-$p$ $0.95$, top-$k$ $20$, no presence or repetition penalty, up to $16{,}384$ new tokens per turn \\
    \rowcolor{rowshade!60}
    Images & Every view in every request, as JPEG with longest edge $768$ pixels ($512$ once the episode exceeds $40$ views) \\
    \midrule
    \multicolumn{2}{@{}l@{}}{\textbf{Task budgets}} \\[1pt]
    Passive QA, grounding & Views given at the start, up to $10$ turns, with no camera poses or intrinsics passed to \ours (supplied-geometry grounding adds camera poses) \\
    \rowcolor{rowshade!60}
    Active QA & Initial $7$-view look-around (start view plus six $360^\circ/7$ turns in place), up to $64$ views in total and $64$ turns \\
    GOAT-Bench & Initial $7$-view look-around per episode, up to $32$ new views and $40$ turns per goal, and up to $128$ views per episode (all read by \ours except goal-image queries, Sec.~\ref{sec:supp_belief_text}, with the $40$ latest shown to the agent) \\
    \midrule
    \multicolumn{2}{@{}l@{}}{\textbf{Camera intrinsics}} \\[1pt]
    HM3D & $1280 \times 1280$ pixels, horizontal field of view $120^\circ$, height $1.5$\,m, default pitch $-30^\circ$ \\
    \rowcolor{rowshade!60}
    \bench & $640 \times 480$ pixels, focal length $240$ pixels ($106^\circ$ field of view), episode start pose (ReVSI-Active uses the ReVSI frame intrinsics) \\
    \bottomrule
  \end{tabular}
\end{minipage}
\end{center}

\noindent A starting turn blocked by an obstacle can yield fewer than seven initial views. In RGB-only active runs the model receives the images alone. The agent plans the displacement relative to the camera pose that \ours predicts, and the simulator executes it from the current pose with the same reachability check as in the posed runs.

\clearpage
\subsection{Evaluation Data and Metrics}
\label{sec:supp_evaldata}\label{sec:supp_other_bench}
Table~\ref{tab:eval_data} lists the data, the views that the methods receive and the metric of every benchmark in Tables~\ref{tab:active}--\ref{tab:grounding}.

\begin{center}
\begin{minipage}{\linewidth}
  \captionsetup{hypcap=false}\captionof{table}{\textbf{Evaluation data and metrics} of the benchmarks in Tables~\ref{tab:active}--\ref{tab:grounding}. MRA: the score of Eq.~\eqref{eq:mra} (option match for a choice, mean relative accuracy for a number).}
  \label{tab:eval_data}
  \centering\footnotesize
  \setlength{\tabcolsep}{3.5pt}\renewcommand{\arraystretch}{1.14}\setlength{\extrarowheight}{0pt}
  \setlength{\aboverulesep}{0pt}\setlength{\belowrulesep}{0pt}
  \begin{tabular}{@{}L{0.155\linewidth}!{\color{black!15}\vrule}L{0.31\linewidth}L{0.155\linewidth}L{\dimexpr 0.38\linewidth-6\tabcolsep-0.4pt\relax}@{}}
    \toprule
    \textbf{Evaluation} & \textbf{Data} & \textbf{Views} & \textbf{Metric} \\
    \midrule
    \multicolumn{4}{@{}l@{}}{\textbf{Active tasks (agent chooses views online from the benchmark start pose)}} \\[1pt]
    \bench & $560$ questions in $269$ MolmoSpaces houses (Sim) and $541$ in $66$ ScanNet++ scenes (3DGS), Sec.~\ref{sec:supp_bench_build} & At most $64$ per episode & Corr.: MRA, macro over $8$ families. SPL reference: minimum walk, Eq.~\eqref{eq:minwalk} \\
    \rowcolor{rowshade!60}
    ReVSI-Active & The $932$ ReVSI questions on $45$ ScanNet++ scenes, Sec.~\ref{sec:supp_revsi_active} & At most $64$ per episode & Corr.: MRA, macro over $7$ families. SPL reference: path of the ReVSI cameras \\
    A-EQA~\cite{majumdar2024openeqa} & The $184$ questions that 3D-Mem and Pred-EQA use, $57$ HM3D houses, released start poses & At most $64$ per episode & LLM-Match and LLM-SPL by Gemini~3.5 Flash. Reference: released path length \\
    \rowcolor{rowshade!60}
    EXPRESS-Bench~\cite{jiang2025expressbench} & All $2{,}044$ questions, $174$ HM3D houses & At most $64$ per episode & $C$, $C^{*}$, $E_{\text{path}}$ by a three-call judge, Sec.~\ref{sec:supp_express_judge}. Reference: shortest start-to-goal path \\
    GOAT-Bench~\cite{khanna2024goatbench} & $360$ val-unseen episodes in $36$ HM3D houses, $2{,}669$ goals ($991$ categories, $856$ descriptions, $822$ images) & At most $32$ new views per goal & SR: the goal ends within $1$\,m of a goal viewpoint by navmesh distance. SPL reference: shortest navmesh path from goal start \\
    \midrule
    \multicolumn{4}{@{}l@{}}{\textbf{Passive QA (unposed, identical views for every method)}} \\[1pt]
    ReVSI~\cite{zhang2026revsi} & All $6{,}158$ questions (ReVSI$_{932}$ is the $932$-question subset used in ReVSI-Active) & $32$ frames per scene & MRA, averaged over the questions of each of $13$ types, the types of a family, then $7$ families \\
    \rowcolor{rowshade!60}
    VSI-Debiased~\cite{yang2025thinkinginspace,brown2026testset} & All $2{,}362$ questions & $32$ frames, uniform over the video & MRA, mean over $8$ tasks (the three levels of relative direction merged) \\
    VSI-Bench~\cite{yang2025thinkinginspace} & All $5{,}130$ questions (Table~\ref{tab:vsibench}) & As VSI-Debiased & As VSI-Debiased \\
    \rowcolor{rowshade!60}
    MindCube-Tiny~\cite{wang2026mindcube} & All $1{,}050$ questions & $2$ to $4$ images of the question & Share of right option letters \\
    MindCube-Alt & $605$ rewritten questions, Sec.~\ref{sec:supp_passive} & $3$ or $4$ images of the question & Share of right option letters \\
    \rowcolor{rowshade!60}
    Real-3DQA~\cite{ma2026real3dqa} & Debiased test set, $1{,}485$ questions & $32$ frames, uniform over the video & Refined exact match EM\textsubscript{R}, released script \\
    MMSI-Bench~\cite{yang2026mmsibench} & All $1{,}000$ questions & Images of the question & Share of right option letters \\
    \midrule
    \multicolumn{4}{@{}l@{}}{\textbf{3D grounding ($141$ ScanNet~\cite{dai2017scannet} scenes, one shared $32$-frame set per scene)}} \\[1pt]
    ScanRefer~\cite{chen2020scanrefer} & Full validation set, $9{,}508$ expressions & $32$ uniform frames ($8$-view subset: indices $0$, $4$, $9$, $13$, $18$, $22$, $27$, $31$) & Acc at IoU $0.25$ / $0.5$ of the first returned box, rotated 3D IoU \\
    \rowcolor{rowshade!60}
    Multi3DRefer~\cite{zhang2023multi3drefer} & Full validation set, $11{,}120$ expressions ($906$ zero-target, $7{,}457$ single, $2{,}757$ multi) & As ScanRefer & F1 at IoU $0.25$ / $0.5$ via one-to-one Hungarian matching, $2\,\mathrm{TP} / (N_{\text{pred}} + N_{\text{gt}})$, scoring $1$ when no box is returned for a zero-target query \\
    \bottomrule
  \end{tabular}
\end{minipage}
\end{center}

\noindent On GOAT-Bench, each episode chains $5$ to $10$ goals and each goal starts where the previous one ended. Following 3D-Mem~\cite{yang2025threedmem}, an image goal is rendered from the object's first annotated viewpoint.

\paragraph{Views, path and unanswered episodes.}\label{sec:supp_active_metrics}
The active metrics of Table~\ref{tab:active} are computed from the saved episodes of each method. Views is the number of images rendered for a method in an episode, including any initial look-around views, and Path is the distance $p$ walked. Both are averaged over all episodes, and on GOAT-Bench they report new views and distance per goal. Because the baseline evaluation harnesses log their initial start-pose views inside the first goal of an episode, their reported views per goal include those initial views on goal~1 (at most $0.9$ views per goal on average).
On the four QA benchmarks, an episode that a method does not end with its own answer within the view budget has its score set to $0$ before any metric is computed, though its views and path still count. All episodes of MemoryExplorer are scored, as it has no decision to answer. GOAT-Bench has no such rule, since a goal is scored from where the agent stands when the goal ends, even when the budget has run out.

\paragraph{LLM-Match.}
On A-EQA, Gemini~3.5 Flash is given the question, the reference answer (and the additional accepted answers that $35$ questions have) and the agent's answer with the OpenEQA prompt~\cite{majumdar2024openeqa} and returns a mark $m \in \{1, \dots, 5\}$. The episode scores $s = 100\,(m - 1)/4$, and an empty answer has $m = 1$.

\paragraph{SPL.}
With $s_i$ the score of episode $i$ after the unanswered rule, $p_i$ its walked path and $l_i$ its reference path (Table~\ref{tab:eval_data}),
\begin{equation}
  \mathrm{SPL}_i = s_i \, \frac{l_i}{\max(l_i, p_i)},
  \label{eq:spl}
\end{equation}
and the factor is $1$ when $l_i = 0$. On A-EQA this gives LLM-SPL and on EXPRESS-Bench $E_{\text{path}}$. $\mathrm{SPL}_i$ is aggregated like correctness, using the family macro on \bench and ReVSI-Active and the mean elsewhere.

\subsection{Active Baseline Protocol}
\label{sec:supp_baselines}

\paragraph{Start heading on EXPRESS-Bench.}
Every EXPRESS-Bench episode starts with an identity rotation, for which the episode loader that Pred-EQA and 3D-Mem share returns an undefined start heading. We read the rotation as heading $0$ for both methods. Table~\ref{tab:predeqa_fix} runs Pred-EQA with and without this fix on the same $200$ questions. The fix raises its correctness by $20$ points, and Table~\ref{tab:active} reports both baselines with it.

\begin{center}
\begin{minipage}{\linewidth}
  \captionsetup{hypcap=false}\captionof{table}{\textbf{Pred-EQA on EXPRESS-Bench with and without the start-heading fix.} The same $200$ questions, with Qwen3.8-27B and the metrics of Table~\ref{tab:active}.}
  \label{tab:predeqa_fix}
  \centering\footnotesize
  \setlength{\tabcolsep}{8pt}\renewcommand{\arraystretch}{1.12}
  \begin{tabular}{lccc}
    \toprule
    \textbf{Pred-EQA} & $C$ & $C^{*}$ & $E_{\text{path}}$ \\
    \midrule
    Without the start-heading fix & 28.4 & 38.6 & 26.6 \\
    \rowcolor{rowshade}With the start-heading fix & 48.4 & 60.2 & 47.6 \\
    \bottomrule
  \end{tabular}
\end{minipage}
\end{center}

\paragraph{EUC without thinking.}
EUC is the one exception to the agent setting of Sec.~\ref{sec:exp}. It decides when to stop from the probability that its VLM assigns to a single answer token, calibrated by conformal prediction. As in its release, it therefore reads the first output token of Qwen3.8-27B directly, without a thinking phase. Run this way it scores $42.1$ LLM-Match and $27.9$ LLM-SPL on A-EQA, against $46.9$ and $23.4$ for its published run with GPT-4o (Table~\ref{tab:pub_aeqa}).

\subsection{EXPRESS-Bench Judge}
\label{sec:supp_express_judge}

Each episode is judged by Gemini~3.5 Flash at temperature $0$ in the three calls of Table~\ref{tab:express_judge}, with a system prompt that sets the role of a strict evaluator. The answer view is the image the agent chose when it answered (a JPEG with a longest side of $1024$ pixels), and the goal view is rendered at the goal pose of the benchmark ($512\times512$, $90^{\circ}$ field of view).

\begin{center}
\begin{minipage}{\linewidth}
  \captionsetup{hypcap=false}\captionof{table}{\textbf{Calls of the EXPRESS-Bench judge.} Each call ends with one line that holds the verdict or number. A call whose reply cannot be parsed is made up to three times, and a missing verdict counts as not found.}
  \label{tab:express_judge}
  \centering\footnotesize
  \setlength{\tabcolsep}{4pt}\renewcommand{\arraystretch}{1.18}\setlength{\extrarowheight}{0pt}
  \setlength{\aboverulesep}{0pt}\setlength{\belowrulesep}{0pt}
  \begin{tabular}{@{}L{0.17\linewidth}!{\color{black!15}\vrule}L{0.31\linewidth}L{\dimexpr 0.52\linewidth-4\tabcolsep-0.4pt\relax}@{}}
    \toprule
    \textbf{Call and output} & \textbf{Inputs} & \textbf{Judgment} \\
    \midrule
    1. Found, $f \in \{0, 1\}$ & Question, goal view, answer view, straight-line and walking distances between the two camera positions & Whether the answer view shows the same physical object or place that the goal view shows for this question (the same instance, from any viewpoint). The answer is not judged. \\
    \rowcolor{rowshade!60}
    2. Visibility, $v \in [0, 100]$ & Question, agent's answer, and answer view (no reference) & How clearly the view shows what the agent's answer refers to, whether or not the answer is correct ($100$ fully visible, $75$ partly occluded or small, $50$ hard to identify, $25$ a sliver, $0$ not shown). \\
    3. Accuracy, $a \in [0, 100]$, if $f = 1$ & Question, goal view, reference answer, agent's answer & A factual contradiction of the reference scores $0$, a difference in description is judged against the goal view, and a different answer that is also correct and supported by the goal view gets full credit. \\
    \rowcolor{rowshade!60}
    3. Accuracy, if $f = 0$ & Question, reference answer, agent's answer, and answer view (no goal view) & A contradiction scores $0$, and an answer that agrees with the reference earns credit only as far as the answer view supports it. \\
    \bottomrule
  \end{tabular}
\end{minipage}
\end{center}

\noindent With $u_i = 1$ for an unanswered episode, $a_i \leftarrow (1 - u_i)\,a_i$ and
\begin{equation}
\begin{aligned}
  C^{*} &= \frac{1}{n} \sum_i a_i, \qquad C = \frac{1}{n} \sum_i c_i, \quad c_i = \frac{a_i\, v_i}{100}, \\
  E_{\text{path}} &= \frac{1}{n} \sum_i c_i \, \frac{l_i}{\max(l_i, p_i)},
\end{aligned}
\label{eq:express}
\end{equation}
over all $n=2{,}044$ episodes, with $l_i$ the shortest start-to-goal path and $p_i$ the path walked by the agent, in meters. The distance $d_T$ (reported in Table~\ref{tab:pub_express}) is the mean length of the shortest path on the navigation mesh from the camera position of the answer view to the goal position, over the episodes for which such a path exists ($2{,}027$ to $2{,}044$ per method).

\paragraph{Comparison with the released scorer.}
The released scorer of the benchmark (Sec.~\ref{sec:supp_published}) makes one call with the answer view and does not see the goal view, whereas our three-call judge first checks the answer view against the rendered goal view (Table~\ref{tab:express_judge}). Table~\ref{tab:express_judge_ctrl} gives both scorers four control cases with known outcomes on $42$ questions, of which only the first row should receive credit. Table~\ref{tab:express_judge_cmp} scores the answered episodes of \ours and Pred-EQA with both scorers, grouped by the walking distance from the answer view to the goal. The two scorers agree when the answer view is close to the goal, and ours is the stricter one as the distance grows.

\begin{center}
\begin{minipage}{\linewidth}
  \captionsetup{hypcap=false}\captionof{table}{\textbf{Control cases for the two EXPRESS-Bench scorers}, $42$ questions each: the released scorer with its judge GPT-4o-mini, and our three-call judge. Present: the released scorer's image score is above $0$. Found: Call~1 of our judge. The released accuracy is a mark from $1$ to $5$, so its $C^{*}$ is at least $20$.}
  \label{tab:express_judge_ctrl}
  \centering\footnotesize
  \setlength{\tabcolsep}{6pt}\renewcommand{\arraystretch}{1.12}
  \begin{tabular}{@{}l ccc ccc@{}}
    \toprule
    & \multicolumn{3}{c}{\textbf{Released scorer}} & \multicolumn{3}{c}{\textbf{Our judge}} \\
    \cmidrule(lr){2-4}\cmidrule(l){5-7}
    \textbf{View and answer given to the scorer} & Present (\%) & $C^{*}$ & $C$ & Found (\%) & $C^{*}$ & $C$ \\
    \midrule
    Goal view, reference answer & 100 & 100.0 & 100.0 & 100 & 100.0 & 91.7 \\
    Goal view, contradicting answer & 12 & 26.7 & 6.4 & 100 & 5.8 & 4.6 \\
    Goal view of another house, reference answer & 55 & 82.9 & 54.8 & 0 & 13.6 & 4.7 \\
    Gray image, reference answer & 100 & 100.0 & 98.8 & 0 & 4.8 & 0.0 \\
    \bottomrule
  \end{tabular}
\end{minipage}
\end{center}

\begin{center}
\begin{minipage}{\linewidth}
  \captionsetup{hypcap=false}\captionof{table}{\textbf{Released scorer and our judge on the same episodes} of EXPRESS-Bench (the answered episodes of \ours and Pred-EQA), grouped by walking distance from the answer view to the goal. Present and Found follow Table~\ref{tab:express_judge_ctrl}.}
  \label{tab:express_judge_cmp}
  \centering\footnotesize
  \setlength{\tabcolsep}{6pt}\renewcommand{\arraystretch}{1.12}
  \begin{tabular}{@{}lc ccc ccc@{}}
    \toprule
    & & \multicolumn{3}{c}{\textbf{Released scorer}} & \multicolumn{3}{c}{\textbf{Our judge}} \\
    \cmidrule(lr){3-5}\cmidrule(l){6-8}
    \textbf{Distance to goal} & \textbf{Episodes} & Present (\%) & $C^{*}$ & $C$ & Found (\%) & $C^{*}$ & $C$ \\
    \midrule
    Below $1$\,m & 722 & 90.3 & 86.0 & 80.9 & 98.8 & 84.5 & 78.4 \\
    $1$ to $2$\,m & 623 & 84.3 & 83.0 & 75.7 & 94.9 & 82.0 & 73.4 \\
    $2$ to $4$\,m & 934 & 80.1 & 78.3 & 69.4 & 83.3 & 72.4 & 61.8 \\
    $4$ to $8$\,m & 879 & 65.8 & 70.7 & 56.6 & 40.8 & 53.7 & 43.5 \\
    $8$\,m or more & 677 & 53.3 & 61.5 & 43.8 & 6.4 & 34.6 & 29.9 \\
    \midrule
    All & $3{,}835$ & 74.7 & 75.8 & 65.1 & 64.8 & 65.3 & 57.0 \\
    \bottomrule
  \end{tabular}
\end{minipage}
\end{center}

\subsection{3D Grounding Inputs}\label{sec:supp_grounding}
All grounding baselines use their released weights and are evaluated across three geometry regimes: \emph{RGB only} (Table~\ref{tab:grounding}), \emph{Poses}, and \emph{Poses + depth} (Table~\ref{tab:grounding_gt}). For \ours, the agent selects entity identifiers returned by \ours and their refined 3D boxes are scored directly. Under \emph{RGB only}, \ours receives the images alone and uses its own predicted cameras. Under \emph{Poses}, it receives ground-truth camera poses and intrinsics, and under \emph{Poses + depth}, box refinement also uses ground-truth sensor depth and fits observed objects to their assigned scan-mesh vertices.

For baselines requiring reconstructed 3D geometry (GS-Reasoner~\cite{chen2026gsreasoner}, Qwen-3D~\cite{lin2026qwen3d}, Z3D~\cite{yuan2025z3d}, and Chat-Scene + 3D-SLIM~\cite{huang2024chatscene,jeon2026masking}), the \emph{RGB only} condition supplies depth and camera poses estimated by VGGT-Omega~\cite{wang2026vggtomega} scaled to meters using MoGe-2~\cite{wang2025moge2}. The \emph{Poses} condition supplies ground-truth cameras with VGGT-Omega depth scaled to the ground-truth trajectory, and \emph{Poses + depth} runs each method's published sensor-geometry pipeline. Z3D (30B) uses Qwen3-VL-30B with MaskClustering proposals, while Z3D (Qwen3.8-27B) substitutes our frozen agent VLM. Single-frame grounding models without camera heads (VG LLM~\cite{zheng2025vgllm} and GAP-MLLM~\cite{zhang2026gapmllm}) predict boxes in a chosen frame and transform them to camera~$1$ along the VGGT-Omega camera path (\emph{RGB only}) or using the chosen frame's ground-truth pose (\emph{Poses}). Neither consumes depth. GAP-MLLM, VG LLM, Qwen-3D, and Z3D return at most one box per expression on Multi3DRefer. CoordRefer$^{\dagger}$~\cite{li2026coordrefer} reports published numbers under estimated or ground-truth reference-frame poses and is not ranked.

\clearpage
\section{Extended Benchmark Results}
\label{sec:extended}
\subsection{Comparison with Published Active Results}
\label{sec:supp_published}
Tables~\ref{tab:pub_aeqa}--\ref{tab:goat_extra} compare published scores with \ours on established active benchmarks. We give the protocol beside each comparison because the question subset, scoring model and navigation success radius affect the reported values. A-EQA, EXPRESS-Bench, and GOAT-Bench all run in HM3D houses, which are excluded from \ours training (Sec.~\ref{sec:supp_data}).

\paragraph{A-EQA.}
Published A-EQA results are scored with LLM-Match by a GPT-4 or GPT-4o judge, and ours by Gemini~3.5 Flash.
To compare them, we judged the stored answers of \ours again with GPT-4o using the same prompt and scoring. LLM-Match and LLM-SPL are $58.3$ and $56.2$ with GPT-4o against $58.0$ and $56.0$ with Gemini~3.5 Flash, and $60.2$ and $59.0$ against $59.8$ and $58.3$ from RGB only. Table~\ref{tab:pub_aeqa} lists both.
The original A-EQA protocol lets a language model answer without images when exploration ends without an answer, whereas an episode that \ours does not end with its own answer scores $0$ ($1$ of $184$).
Among the rows on the $184$ questions, RGB-only \ours has the highest LLM-Match and LLM-SPL.

\begin{center}
\begin{minipage}{\linewidth}
  \captionsetup{hypcap=false}\captionof{table}{\textbf{Published results on A-EQA.} LLM-Match and LLM-SPL (\%) as reported, with the agent VLM, the question set and the judge. Ours is listed under the judge of Table~\ref{tab:active} and under GPT-4o. --: not reported. $\ast$: run by the authors of 3D-Mem. $\diamond$: mean of five runs reported by the authors.}
  \label{tab:pub_aeqa}
  \centering\footnotesize
  \setlength{\tabcolsep}{5pt}\renewcommand{\arraystretch}{1.12}
  \resizebox{\ifdim\width>\linewidth\linewidth\else\width\fi}{!}{%
  \begin{tabular}{llllcc}
    \toprule
    \textbf{Method} & \textbf{Agent VLM} & \textbf{Questions} & \textbf{Judge} & \textbf{LLM-Match} & \textbf{LLM-SPL} \\
    \midrule
    \rowcolor{rowshade}Ours (RGB only) & Qwen3.8-27B & 184 & Gemini~3.5 Flash / GPT-4o & 59.8 / 60.2 & 58.3 / 59.0 \\
    \rowcolor{rowshade}Ours & Qwen3.8-27B & 184 & Gemini~3.5 Flash / GPT-4o & 58.0 / 58.3 & 56.0 / 56.2 \\
    SAFE-EQA~\cite{tang2026safeeqa} & GPT-4o & 184 & -- & 56.4 & 53.9 \\
    HGR~\cite{chen2026hgr} & GPT-4o & 184 & GPT-4 & 55.9 & 45.0 \\
    Pred-EQA~\cite{yuan2026predeqa} & Qwen3-VL-8B & 184 & GPT-4 & 53.3 & 48.5 \\
    3D-Mem~\cite{yang2025threedmem} & GPT-4o & 184 & GPT-4 & 52.6 & 42.0 \\
    FAST-EQA~\cite{zhang2026fasteqa} & GPT-4o & 184 & -- & 49.0 & 27.7 \\
    World-in-World~\cite{zhang2026worldinworld} & Qwen2.5-VL-72B & 184 & LLM (e.g., GPT-4o) & 48.6 & 31.8 \\
    ConceptGraphs$^{\ast}$~\cite{gu2024conceptgraphs} & GPT-4o & 184 & GPT-4 & 47.2 & 33.3 \\
    EUC$^{\ast}$~\cite{ren2024exploreeqa} & GPT-4o & 184 & GPT-4 & 46.9 & 23.4 \\
    Prune-Then-Plan~\cite{frahm2026prunethenplan} & Qwen2.5-VL-32B & 184 & Qwen3-VL-30B & 34.3 & 29.1 \\
    \midrule
    MetaNav~\cite{li2026metanav} & GPT-4o & -- & -- & 58.3 & 45.5 \\
    SCOPE~\cite{wang2026scope} & GPT-4o & -- & -- & 59.1 & 41.0 \\
    SCOPE$^{\diamond}$~\cite{wang2026scope} & GPT-4o & -- & -- & 57.5 & 39.2 \\
    MTU3D~\cite{zhu2025mtu3d} & GPT-4o & -- & -- & 51.1 & 42.6 \\
    \midrule
    3D-Mem~\cite{yang2025threedmem} & GPT-4o & 557 & GPT-4 & 53.3 & 38.0 \\
    Fine-EQA~\cite{jiang2025expressbench} & GPT-4o-mini & 557 & -- & 43.3 & 29.2 \\
    TANGO~\cite{ziliotto2025tango} & GPT-4o & 557 & -- & 37.2 & -- \\
    \bottomrule
  \end{tabular}}
\end{minipage}
\end{center}

\paragraph{EXPRESS-Bench.}
Published EXPRESS-Bench results use the single-call scorer of the benchmark, for which Pred-EQA names GPT-4o-mini as the judge. One call with the question, the reference answer, the agent's answer and the answer view returns an image score $g \in \{0, 0.5, 1\}$ and an accuracy $a \in \{1, \dots, 5\}$, with $C^{*} = 20\,a$ and $C = 20\,g\,a$.
Table~\ref{tab:pub_express} scores \ours with this released scorer on all $2{,}044$ episodes, under the unanswered rule of Sec.~\ref{sec:supp_active_metrics}.
Among the published results of Table~\ref{tab:pub_express}, \ours has the highest grounded correctness $C$, answer score $C^{*}$ and $E_{\text{path}}$, and the shortest distance $d_T$ to the target.

\begin{center}
\begin{minipage}{\linewidth}
  \captionsetup{hypcap=false}\captionof{table}{\textbf{Published results on EXPRESS-Bench.} $C$, $C^{*}$ and $E_{\text{path}}$ (\%) and $d_T$ (m) as reported, with the agent VLM, the number of questions and the judge. --: not reported. $\ddagger$: reports an LLM accuracy score corresponding to $C^{*}$.}
  \label{tab:pub_express}
  \centering\footnotesize
  \setlength{\tabcolsep}{5pt}\renewcommand{\arraystretch}{1.12}
  \resizebox{\ifdim\width>\linewidth\linewidth\else\width\fi}{!}{%
  \begin{tabular}{llllcccc}
    \toprule
    \textbf{Method} & \textbf{Agent VLM} & \textbf{Questions} & \textbf{Judge} & $C$ & $C^{*}$ & $E_{\text{path}}$ & $d_T{\downarrow}$ \\
    \midrule
    \rowcolor{rowshade}Ours & Qwen3.8-27B & 2{,}044 & GPT-4o-mini & 65.3 & 74.8 & 53.7 & 4.41 \\
    Pred-EQA~\cite{yuan2026predeqa} & Qwen3-VL-8B & 2{,}044 & GPT-4o-mini & 52.6 & 70.5 & 47.7 & 5.64 \\
    Pred-EQA~\cite{yuan2026predeqa} & Qwen2.5-VL-7B & 2{,}044 & GPT-4o-mini & 47.4 & 68.5 & 34.3 & 5.80 \\
    Fine-EQA~\cite{jiang2025expressbench} & GPT-4o-mini & 2{,}044 & -- & 40.6 & 64.0 & 16.2 & 6.43 \\
    \midrule
    Prune-Then-Plan~\cite{frahm2026prunethenplan} & Qwen2.5-VL-32B & 1{,}787 & Qwen3-VL-30B & 39.5 & -- & 25.7 & -- \\
    FAST-EQA$^{\ddagger}$~\cite{zhang2026fasteqa} & GPT-4o & $>2{,}000$ & -- & -- & 68.7 & 29.3 & -- \\
    \bottomrule
  \end{tabular}}
\end{minipage}
\end{center}

\paragraph{GOAT-Bench.}
Table~\ref{tab:pub_goat} lists the published results on the full val-unseen split of $2{,}669$ goals, under the $1$\,m success distance of 3D-Mem, which we follow.
Most VLM agents name a target that the simulator's path planner walks to, as ours does, whereas the trained policies issue low-level actions.
RGB-only \ours has the highest SR and posed \ours the highest SPL.

\begin{center}
\begin{minipage}{\linewidth}
  \captionsetup{hypcap=false}\captionof{table}{\textbf{Published results on GOAT-Bench, val unseen.} SR and SPL (\%) as reported on the full split of $2{,}669$ goals, with a success distance of $1$\,m. $\ast$: policy trained for navigation.}
  \label{tab:pub_goat}
  \centering\footnotesize
  \setlength{\tabcolsep}{6pt}\renewcommand{\arraystretch}{1.12}
  \begin{tabular}{llcc}
    \toprule
    \textbf{Method} & \textbf{VLM or policy} & \textbf{SR} & \textbf{SPL} \\
    \midrule
    \rowcolor{rowshade}Ours (RGB only) & Qwen3.8-27B & 70.6 & 51.8 \\
    \rowcolor{rowshade}Ours & Qwen3.8-27B & 70.3 & 54.0 \\
    SCOPE~\cite{wang2026scope} & GPT-4o & 66.8 & 46.5 \\
    MSGNav~\cite{huang2026msgnav} & GPT-4o & 66.5 & -- \\
    HGR~\cite{chen2026hgr} & GPT-4o & 64.1 & 50.1 \\
    3D-Mem~\cite{yang2025threedmem} & GPT-4o & 62.9 & 44.7 \\
    SAGE$^{\ast}$~\cite{shen2026sage} & Qwen3-VL-2B & 53.3 & 36.6 \\
    \bottomrule
  \end{tabular}
\end{minipage}
\end{center}

\paragraph{GOAT-Bench by goal type.}
Table~\ref{tab:goat_extra} splits the GOAT-Bench columns of Table~\ref{tab:active} by goal type. The view limit ends $33$ goals of \ours with poses (and the turn limit $8$), compared with $502$ for EUC, $646$ for 3D-Mem, $1{,}204$ for Pred-EQA, and $1{,}400$ for MemoryExplorer.

\begin{center}
\begin{minipage}{\linewidth}
  \captionsetup{hypcap=false}\captionof{table}{\textbf{GOAT-Bench by goal type.} Success rate / SPL (\%) on the full val-unseen split by goal type.}
  \label{tab:goat_extra}
  \centering\footnotesize
  \setlength{\tabcolsep}{6pt}\renewcommand{\arraystretch}{1.12}
  \begin{tabular}{l ccc}
    \toprule
    \textbf{Method} & \makecell{Object\\($991$)} & \makecell{Description\\($856$)} & \makecell{Image\\($822$)} \\
    \midrule
    MemoryExplorer~\cite{wang2026lmee} & 42.6 / 26.3 & 27.7 / 18.3 & 26.4 / 15.5 \\
    EUC~\cite{ren2024exploreeqa} & 45.1 / 22.3 & 29.6 / 12.2 & 22.5 / 11.2 \\
    3D-Mem~\cite{yang2025threedmem} & 60.1 / 40.7 & 43.0 / 32.1 & 53.0 / 39.1 \\
    Pred-EQA~\cite{yuan2026predeqa} & 55.5 / 37.2 & 38.2 / 27.6 & 16.9 / 6.7 \\
    \midrule
    \rowcolor{rowshade}Ours & 68.5 / 52.8 & 61.7 / 47.0 & 81.5 / 62.8 \\
    \rowcolor{rowshade}Ours (RGB only) & 69.6 / 52.1 & 62.1 / 44.9 & 80.4 / 58.5 \\
    \bottomrule
  \end{tabular}
\end{minipage}
\end{center}

\subsection{Full VSI-Bench}
\label{sec:supp_vsibench}
Table~\ref{tab:passive} evaluates passive QA on the $2{,}362$ questions of VSI-Debiased~\cite{brown2026testset}. For comparison with published VSI-Bench results, Table~\ref{tab:vsibench} evaluates \ours on all $5{,}130$ questions of VSI-Bench~\cite{yang2025thinkinginspace} from $32$ unposed RGB views, beside the scores that each method publishes. \ours reaches $74.6$ overall ($71.7$ on VSI-Debiased and $77.2$ on the remaining $2{,}768$ questions), above every published model of the table, including the models trained on spatial QA and GS-Reasoner with ground-truth depth, with the largest margin on route planning.

\begin{center}
\begin{minipage}{\linewidth}
  \captionsetup{hypcap=false}\captionof{table}{\textbf{Full VSI-Bench ($5{,}130$ questions).} Published task-macro scores (\%) from each paper's primary VSI-Bench table alongside \ours from $32$ unposed RGB views. SpatialClaw~\cite{cho2026spatialclaw} reports only VSI-Debiased (Table~\ref{tab:passive}). $^{\dagger}$Evaluated at $128$ frames ($63.6\%$ at $32$ frames per~\cite{li2026geothinker}). $^{\ddagger}$Scaled regime at $32$ frames ($73.4\%$ at $64$--$128$ frames), with no per-task breakdown reported. Gray row uses ground-truth sensor depth and poses. Bottom block splits \ours into VSI-Debiased ($2{,}362$, Table~\ref{tab:passive}) and the remaining $2{,}768$ questions.}
  \label{tab:vsibench}
  \centering\footnotesize
  \setlength{\tabcolsep}{3.8pt}\renewcommand{\arraystretch}{1.12}
  \resizebox{\ifdim\width>\linewidth\linewidth\else\width\fi}{!}{%
  \begin{tabular}{lccccccccc}
    \toprule
    \textbf{Method} & Appear.\ order & Abs.\ dist. & Count & Rel.\ dir. & Rel.\ dist. & Obj.\ size & Room size & Route & \textbf{Avg.} \\
    \midrule
    Gemini-2.5 Pro~\cite{fan2026vlm3r,yang2026cambrians} & 71.3 & 34.9 & 43.8 & 47.8 & 61.1 & 64.3 & 42.8 & 45.9 & 51.5 \\
    VLM-3R (7B)~\cite{fan2026vlm3r} & 40.1 & 49.4 & 70.2 & 80.5 & 65.4 & 69.2 & 67.1 & 45.4 & 60.9 \\
    GS-Reasoner (pred.\ depth)~\cite{chen2026gsreasoner} & 52.3 & 61.9 & 69.1 & 88.9 & 65.4 & 70.0 & 65.7 & 44.3 & 64.7 \\
    Cambrian-S (7B)$^{\dagger}$~\cite{yang2026cambrians} & 80.1 & 50.5 & \best{73.2} & 76.2 & 71.1 & 74.9 & \best{72.2} & 41.8 & 67.5 \\
    SpatialStack-5B~\cite{zhang2026spatialstack} & \best{83.5} & 55.6 & 71.0 & 84.1 & 67.3 & 69.1 & 68.2 & 41.2 & 67.5 \\
    GeoThinker (8B)$^{\ddagger}$~\cite{li2026geothinker} & -- & -- & -- & -- & -- & -- & -- & -- & 72.6 \\
    \muted{GS-Reasoner (GT depth)~\cite{chen2026gsreasoner}} & \muted{52.6} & \muted{73.6} & \muted{70.9} & \muted{90.5} & \muted{70.6} & \muted{77.8} & \muted{81.8} & \muted{42.8} & \muted{70.1} \\
    \midrule
    \rowcolor{rowshade}\textbf{Ours ($32$ unposed RGB)} & 73.8 & \best{64.5} & 64.9 & \best{92.7} & \best{77.8} & \best{76.4} & 69.3 & \best{77.8} & \best{74.6} \\
    \midrule
    \quad VSI-Debiased ($2{,}362$) & 72.3 & 61.5 & 63.1 & 91.5 & 76.8 & 66.1 & 72.0 & 70.2 & 71.7 \\
    \quad Remaining ($2{,}768$) & 75.3 & 67.6 & 66.4 & 95.1 & 78.5 & 82.5 & 63.1 & 88.8 & 77.2 \\
    \bottomrule
  \end{tabular}}
\end{minipage}
\end{center}

\subsection{3D Grounding with Ground-Truth Poses and Depth}
\label{sec:supp_grounding_gt}
Table~\ref{tab:grounding_gt} repeats the comparison of Table~\ref{tab:grounding} on the same expressions and frames with ground-truth poses or ground-truth poses and depth (VG LLM, GAP-MLLM, and CoordRefer do not consume depth). With poses, \ours leads both benchmarks at IoU $0.25$ and ranks second at IoU $0.5$. Under \emph{Poses + depth}, baselines that pair referring-expression fine-tuning with dedicated 3D instance segmentation (Mask3D) on full ScanNet meshes achieve higher IoU $0.5$, as \ours is zero-shot on referring expressions and refines boxes from coarse $12\times 16$ 2D token masks rather than ground-truth 3D point-cloud segmentation. Even without training for GT-3D grounding, \ours achieves the highest ScanRefer accuracy at IoU $0.25$ ($63.4$) and stays within $0.7$ points of the top Multi3DRefer score ($62.9$ vs.\ $63.6$).

\begin{center}
\begin{minipage}{\linewidth}
  \captionsetup{hypcap=false}\captionof{table}{\textbf{3D grounding with ground-truth geometry.} Questions and scoring of Table~\ref{tab:grounding} from $32$ views, given ground-truth camera poses (Poses) or ground-truth poses and depth (Poses + depth). $\ddagger$: Poses columns placed with the ground-truth pose of the frame the method chooses. $\dagger$: as published, placed likewise, and not ranked.}
  \label{tab:grounding_gt}
  \centering\footnotesize
  \setlength{\tabcolsep}{6pt}\renewcommand{\arraystretch}{1.12}
  \begin{tabular}{lcccccccc}
    \toprule
    & \multicolumn{4}{c}{\textbf{ScanRefer}} & \multicolumn{4}{c}{\textbf{Multi3DRefer}} \\
    \cmidrule(lr){2-5}\cmidrule(lr){6-9}
    & \multicolumn{2}{c}{Poses} & \multicolumn{2}{c}{Poses + depth} & \multicolumn{2}{c}{Poses} & \multicolumn{2}{c}{Poses + depth} \\
    \textbf{Method} & .25 & .5 & .25 & .5 & .25 & .5 & .25 & .5 \\
    \midrule
    Chat-Scene + 3D-SLIM~\cite{huang2024chatscene,jeon2026masking} & 25.0 & 11.0 & 59.6 & \second{53.7} & 29.6 & 17.4 & \best{63.6} & \best{58.7} \\
    Z3D (30B)~\cite{yuan2025z3d} & 38.3 & 19.1 & 53.9 & 45.7 & 40.2 & 23.0 & 53.1 & 45.7 \\
    VG LLM$^{\ddagger}$~\cite{zheng2025vgllm} & 43.5 & 16.4 & -- & -- & 38.7 & 14.1 & -- & -- \\
    Qwen-3D (7B)~\cite{lin2026qwen3d} & 48.8 & 25.4 & \second{61.3} & \best{53.8} & 45.3 & 24.0 & 56.1 & \second{49.6} \\
    GAP-MLLM$^{\ddagger}$~\cite{zhang2026gapmllm} & 52.3 & 25.6 & -- & -- & 46.2 & 22.4 & -- & -- \\
    GS-Reasoner~\cite{chen2026gsreasoner} & \second{54.4} & \best{32.1} & 60.3 & 41.2 & \second{56.3} & \best{36.1} & 61.6 & 44.2 \\
    \muted{CoordRefer$^{\dagger}$~\cite{li2026coordrefer}} & \muted{51.1} & \muted{23.6} & \muted{--} & \muted{--} & \muted{45.4} & \muted{20.8} & \muted{--} & \muted{--} \\
    \rowcolor{rowshade}Ours & \best{56.4} & \second{26.7} & \best{63.4} & 43.1 & \best{56.9} & \second{29.4} & \second{62.9} & 44.3 \\
    \bottomrule
  \end{tabular}
\end{minipage}
\end{center}

\clearpage
\subsection{Results by Question Family and Grounding Split}
\label{sec:supp_breakdowns}
Tables~\ref{tab:beep_bench_families}--\ref{tab:grounding_subsplits} decompose Tables~\ref{tab:active}--\ref{tab:grounding} by question family and by grounding subsplit. On \bench, \ours leads every baseline in all eight families on both the simulated and real-scan splits. On ReVSI and ReVSI-Active, it leads all seven families passively and six of seven actively, tying Pred-EQA on the $10$ route questions. In unposed grounding, \ours leads every baseline on Unique, Distractors, Single-target, and Multi-target expressions at both $32$ and $8$ views.

\begin{center}
\begin{minipage}{\linewidth}
  \captionsetup{hypcap=false}\captionof{table}{\textbf{\bench per-family breakdown} across all eight spatial question families (correctness, subtype macro, \%), reproducing Table~\ref{tab:active} ($64$-view cap, unanswered $=0$, with all episodes scored for MemoryExplorer$^{\dagger}$). We report pooled \bench ($1{,}101$ questions) as well as the simulated (Sim, $560$) and real-scan (3DGS, $541$) splits separately. Pooled Room size can exceed both splits because Sim includes a $7$-question current-room subtype absent from single-room 3DGS scenes, and each family averages equally over subtypes after pooling.}
  \label{tab:beep_bench_families}
  \centering\footnotesize
  \setlength{\tabcolsep}{3.8pt}\renewcommand{\arraystretch}{1.12}
  \resizebox{\ifdim\width>\linewidth\linewidth\else\width\fi}{!}{%
  \begin{tabular}{lccccccccc}
    \toprule
    \textbf{Method} & Abs.\ dist. & Count & Rel.\ dir. & Rel.\ dist. & Rel.\ size & Obj.\ size & Room size & Route & \textbf{Avg.} \\
    \midrule
    \multicolumn{10}{@{}l}{\textit{\bench pooled ($1{,}101$ questions, Table~\ref{tab:active})}} \\
    \midrule
    MemoryExplorer$^{\dagger}$~\cite{wang2026lmee} & 19.2 & 18.6 & 36.9 & 35.7 & 57.1 & 32.6 & 26.1 & 17.9 & 30.5 \\
    EUC~\cite{ren2024exploreeqa} & 31.7 & 14.0 & 31.4 & 47.3 & 62.9 & 49.9 & 41.3 & 26.4 & 38.1 \\
    3D-Mem~\cite{yang2025threedmem} & 31.6 & 25.9 & 29.9 & 40.7 & 64.3 & 48.5 & 32.0 & 30.0 & 37.9 \\
    Pred-EQA~\cite{yuan2026predeqa} & 32.2 & 28.0 & 29.8 & 47.1 & 61.4 & 45.4 & 33.0 & 35.0 & 39.0 \\
    \rowcolor{rowshade}Ours & \second{46.0} & \best{51.3} & \second{67.9} & \best{65.8} & \best{79.3} & \second{67.1} & \best{72.9} & \best{60.7} & \best{63.9} \\
    Ours (RGB only) & \best{47.2} & \second{46.7} & \best{75.7} & \second{63.1} & \second{73.6} & \best{68.6} & \second{64.9} & \second{58.6} & \second{62.3} \\
    \midrule
    \multicolumn{10}{@{}l}{\textit{Sim split (MolmoSpaces, $560$ questions)}} \\
    \midrule
    MemoryExplorer$^{\dagger}$~\cite{wang2026lmee} & 18.7 & 12.8 & 31.1 & 37.0 & 61.4 & 34.4 & 27.9 & 20.0 & 30.4 \\
    EUC~\cite{ren2024exploreeqa} & 29.6 & 16.2 & 30.0 & 44.4 & 57.1 & 46.3 & 43.6 & 22.9 & 36.3 \\
    3D-Mem~\cite{yang2025threedmem} & 27.3 & 19.9 & 18.7 & 35.8 & 60.0 & 38.9 & 30.1 & 40.0 & 33.8 \\
    Pred-EQA~\cite{yuan2026predeqa} & 26.1 & 15.0 & 22.8 & 37.1 & 58.6 & 32.3 & 29.9 & 31.4 & 31.6 \\
    \rowcolor{rowshade}Ours & \second{35.6} & \best{47.7} & \second{64.1} & \best{57.4} & \best{80.0} & \second{57.6} & \best{68.2} & \best{65.7} & \best{59.5} \\
    Ours (RGB only) & \best{37.3} & \second{45.0} & \best{72.9} & \second{48.9} & \second{72.9} & \best{63.1} & \second{60.2} & \second{54.3} & \second{56.8} \\
    \midrule
    \multicolumn{10}{@{}l}{\textit{3DGS split (ScanNet++, $541$ questions)}} \\
    \midrule
    MemoryExplorer$^{\dagger}$~\cite{wang2026lmee} & 19.8 & 24.5 & 42.8 & 34.4 & 52.9 & 30.7 & 7.7 & 15.7 & 28.6 \\
    EUC~\cite{ren2024exploreeqa} & 33.3 & 11.8 & 33.0 & 50.2 & 68.6 & 53.4 & 28.2 & 30.0 & 38.6 \\
    3D-Mem~\cite{yang2025threedmem} & 35.4 & 32.1 & 40.9 & 45.7 & 68.6 & 58.1 & 41.8 & 20.0 & 42.8 \\
    Pred-EQA~\cite{yuan2026predeqa} & 38.0 & 41.1 & 37.8 & 57.1 & 64.3 & 58.6 & 43.7 & 38.6 & 47.4 \\
    \rowcolor{rowshade}Ours & \second{56.4} & \best{54.9} & \second{71.1} & \second{74.3} & \best{78.6} & \best{76.6} & \best{67.5} & \second{55.7} & \second{66.9} \\
    Ours (RGB only) & \best{57.0} & \second{48.2} & \best{78.1} & \best{77.3} & \second{74.3} & \second{74.1} & \second{64.1} & \best{62.9} & \best{67.0} \\
    \bottomrule
  \end{tabular}}
\end{minipage}
\end{center}

\begin{center}
\begin{minipage}{\linewidth}
  \captionsetup{hypcap=false}\captionof{table}{\textbf{ReVSI and ReVSI-Active per-family breakdown} across all seven ReVSI question families (subtype macro, \%), reproducing Table~\ref{tab:passive} (top, $6{,}158$ questions from $32$ unposed RGB views) and Table~\ref{tab:active} (bottom, $932$ active episodes with $64$-view cap, unanswered $=0$, and all episodes scored for MemoryExplorer$^{\dagger}$). ReVSI-Active contains only $10$ route-planning questions.}
  \label{tab:revsi_families}
  \centering\footnotesize
  \setlength{\tabcolsep}{4.5pt}\renewcommand{\arraystretch}{1.12}
  \begin{tabular}{lcccccccc}
    \toprule
    \textbf{Method} & Abs.\ dist. & Count & Rel.\ dir. & Rel.\ dist. & Obj.\ size & Room size & Route & \textbf{Avg.} \\
    \midrule
    \multicolumn{9}{@{}l}{\textit{Passive ReVSI ($6{,}158$ questions, $32$ unposed views, Table~\ref{tab:passive})}} \\
    \midrule
    GS-Reasoner~\cite{chen2026gsreasoner} & \second{78.0} & 57.9 & 41.3 & 46.6 & 69.5 & 59.1 & 50.8 & 57.6 \\
    GeoThinker~\cite{li2026geothinker} & 71.6 & 37.7 & 47.5 & 61.6 & 66.0 & 53.9 & 41.9 & 54.3 \\
    SpatialStack~\cite{zhang2026spatialstack} & 64.5 & 36.0 & 47.5 & 63.8 & 63.0 & 53.3 & 49.6 & 54.0 \\
    SpatialClaw~\cite{cho2026spatialclaw} & 76.6 & \second{72.0} & \second{78.2} & \second{83.9} & \second{74.3} & \second{63.0} & \second{73.6} & \second{74.5} \\
    \rowcolor{rowshade}Ours & \best{81.4} & \best{78.5} & \best{96.2} & \best{89.5} & \best{75.6} & \best{69.4} & \best{87.6} & \best{82.6} \\
    \midrule
    \multicolumn{9}{@{}l}{\textit{ReVSI-Active ($932$ questions, $64$-view cap, Table~\ref{tab:active})}} \\
    \midrule
    MemoryExplorer$^{\dagger}$~\cite{wang2026lmee} & 10.4 & 11.9 & 25.2 & 27.0 & 34.2 & 18.6 & 30.0 & 22.5 \\
    EUC~\cite{ren2024exploreeqa} & 18.1 & 8.4 & 28.0 & 36.9 & 48.8 & 21.9 & \second{50.0} & 30.3 \\
    3D-Mem~\cite{yang2025threedmem} & 36.1 & 34.5 & 44.5 & 48.2 & 57.1 & 47.8 & \second{50.0} & 45.5 \\
    Pred-EQA~\cite{yuan2026predeqa} & 34.9 & 34.6 & 34.1 & 51.0 & 53.8 & 39.7 & \best{60.0} & 44.0 \\
    \rowcolor{rowshade}Ours & \second{67.2} & \second{62.3} & \second{76.8} & \second{70.2} & \second{68.7} & \second{67.0} & \best{60.0} & \second{67.4} \\
    Ours (RGB only) & \best{75.9} & \best{63.1} & \best{77.0} & \best{70.2} & \best{71.2} & \best{74.5} & \best{60.0} & \best{70.3} \\
    \bottomrule
  \end{tabular}
\end{minipage}
\end{center}

\begin{center}
\begin{minipage}{\linewidth}
  \captionsetup{hypcap=false}\captionof{table}{\textbf{3D visual grounding subsplit breakdown} from unposed RGB views. ScanRefer ($9{,}508$) splits into \emph{Unique} ($1{,}845$, the target is the only object of its class in the scene) and \emph{Distractors} ($7{,}663$, the scene has other objects of that class, called \emph{Multiple} in the benchmark). Multi3DRefer ($11{,}120$) splits into \emph{Zero-target} ($906$, where IoU~$0.25$ and $0.5$ are identical empty-set accuracy), \emph{Single-target} ($7{,}457$), and \emph{Multi-target} ($2{,}757$).}
  \label{tab:grounding_subsplits}
  \centering\footnotesize
  \setlength{\tabcolsep}{3.2pt}\renewcommand{\arraystretch}{1.12}
  \resizebox{\ifdim\width>\linewidth\linewidth\else\width\fi}{!}{%
  \begin{tabular}{l cc cc cc c cc cc cc}
    \toprule
    & \multicolumn{6}{c}{\textbf{ScanRefer} ($9{,}508$)} & \multicolumn{7}{c}{\textbf{Multi3DRefer} ($11{,}120$)} \\
    \cmidrule(lr){2-7}\cmidrule(l){8-14}
    & \multicolumn{2}{c}{Unique} & \multicolumn{2}{c}{Distractors} & \multicolumn{2}{c}{\textbf{Overall}} & Zero & \multicolumn{2}{c}{Single} & \multicolumn{2}{c}{Multi} & \multicolumn{2}{c}{\textbf{Overall}} \\
    \cmidrule(lr){2-3}\cmidrule(lr){4-5}\cmidrule(lr){6-7}\cmidrule(lr){8-8}\cmidrule(lr){9-10}\cmidrule(lr){11-12}\cmidrule(l){13-14}
    \textbf{Method} & .25 & .5 & .25 & .5 & .25 & .5 & Acc & .25 & .5 & .25 & .5 & .25 & .5 \\
    \midrule
    \multicolumn{14}{@{}l}{\textit{$32$ unposed RGB views}} \\
    \midrule
    Chat-Scene + 3D-SLIM~\cite{huang2024chatscene,jeon2026masking} & 36.8 & 17.0 & 18.9 & 7.3 & 22.4 & 9.2 & \second{89.8} & 22.8 & 9.5 & 20.1 & 8.8 & 27.6 & 15.9 \\
    Z3D (30B)~\cite{yuan2025z3d} & 48.9 & 22.0 & 29.1 & 12.0 & 33.0 & 14.0 & 67.0 & 36.6 & 15.6 & 19.7 & 8.0 & 34.9 & 17.9 \\
    Z3D (Qwen3.8-27B)~\cite{yuan2025z3d} & 50.2 & 22.3 & 30.0 & 12.1 & 34.0 & 14.1 & 33.7 & 38.7 & 16.4 & 20.0 & 8.4 & 33.7 & 15.8 \\
    VG LLM~\cite{zheng2025vgllm} & 53.0 & 17.7 & 30.5 & 9.5 & 34.9 & 11.1 & 0.2 & 37.5 & 11.6 & 22.2 & 6.4 & 30.7 & 9.4 \\
    Qwen-3D (7B)~\cite{lin2026qwen3d} & 65.2 & 31.4 & 35.4 & 14.3 & 41.2 & 17.6 & 11.2 & 46.4 & 20.4 & 24.2 & 8.9 & 38.0 & 16.8 \\
    GAP-MLLM~\cite{zhang2026gapmllm} & 61.5 & 26.3 & 37.9 & 13.8 & 42.5 & 16.3 & 0.0 & 46.0 & 17.8 & 27.2 & 9.7 & 37.6 & 14.3 \\
    GS-Reasoner~\cite{chen2026gsreasoner} & \second{68.3} & \second{39.7} & \second{38.6} & \second{17.6} & \second{44.4} & \second{21.9} & \best{90.8} & \second{48.7} & \second{24.6} & \second{28.4} & \second{12.6} & \second{47.1} & \second{27.0} \\
    \rowcolor{rowshade}Ours & \best{74.7} & \best{43.2} & \best{47.3} & \best{19.9} & \best{52.6} & \best{24.4} & 65.9 & \best{57.0} & \best{27.1} & \best{36.2} & \best{14.4} & \best{52.6} & \best{27.1} \\
    \midrule
    \multicolumn{14}{@{}l}{\textit{$8$ unposed RGB views}} \\
    \midrule
    Z3D (Qwen3.8-27B)~\cite{yuan2025z3d} & 26.6 & 10.5 & 16.9 & 6.9 & 18.8 & 7.6 & 37.4 & 21.4 & 8.4 & 14.2 & 6.2 & 20.9 & 10.2 \\
    GS-Reasoner~\cite{chen2026gsreasoner} & \second{50.4} & \second{24.8} & \second{24.8} & \second{10.1} & \second{29.8} & \second{12.9} & \best{90.5} & \second{32.1} & \second{14.5} & \second{20.2} & \second{7.6} & \second{33.9} & \second{19.0} \\
    \rowcolor{rowshade}Ours & \best{61.3} & \best{34.5} & \best{33.6} & \best{12.1} & \best{39.0} & \best{16.4} & \second{65.5} & \best{41.5} & \best{17.9} & \best{29.4} & \best{10.3} & \best{40.4} & \best{19.9} \\
    \bottomrule
  \end{tabular}}
\end{minipage}
\end{center}

\clearpage
\section{Diagnostic Analyses and Robustness}
\label{sec:supp_analyses}
\subsection{Student-$t$ Likelihood and Calibration}
\label{sec:supp_unc_quality}\label{sec:supp_r95}\label{sec:supp_student_reason}
On $1{,}000$ held-out validation sequences ($28{,}732$ matched objects with valid centers), we compare the Student-$t$ likelihood with a Gaussian and measure calibration of the $95\%$ radius $\rcal$.

\paragraph{Student-$t$ and Gaussian likelihoods.}
On raw decoder predictions before box refinement, $6.4\%$ of $86{,}196$ standardized center residuals ($28{,}732 \times 3$ coordinates) exceed three predicted scales (Fig.~\ref{fig:student_t}). The learned Student-$t$ ($\nu = 5.06$) places $3.0\%$ of its mass beyond $3\sigma$, compared with $0.27\%$ for a Gaussian at the same scale. Widening a Gaussian to match the tails places $66.2\%$ beyond $1\sigma$ against $35.5\%$ observed. The Student-$t$ achieves the highest mean log-likelihood per coordinate ($-1.82$, vs.\ $-3.53$ and $-2.25$ for the two Gaussians).

\begin{center}
\begin{minipage}{\linewidth}\centering
  \includegraphics[width=\linewidth]{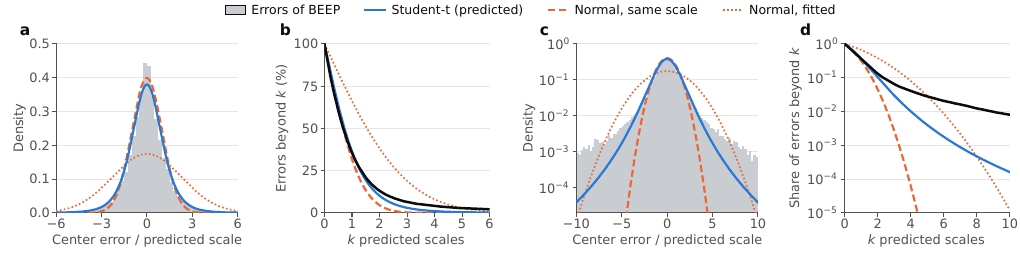}
  \captionsetup{hypcap=false}\captionof{figure}{\textbf{Empirical error distribution vs.\ parametric fits.} Standardized center errors of \ours (before box refinement) across $28{,}732$ held-out objects ($86{,}196$ coordinates), normalized by predicted decoder scale. (a, c)~Empirical density and (b, d)~two-sided tail probability on linear (a, b) and logarithmic (c, d) axes, comparing the learned Student-$t$ ($\nu=5.06$), a Gaussian with the predicted scale, and a Gaussian fitted to the standardized residuals.}
  \label{fig:student_t}
\end{minipage}
\end{center}

To measure downstream impact, we train an identical model replacing Student-$t$ with Gaussian likelihoods on the stratified quarter-data ablation split of Table~\ref{tab:ablation} and evaluate both models with box refinement (Table~\ref{tab:gauss}). The Student-$t$ model outperforms the Gaussian baseline across every metric, gaining $+3.6$ mAP on visible queries and over $+5$ points on 3D grounding at IoU $0.25$.

\begin{center}
\begin{minipage}{\linewidth}
  \captionsetup{hypcap=false}\captionof{table}{\textbf{Student-$t$ vs.\ Gaussian likelihood ablation.} Both models are trained on the same stratified quarter of training sequences with identical settings and evaluated \emph{with} box refinement (the ``$-$ full training data'' row in Table~\ref{tab:ablation} evaluates the same Student-$t$ checkpoint without box refinement). Grounding follows the subsets of Table~\ref{tab:infer}.}
  \label{tab:gauss}
  \centering\footnotesize
  \setlength{\tabcolsep}{5pt}\renewcommand{\arraystretch}{1.12}
  \resizebox{\ifdim\width>\linewidth\linewidth\else\width\fi}{!}{%
  \begin{tabular}{lccccccc}
    \toprule
    & \multicolumn{2}{c}{\textbf{mAP}} & & \multicolumn{2}{c}{\textbf{ScanRefer}} & \multicolumn{2}{c}{\textbf{Multi3DRefer}} \\
    \cmidrule(lr){2-3}\cmidrule(lr){5-6}\cmidrule(l){7-8}
    \textbf{Likelihood} & Visible & All & \textbf{QA} & IoU .25 & IoU .5 & IoU .25 & IoU .5 \\
    \midrule
    \rowcolor{rowshade}Student-$t$ & 26.7 & 14.2 & 82.5 & 49.0 & 18.2 & 47.8 & 21.3 \\
    Gaussian & 23.1 & 12.1 & 81.5 & 42.6 & 12.2 & 42.4 & 18.6 \\
    \bottomrule
  \end{tabular}}
\end{minipage}
\end{center}

\paragraph{Calibration of the $95\%$ radius.}
Specializing Eq.~\eqref{eq:rq} to $q = 0.95$ with horizontal center scales $\sigma_x, \sigma_y > 0$ and shared $\nu$ ($\nu = 5.06$), the $95\%$ horizontal uncertainty radius $\rcal$ reported to the agent (also used to order the candidates, Sec.~\ref{sec:supp_belief_text}) encloses $95\%$ probability mass under an isotropic bivariate Student-$t$ approximation:
\begin{equation}
  \bar{\sigma} = \sqrt{\frac{\sigma_x^2 + \sigma_y^2}{2}},
  \qquad
  \rcal = \bar{\sigma}\, \sqrt{\nu \bigl(20^{2/\nu} - 1\bigr)},
  \label{eq:supp_r95}
\end{equation}
which evaluates to $3.39\bar{\sigma}$ at $\nu = 5.06$. Evaluated after box refinement on the same $1{,}000$ held-out sequences ($28{,}732$ matched objects), $\rcal$ encloses the ground-truth object center in $92.7\%$ of cases overall, while both median radius and median center error decrease monotonically as an object is observed across more views (Table~\ref{tab:coverage}).

\begin{center}
\begin{minipage}{\linewidth}
  \captionsetup{hypcap=false}\captionof{table}{\textbf{Calibration of the $95\%$ uncertainty radius $\rcal$} after box refinement across $28{,}732$ held-out objects, grouped by the number of views observing the object.}
  \label{tab:coverage}
  \centering\footnotesize
  \setlength{\tabcolsep}{5pt}\renewcommand{\arraystretch}{1.12}
  \begin{tabular}{@{}lcccccc@{}}
    \toprule
    \textbf{Views of the object} & 0 & 1 & 2 & 3--4 & 5--8 & 9+ \\
    \midrule
    Median radius $\rcal$ (m) & 5.38 & 2.18 & 1.71 & 1.38 & 1.14 & 0.86 \\
    Median center error (m) & 1.53 & 0.54 & 0.43 & 0.36 & 0.33 & 0.25 \\
    Inside the radius (\%) & 93.8 & 93.3 & 92.6 & 92.7 & 91.7 & 90.9 \\
    \bottomrule
  \end{tabular}
\end{minipage}
\end{center}

\subsection{Uncertainty and Unobserved Entities}
\label{sec:supp_detail}
An entity is unobserved when its observed probability (Eq.~\eqref{eq:supp_pobs}) is below $0.5$. Table~\ref{tab:unseen_start} measures what unobserved entities add when the deterministic seven-view initial look-around (Sec.~\ref{sec:supp_settings}) is removed, evaluating the Sim episodes of \bench from the benchmark's single start view alone with a budget of $16$ views and RGB only. Without the unobserved entities, correctness falls by $10.0$ points and SPL by $10.4$, with the largest drop at levels $3$ to $5$ ($-15.5$ points), where the needed objects lie farther from the start. In $46\%$ of these single-start-view episodes the agent moves toward an entity that \ours holds to be unobserved. Under the standard Table~\ref{tab:active} setting on \bench and ReVSI-Active, the agent likewise moves toward an unobserved entity in roughly a quarter of episodes, where the full agent scores $5.4$ points higher than the observed-only ablation (while matching within $0.2$ points on the remaining episodes).

\begin{center}
\begin{minipage}{\linewidth}
  \captionsetup{hypcap=false}\captionof{table}{\textbf{Unobserved entities without the initial look-around.} Sim part of \bench ($560$ episodes) starting from the benchmark's single start view (removing the deterministic $7$-view look-around of Sec.~\ref{sec:supp_settings}), at most $16$ views, RGB only, averaged over three runs. Levels: mean correctness of the episodes at these minimum-walk levels.}
  \label{tab:unseen_start}
  \centering\footnotesize
  \setlength{\tabcolsep}{5pt}\renewcommand{\arraystretch}{1.12}
  \begin{tabular}{lccccccc}
    \toprule
    & & & & & & \multicolumn{2}{c}{\textbf{Levels}} \\
    \cmidrule(l){7-8}
    \textbf{Agent receives} & \textbf{Corr.} & \textbf{SPL} & \textbf{Views} & \textbf{Path (m)} & \textbf{Unanswered} & \textbf{0--2} & \textbf{3--5} \\
    \midrule
    \rowcolor{rowshade}Ours & 49.8 & 47.2 & 8.9 & 5.3 & 61 & 54.0 & 40.8 \\
    Observed only & 39.8 & 36.8 & 11.0 & 7.7 & 128 & 48.5 & 25.3 \\
    \bottomrule
  \end{tabular}
\end{minipage}
\end{center}

\paragraph{Count against the number of views.}
Figure~\ref{fig:count_views} follows the count distribution of \texttt{FIND(name)} as views of a scene are added. For $20$ simulated houses held out from training, the recorded walks of a house are joined into sets of $1$ to $256$ views, and the count is queried for names of objects that are absent from the house and for names of objects in it. The predicted count is the mean of the count distribution (Eq.~\eqref{eq:supp_count}) and the count uncertainty is its standard deviation, and both are plotted relative to their value at one view. For an absent object every added view is a view without it, and its predicted count falls by a larger share than that of an object in the house. The uncertainty falls with the views in both cases. Among the queries that start with a count of $2.5$ or more, the count of an absent object falls by half.

\begin{center}
\begin{minipage}{\linewidth}\centering
  \includegraphics[width=\linewidth]{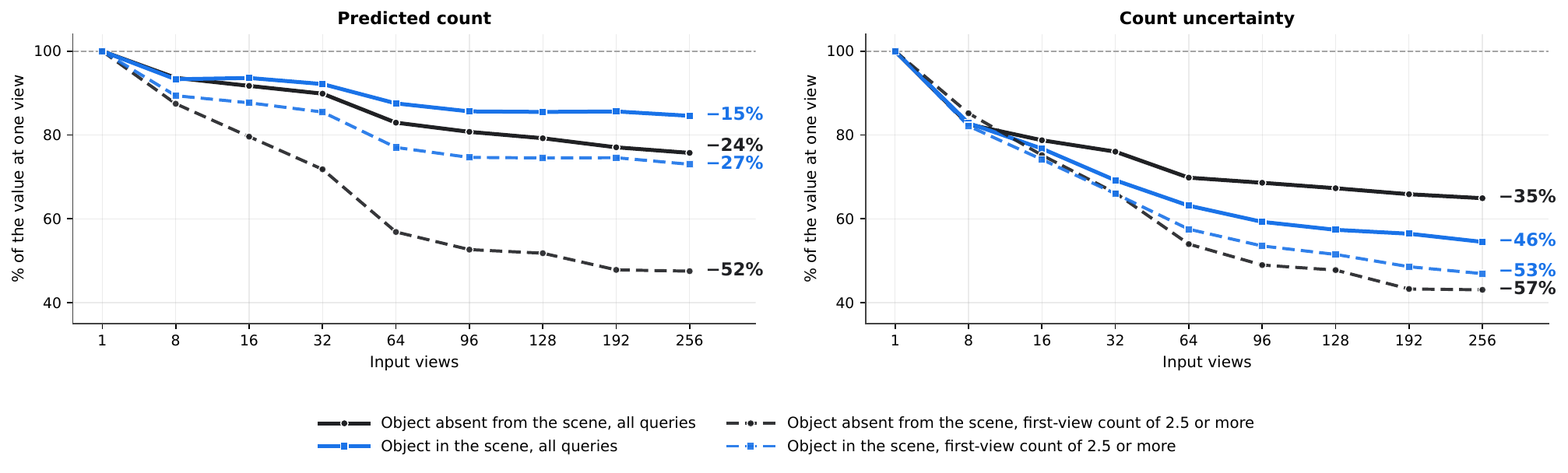}
  \captionsetup{hypcap=false}\captionof{figure}{\textbf{Predicted count and count uncertainty against the number of input views,} relative to their value at one view. Count distribution of \texttt{FIND(name)} on $20$ held-out simulated houses. The number at the end of a line is its change from $1$ to $256$ views.}
  \label{fig:count_views}
\end{minipage}
\end{center}

\clearpage
\subsection{Other State Models}
\label{sec:supp_statemodels}
Table~\ref{tab:infer} replaces \ours by GS-Reasoner~\cite{chen2026gsreasoner} or Boxer~\cite{detone2026boxer} under the same agent. We add ConceptGraphs~\cite{gu2024conceptgraphs} and SpatialLM~1.1~\cite{mao2025spatiallm}, and first score all of them without an agent.

\paragraph{Without an agent.}
Table~\ref{tab:state_quality} scores the boxes that each model returns for the box queries of Table~\ref{tab:ablation}, and for $624$ queries of the same kind on $78$ view sets from HM3D houses, a dataset that \ours has not seen in training. All baselines take depth and cameras from MapAnything~\cite{keetha2026mapanything}. On the Table~\ref{tab:ablation} box queries, we also evaluate Boxer, ConceptGraphs, and SpatialLM~1.1 with VGGT-Omega~\cite{wang2026vggtomega} (the 3D encoder inside \ours) to isolate the effect of the 3D encoder: no model gains more than $0.4$ points from this change, so the lead of \ours (more than $20$ points on visible queries) does not come from its 3D encoder. On zero-shot HM3D, \ours likewise leads every other model in both columns.

\begin{center}
\begin{minipage}{\linewidth}
  \captionsetup{hypcap=false}\captionof{table}{\textbf{State quality without an agent.} mAP at IoU $0.25$ (\%) as in Table~\ref{tab:ablation}, on its box queries and on zero-shot HM3D, pooled over queries with and without input poses.}
  \label{tab:state_quality}
  \centering\footnotesize
  \setlength{\tabcolsep}{6pt}\renewcommand{\arraystretch}{1.12}
  \begin{tabular}{llcccc}
    \toprule
    & & \multicolumn{2}{c}{\textbf{Box queries}} & \multicolumn{2}{c}{\textbf{HM3D}} \\
    \cmidrule(lr){3-4}\cmidrule(l){5-6}
    \textbf{State model} & \textbf{Depth and cameras} & Visible & All & Visible & All \\
    \midrule
    SpatialLM~1.1 & MapAnything & 1.6 & 0.9 & 0.9 & 0.2 \\
     & VGGT-Omega & 1.4 & 0.8 & -- & -- \\
    ConceptGraphs & MapAnything & 3.4 & 1.7 & 3.2 & 1.3 \\
     & VGGT-Omega & 3.8 & 2.0 & -- & -- \\
    GS-Reasoner & MapAnything & 8.8 & 4.5 & 6.8 & 3.2 \\
    Boxer & MapAnything & 10.8 & 5.7 & 8.9 & 2.7 \\
     & VGGT-Omega & 10.7 & 5.6 & -- & -- \\
    \midrule
    \rowcolor{rowshade}Ours & VGGT-Omega & 31.6 & 17.0 & 12.4 & 5.1 \\
    \bottomrule
  \end{tabular}
\end{minipage}
\end{center}

\paragraph{Under the same agent.}
Table~\ref{tab:state_swap} gives the last rows of Table~\ref{tab:infer} per benchmark and adds the two new models. Each model answers the requests of the agent in place of \ours, from the same $32$ unposed views. Boxer, ConceptGraphs, and SpatialLM~1.1 take the depth and cameras of VGGT-Omega at the metric scale of MoGe-2~\cite{wang2025moge2}. \ours is ahead of every other state model by at least $7.7$ points in passive QA and $10$ points in grounding at IoU $0.25$.

\begin{center}
\begin{minipage}{\linewidth}
  \captionsetup{hypcap=false}\captionof{table}{\textbf{Other state models under the same agent.} Data and metrics as in Table~\ref{tab:infer}, with its grounding columns given per benchmark.}
  \label{tab:state_swap}
  \centering\footnotesize
  \setlength{\tabcolsep}{6pt}\renewcommand{\arraystretch}{1.12}
  \begin{tabular}{lccccc}
    \toprule
    & \textbf{Passive} & \multicolumn{2}{c}{\textbf{ScanRefer}} & \multicolumn{2}{c}{\textbf{Multi3DRefer}} \\
    \cmidrule(lr){3-4}\cmidrule(l){5-6}
    \textbf{State model} & \textbf{QA} & IoU .25 & IoU .5 & IoU .25 & IoU .5 \\
    \midrule
    \rowcolor{rowshade}Ours & 84.0 & 54.4 & 24.8 & 52.0 & 25.6 \\
    GS-Reasoner & 76.3 & 43.8 & 21.4 & 41.5 & 23.2 \\
    Boxer & 76.1 & 41.8 & 15.2 & 41.1 & 19.2 \\
    ConceptGraphs & 71.5 & 35.8 & 11.4 & 34.5 & 13.2 \\
    SpatialLM~1.1 & 73.1 & 17.8 & 8.6 & 23.1 & 13.3 \\
    Images only & 66.4 & 4.8 & 0.6 & 8.8 & 5.4 \\
    \bottomrule
  \end{tabular}
\end{minipage}
\end{center}

\clearpage
\subsection{Active View Budget and View Efficiency}
\label{sec:supp_active_budget}\label{sec:supp_eview}
To test whether the shared $64$-view budget of Table~\ref{tab:active} favors any method, we score every method at smaller and larger budgets from the same runs (Fig.~\ref{fig:active_budget}). At a budget of $B \le 64$ views, an episode of the Table~\ref{tab:active} run counts when the method ended it with its own answer within $B$ views, and scores $0$ otherwise. Past $64$ views, the episodes that reached the cap are rerun without it, for the baselines ($730$ episodes: $462$ of Pred-EQA, $195$ of 3D-Mem, and $73$ of EUC, run to the step limit of each baseline's authors) and for \ours ($19$ episodes with poses and $34$ from RGB only, with up to $256$ turns), and all other episodes are kept.

\paragraph{Smaller budgets and no view cap.}
\ours leads every baseline at every budget from $12$ views on. With $16$ views it exceeds every baseline at $64$ views and without a cap on \bench and ReVSI-Active, and with $32$ views it exceeds every baseline at $64$ views on all four benchmarks. When the $64$-view cap is lifted (replacing a Table~\ref{tab:active} record only when an episode passes $64$ views), \ours uses almost the same number of views and changes by at most $0.2$ points with poses or from RGB only. Lifting the cap raises no baseline by more than $4.0$ points of correctness, and \ours at $64$ views remains above every uncapped baseline across all four QA benchmarks.

\begin{center}
\begin{minipage}{\linewidth}\centering
  \includegraphics[width=\linewidth]{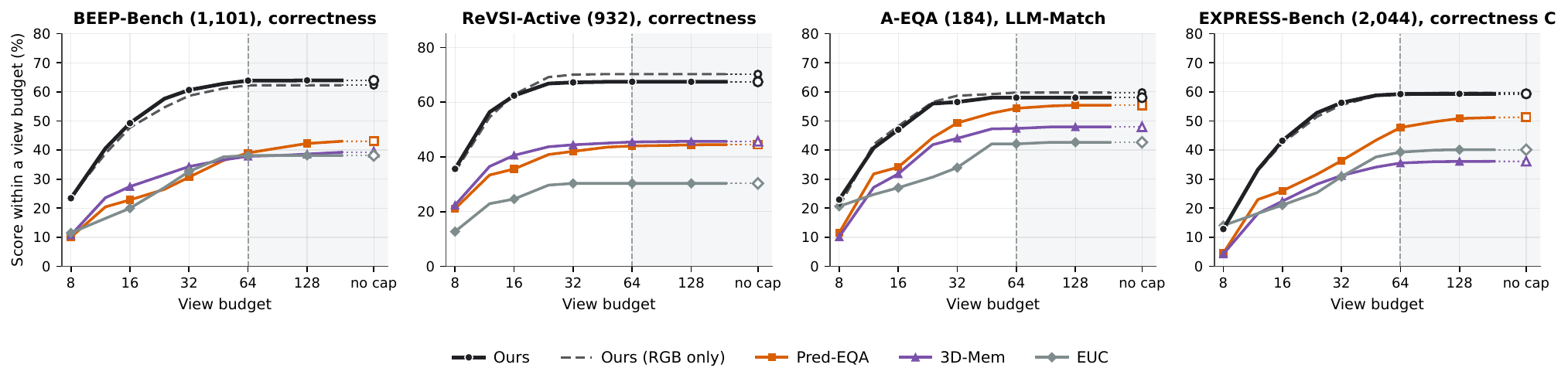}
  \captionsetup{hypcap=false}\captionof{figure}{\textbf{Active correctness within a view budget.} Up to $64$ views, the episodes of the Table~\ref{tab:active} runs are counted at each budget. Past $64$ views, the capped episodes of \ours and of the baselines are rerun without a cap.}
  \label{fig:active_budget}
\end{minipage}
\end{center}

\paragraph{GOAT-Bench.}
On GOAT-Bench, Table~\ref{tab:active} gives every method at most $32$ new views per goal. Figure~\ref{fig:goat_budget} scores every method at every budget from its run without the limit (Table~\ref{tab:goat_nolimit}), where a goal counts when the method reached it with at most that many new views. Its values at $32$ views therefore differ from Table~\ref{tab:active}, in which a goal ends at the limit. Without the limit, a goal ends when the method itself stops (at the step limit of 3D-Mem and Pred-EQA, the horizon of EUC, or $160$ turns for \ours). The baselines are run again on all $360$ episodes. For \ours, the episodes that contain a goal ended by the limit are run again ($34$ with poses and $66$ from RGB only) and the other episodes are kept.
Within a budget of $4$ new views per goal, \ours already reaches more goals than any baseline within $32$, and within $32$ views it reaches more than any baseline without a limit. Lifting the limit raises 3D-Mem by $7.4$ points and Pred-EQA by $9.3$, at $27$ and $44$ new views per goal, and does not raise EUC. \ours gains between $1$ and $2$ points of success rate and takes less than one more view per goal.

\begin{center}
\begin{minipage}{\linewidth}\centering
  \includegraphics[width=.78\linewidth]{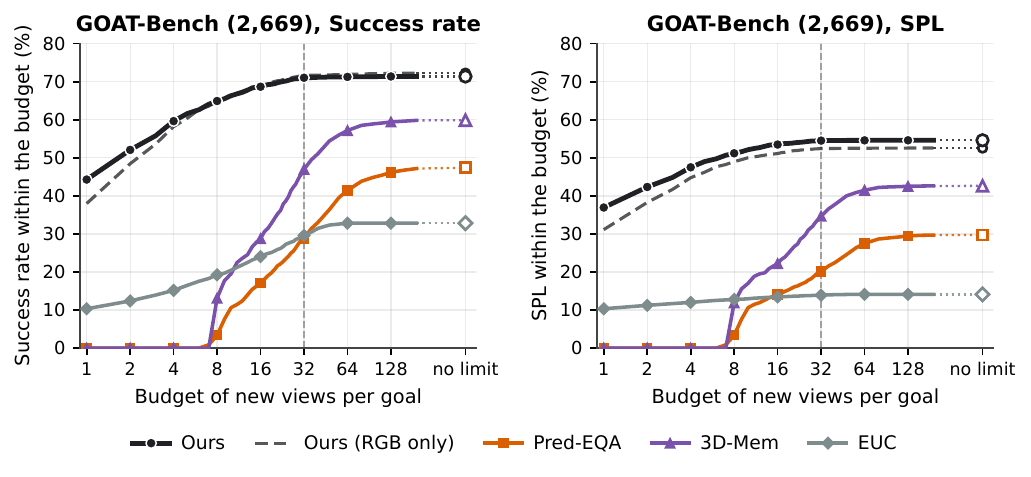}
  \captionsetup{hypcap=false}\captionof{figure}{\textbf{GOAT-Bench within a budget of new views per goal.} A goal counts at a budget when it is reached with at most that many new views, in the runs without the view limit (Table~\ref{tab:goat_nolimit}). The dashed line marks the limit of Table~\ref{tab:active}.}
  \label{fig:goat_budget}
\end{minipage}
\end{center}

\begin{center}
\begin{minipage}{\linewidth}
  \captionsetup{hypcap=false}\captionof{table}{\textbf{GOAT-Bench without the view limit.} SR and SPL (\%) over the $2{,}669$ goals and mean new views per goal, with at most $32$ new views per goal (Table~\ref{tab:active}) and without the limit.}
  \label{tab:goat_nolimit}
  \centering\footnotesize
  \setlength{\tabcolsep}{6pt}\renewcommand{\arraystretch}{1.12}
  \begin{tabular}{lcccccc}
    \toprule
    & \multicolumn{3}{c}{\textbf{$32$ new views per goal}} & \multicolumn{3}{c}{\textbf{No view limit}} \\
    \cmidrule(lr){2-4}\cmidrule(l){5-7}
    \textbf{Method} & SR & SPL & Views & SR & SPL & Views \\
    \midrule
    EUC~\cite{ren2024exploreeqa} & 33.2 & 15.6 & 14.1 & 32.8 & 14.1 & 16.5 \\
    3D-Mem~\cite{yang2025threedmem} & 52.5 & 37.4 & 20.9 & 59.9 & 42.6 & 27.4 \\
    Pred-EQA~\cite{yuan2026predeqa} & 38.1 & 24.7 & 25.1 & 47.4 & 29.7 & 44.2 \\
    \midrule
    \rowcolor{rowshade}Ours & 70.3 & 54.0 & 4.0 & 71.4 & 54.6 & 4.3 \\
    \rowcolor{rowshade}Ours (RGB only) & 70.6 & 51.8 & 4.9 & 72.2 & 52.6 & 5.6 \\
    \bottomrule
  \end{tabular}
\end{minipage}
\end{center}

\paragraph{View efficiency.}
SPL and $E_{\text{path}}$ weight accuracy by walked distance, whereas most of a VLM agent's runtime comes from the rendered views it processes at each step. To capture this view-efficiency advantage directly, we report a view-weighted efficiency score analogous to SPL:
\begin{equation}
  E_{\text{view}} = \frac{1}{n} \sum_i s_i \, \frac{r}{\max(v_i, r)},
  \label{eq:eview}
\end{equation}
where $s_i$ is the episode score (after the unanswered rule), $v_i$ is the total number of views consumed, and $r = 7$ is the reference view count (matching a single in-place look-around, so answering within $7$ views receives weight $1$). Aggregated in the same way as correctness, \ours achieves the highest $E_{\text{view}}$ across all four QA benchmarks by $10$ to $20$ points (Table~\ref{tab:eview}). Pred-EQA, the strongest baseline by correctness on three benchmarks, leads the next baseline by at most $3.6$ points in $E_{\text{view}}$ and falls behind 3D-Mem on \bench because it consumes more views.

\begin{center}
\begin{minipage}{\linewidth}
  \captionsetup{hypcap=false}\captionof{table}{\textbf{View efficiency.} Correctness (Corr., which is LLM-Match on A-EQA and $C$ on EXPRESS-Bench), $E_{\text{view}}$ (\%) and mean views of the runs of Table~\ref{tab:active}. $\dagger$: all episodes are scored.}
  \label{tab:eview}
  \centering\footnotesize
  \setlength{\tabcolsep}{3.6pt}\renewcommand{\arraystretch}{1.12}
  \resizebox{\ifdim\width>\linewidth\linewidth\else\width\fi}{!}{%
  \begin{tabular}{l ccc ccc ccc ccc}
    \toprule
    & \multicolumn{3}{c}{\textbf{\bench}} & \multicolumn{3}{c}{\textbf{ReVSI-Active}} & \multicolumn{3}{c}{\textbf{A-EQA}} & \multicolumn{3}{c}{\textbf{EXPRESS-Bench}} \\
    \cmidrule(lr){2-4}\cmidrule(lr){5-7}\cmidrule(lr){8-10}\cmidrule(l){11-13}
    \textbf{Method} & Corr. & $E_{\text{view}}$ & Views & Corr. & $E_{\text{view}}$ & Views & Corr. & $E_{\text{view}}$ & Views & Corr. & $E_{\text{view}}$ & Views \\
    \midrule
    MemoryExplorer$^{\dagger}$~\cite{wang2026lmee} & 30.5 & 8.2 & 42.2 & 22.5 & 12.6 & 23.6 & 34.5 & 8.4 & 45.7 & 28.9 & 6.9 & 46.3 \\
    EUC~\cite{ren2024exploreeqa} & 38.1 & 21.1 & 18.5 & 30.3 & 22.3 & 8.8 & 42.1 & 28.0 & 19.2 & 39.3 & 22.5 & 21.1 \\
    3D-Mem~\cite{yang2025threedmem} & 37.9 & 23.2 & 20.0 & 45.5 & 33.9 & 12.7 & 47.4 & 27.9 & 17.5 & 35.5 & 19.4 & 21.1 \\
    Pred-EQA~\cite{yuan2026predeqa} & 39.0 & 21.3 & 27.6 & 44.0 & 31.4 & 16.1 & 54.3 & 31.6 & 23.0 & 47.7 & 23.8 & 26.7 \\
    \midrule
    \rowcolor{rowshade}Ours & 63.9 & 43.3 & 14.8 & 67.4 & 53.1 & 10.6 & 58.0 & 41.3 & 14.0 & 59.2 & 35.4 & 16.3 \\
    \rowcolor{rowshade}Ours (RGB only) & 62.3 & 41.7 & 15.6 & 70.3 & 53.2 & 11.1 & 59.8 & 41.7 & 14.1 & 59.5 & 34.8 & 17.3 \\
    \bottomrule
  \end{tabular}}
\end{minipage}
\end{center}

\paragraph{Accuracy on early-stopped episodes (views and paths).}
Because SPL weights accuracy by path efficiency, it does not distinguish an agent that stops early with reliable evidence from a baseline that stops early and guesses from the start pose. To separate stopping early from stopping accurately, Figs.~\ref{fig:bars_views} and~\ref{fig:bars_path} group uncapped episodes by views consumed and distance walked, reporting both the share of episodes in each bin and their mean accuracy. Pred-EQA and 3D-Mem end $37\%$ to $66\%$ of episodes without walking, yet obtain low accuracy in those early-stopped bins. \ours also finishes most episodes within $16$ views, while achieving markedly higher accuracy within every short-view and short-path bin (leading every bin holding more than $2\%$ of episodes on \bench and ReVSI-Active). EUC, by contrast, walks more than $16$\,m in most episodes on \bench, A-EQA, and EXPRESS-Bench. Scores in Figs.~\ref{fig:bars_views}--\ref{fig:bars_path} are unweighted episode means rather than the family macro of Table~\ref{tab:active}.

\begin{center}
\begin{minipage}{\linewidth}\centering
  \includegraphics[width=\linewidth]{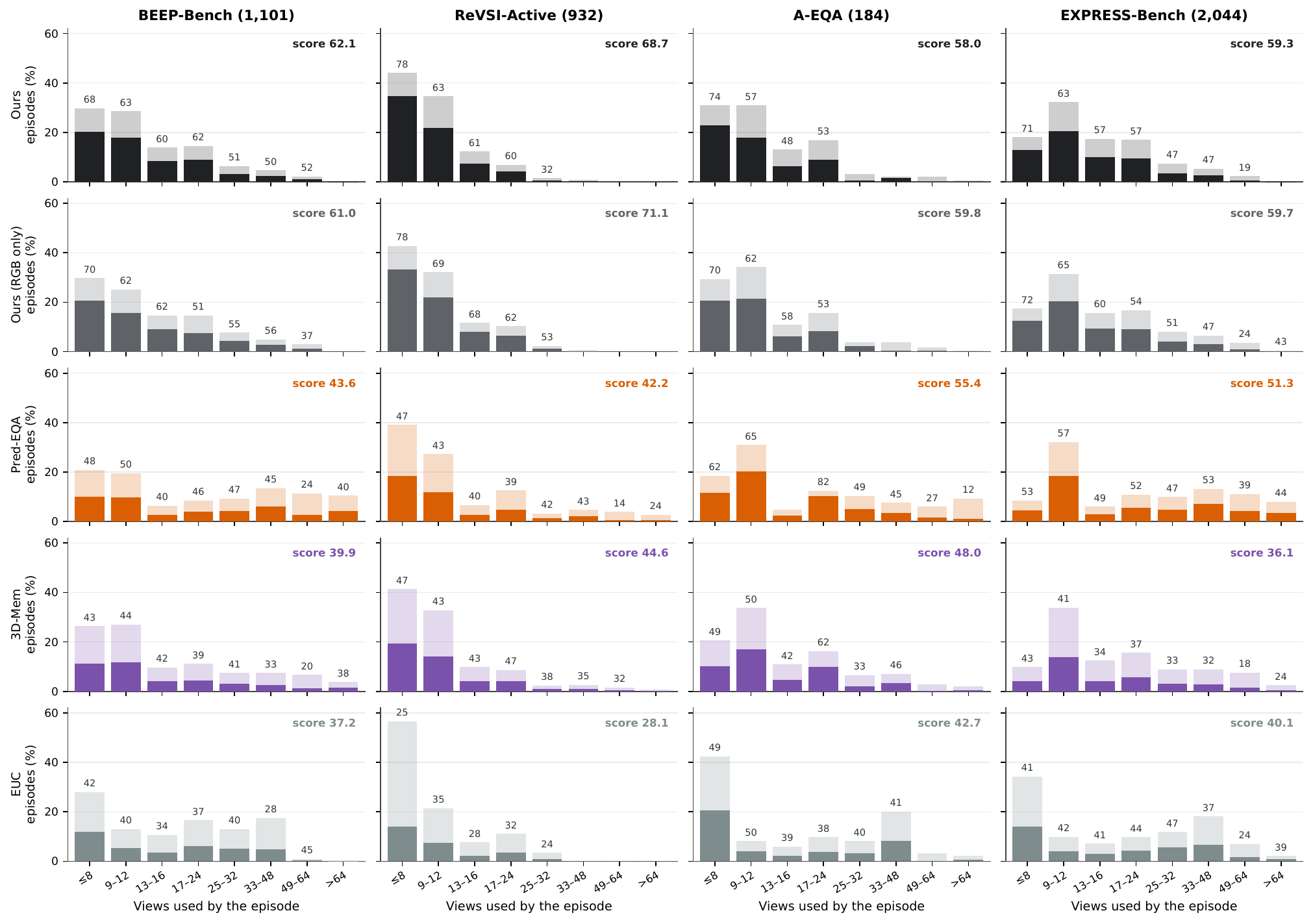}
  \captionsetup{hypcap=false}\captionof{figure}{\textbf{Episode distribution and accuracy by views used.} One panel per method and benchmark on uncapped episodes. Each bar height shows the share of episodes in that view bin, the solid fill shows the score contribution of that bin (summing to the overall episode mean at top right), and the label above each bar gives the bin's mean accuracy (shown for bins with at least $10$ episodes).}
  \label{fig:bars_views}
\end{minipage}
\end{center}

\begin{center}
\begin{minipage}{\linewidth}\centering
  \includegraphics[width=\linewidth]{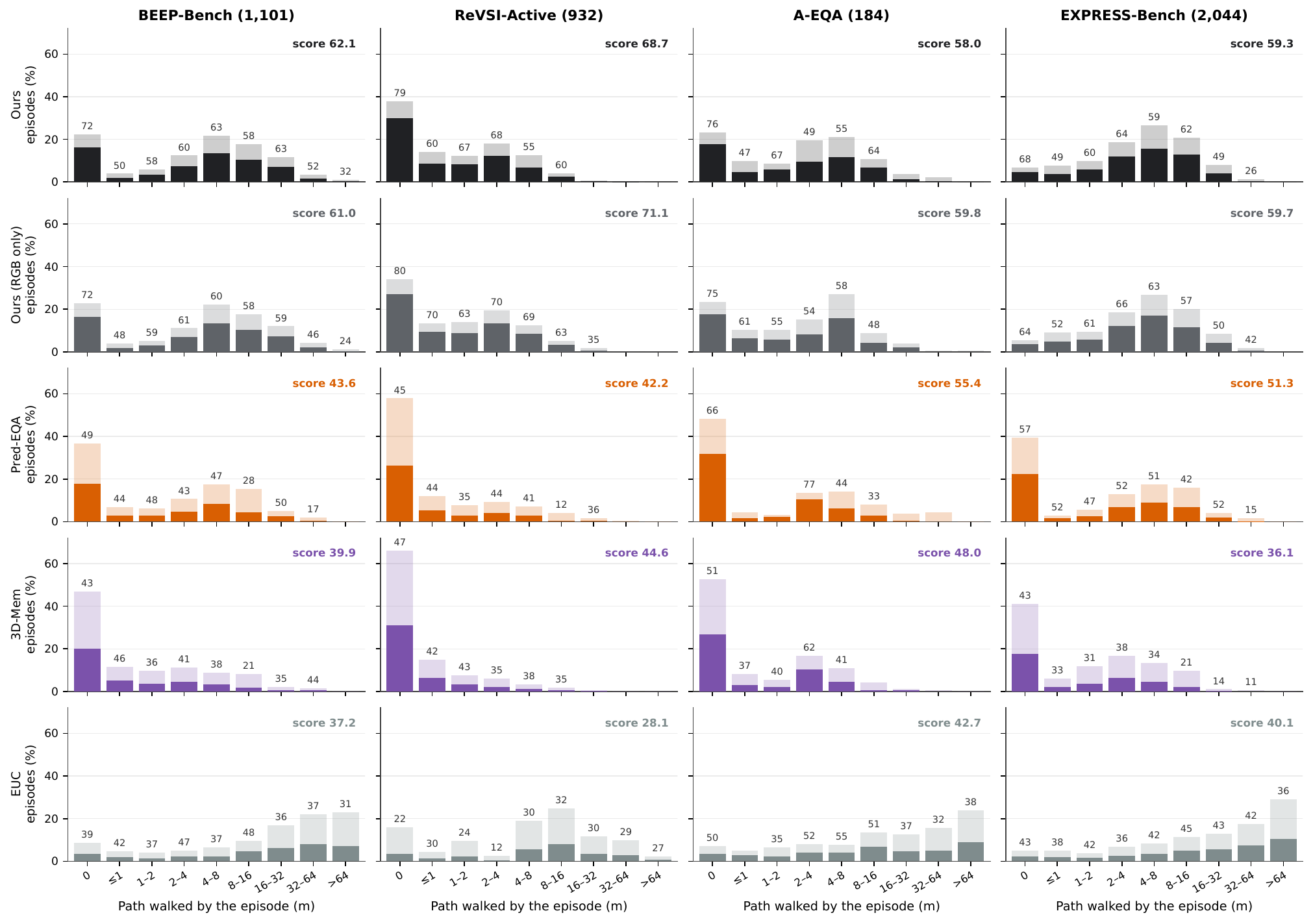}
  \captionsetup{hypcap=false}\captionof{figure}{\textbf{Episode distribution and accuracy by path walked.} Same layout as Fig.~\ref{fig:bars_views}, with episodes grouped by walked path length in meters.}
  \label{fig:bars_path}
\end{minipage}
\end{center}

\subsection{Number of Input Views}
\label{sec:supp_passive_views}
Figure~\ref{fig:supp_views} evaluates \ours across $4$, $8$, $16$, and $32$ unposed views sampled uniformly from each scene of passive QA and 3D grounding, alongside $8$-view and $32$-view baselines.
With just $16$ views, \ours surpasses every rerun $32$-view baseline on ReVSI, VSI-Debiased, and both ScanRefer and Multi3DRefer at IoU $0.25$. At IoU $0.5$, it leads at matched view counts ($32$ and $8$). Even at $8$ views, \ours outperforms every $32$-view QA-trained specialist on ReVSI and leads all $8$-view baselines across all four benchmarks. With fewer views, belief uncertainty is wider and the agent issues more queries per question.

\begin{center}
\begin{minipage}{\linewidth}\centering
  \includegraphics[width=\linewidth]{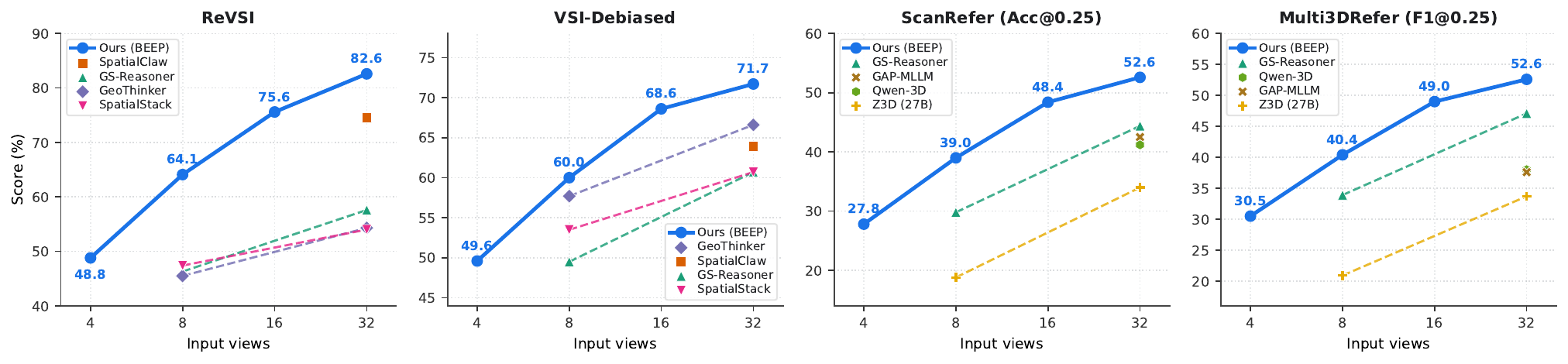}
  \captionsetup{hypcap=false}\captionof{figure}{\textbf{View-count scaling on passive QA and unposed 3D grounding.} \ours evaluated from $4$ to $32$ unposed views, plotted against the stored $8$-view and $32$-view runs of the baselines (dashed segments connect methods evaluated at both $8$ and $32$ views under identical uniform frame subsampling).}
  \label{fig:supp_views}
\end{minipage}
\end{center}

\clearpage
\subsection{Camera Accuracy and Pose Robustness}
\label{sec:supp_rgbonly}\label{sec:supp_camacc}\label{sec:supp_posenoise}

\paragraph{Posed vs.\ RGB-only geometric agreement.}
In Table~\ref{tab:active}, RGB-only \ours remains within $3$ points of posed \ours across all five active benchmarks. Comparing both conditions on the $744$ single-target held-out box queries of Table~\ref{tab:ablation} answered with a box under both settings (Table~\ref{tab:rgbonly_explain}), the errors on inter-object distances and object extents match within $1$\,cm. Table~\ref{tab:pose_views} further compares posed and RGB-only 3D grounding across view counts and target distances from camera~$1$: input poses help most at $8$ views and for targets beyond $4$\,m from view~$1$, where weak multi-view overlap increases unposed drift, whereas at $4$ views and for nearby targets ($\le 2$\,m) both settings perform comparably.

\begin{center}
\begin{minipage}{\linewidth}
  \captionsetup{hypcap=false}\captionof{table}{\textbf{Geometric agreement between posed and RGB-only beliefs.} Median geometric errors on the same $744$ single-target held-out box queries (Table~\ref{tab:ablation}) with and without input camera poses.}
  \label{tab:rgbonly_explain}
  \centering\footnotesize
  \setlength{\tabcolsep}{8pt}\renewcommand{\arraystretch}{1.12}
  \begin{tabular}{@{}lcc@{}}
    \toprule
    \textbf{Median error ($744$ queries)} & \textbf{Posed} & \textbf{RGB only} \\
    \midrule
    Object center, all ($744$) & $0.63$\,m & $0.66$\,m \\
    Object center, visible ($468$) & $0.23$\,m & $0.24$\,m \\
    Inter-object dist., all ($889$ pairs) & $0.44$\,m & $0.45$\,m \\
    Inter-object dist., visible ($421$) & $0.19$\,m & $0.20$\,m \\
    Box size, per axis & $0.105$\,m & $0.102$\,m \\
    \bottomrule
  \end{tabular}
\end{minipage}
\end{center}

\begin{center}
\begin{minipage}{\linewidth}
  \captionsetup{hypcap=false}\captionof{table}{\textbf{Posed vs.\ RGB-only 3D grounding.} Top: mean of ScanRefer accuracy and Multi3DRefer F1 on the expressions of Table~\ref{tab:infer} by view count. Bottom: ScanRefer validation ($32$ views) stratified by target distance from camera~$1$.}
  \label{tab:pose_views}
  \centering\footnotesize
  \setlength{\tabcolsep}{6pt}\renewcommand{\arraystretch}{1.12}
  \begin{tabular}{@{}lcccc@{}}
    \toprule
    & \multicolumn{2}{c}{\textbf{RGB only}} & \multicolumn{2}{c}{\textbf{Poses}} \\
    \cmidrule(lr){2-3}\cmidrule(l){4-5}
    & IoU .25 & IoU .5 & IoU .25 & IoU .5 \\
    \midrule
    $32$ views & 53.2 & 25.2 & 55.6 & 26.9 \\
    $8$ views & 38.3 & 16.9 & 44.7 & 21.1 \\
    $4$ views & 29.4 & 13.8 & 31.7 & 13.5 \\
    \midrule
    Target within $2$\,m & 61.4 & 33.7 & 61.3 & 32.4 \\
    $2$ to $4$\,m & 52.3 & 21.7 & 56.3 & 26.0 \\
    Beyond $4$\,m & 25.0 & 4.1 & 40.9 & 11.0 \\
    \bottomrule
  \end{tabular}
\end{minipage}
\end{center}

\paragraph{Predicted camera accuracy.}
Table~\ref{tab:camera} evaluates camera position and metric scale accuracy from unposed views across $325$ multi-view held-out sets ($5{,}910$ cameras, including $78$ zero-shot HM3D sets). The predicted camera of \ours (VGGT-Omega with \ours's predicted metric scale and gravity leveling, Eq.~\eqref{eq:cam_align}) yields the lowest position error ($0.128$\,m) and scale error ($4.7\%$), outperforming VGGT-Omega with its native scale ($0.365$\,m / $34.1\%$), VGGT-Omega scaled by MoGe-2~\cite{wang2025moge2} ($0.143$\,m / $5.3\%$), MapAnything~\cite{keetha2026mapanything} ($0.444$\,m / $14.7\%$, $3.5\times$ larger position error), and the means of the camera uncertainty head ($0.168$\,m / $5.6\%$). The $95\%$ radius of the camera uncertainty head encloses $97.1\%$ of true camera positions around these predicted cameras.

\begin{center}
\begin{minipage}{\linewidth}
  \captionsetup{hypcap=false}\captionof{table}{\textbf{Camera accuracy from unposed views.} Position error: root mean square over the cameras of a view set, in the frame of camera~$1$, median over the sets. Scale error: median relative error of the distance of the cameras from camera~$1$. Inside $\rcal$: share of the cameras whose true horizontal position lies within the $95\%$ radius of the camera uncertainty head.}
  \label{tab:camera}
  \centering\footnotesize
  \setlength{\tabcolsep}{6pt}\renewcommand{\arraystretch}{1.12}
  \begin{tabular}{lccc}
    \toprule
    \textbf{Cameras} & \textbf{Position error (m)} & \textbf{Scale error (\%)} & \textbf{Inside $\rcal$ (\%)} \\
    \midrule
    MapAnything & 0.444 & 14.7 & -- \\
    VGGT-Omega, own scale & 0.365 & 34.1 & -- \\
    VGGT-Omega, scale of MoGe-2 & 0.143 & 5.3 & -- \\
    Mean of the camera uncertainty head & 0.168 & 5.6 & 94.0 \\
    \midrule
    \rowcolor{rowshade}Ours (predicted camera) & 0.128 & 4.7 & 97.1 \\
    \bottomrule
  \end{tabular}
\end{minipage}
\end{center}

\paragraph{Pose noise.}
Table~\ref{tab:pose_noise} adds zero-mean Gaussian noise to the position and rotation of every input pose after view~$1$ and compares posed \ours with RGB-only \ours on static box quality, 3D grounding, and active exploration. Active QA is unaffected: up to $50$\,cm and $10^\circ$ of pose noise, correctness stays within run-to-run variation on both \bench ($63.2$--$64.2$) and ReVSI-Active ($66.6$--$68.3$). On static box queries and ScanRefer grounding, which score boxes in the global frame, RGB-only \ours matches posed \ours on the box queries and is ahead of it in grounding once the poses carry $10$\,cm and $2^\circ$ of noise.

\begin{center}
\begin{minipage}{\linewidth}
  \captionsetup{hypcap=false}\captionof{table}{\textbf{Posed \ours under pose noise.} Noise is the root mean square of position and rotation error on every view after view~$1$ (view~$1$ exact). mAP is evaluated on the posed box queries of Table~\ref{tab:ablation} (last row: unposed), ScanRefer on the $500$ expressions of Table~\ref{tab:infer} (the RGB-only entry matches Table~\ref{tab:state_swap}), and active columns on \bench ($1{,}101$ episodes) and ReVSI-Active ($932$ episodes) under the Table~\ref{tab:active} protocol.}
  \label{tab:pose_noise}
  \centering\footnotesize
  \setlength{\tabcolsep}{4.8pt}\renewcommand{\arraystretch}{1.12}
  \resizebox{\ifdim\width>\linewidth\linewidth\else\width\fi}{!}{%
  \begin{tabular}{lcccccccc}
    \toprule
    & \multicolumn{2}{c}{\textbf{mAP}} & \multicolumn{2}{c}{\textbf{ScanRefer}} & \multicolumn{2}{c}{\textbf{\bench}} & \multicolumn{2}{c}{\textbf{ReVSI-Active}} \\
    \cmidrule(lr){2-3}\cmidrule(lr){4-5}\cmidrule(lr){6-7}\cmidrule(l){8-9}
    \textbf{Input poses} & Visible & All & IoU .25 & IoU .5 & Corr. & SPL & Corr. & SPL \\
    \midrule
    Exact & 36.1 & 19.5 & 57.2 & 28.8 & 63.9 & 53.1 & 67.4 & 67.4 \\
    $10$\,cm, $2^\circ$ & 30.3 & 16.5 & 52.4 & 20.0 & 64.0 & 53.9 & 67.0 & 67.0 \\
    $25$\,cm, $5^\circ$ & 24.2 & 13.7 & 46.6 & 13.6 & 63.2 & 52.3 & 68.3 & 68.3 \\
    $50$\,cm, $10^\circ$ & 19.3 & 10.7 & 38.2 & 8.6 & 64.2 & 53.0 & 66.6 & 66.6 \\
    \midrule
    \rowcolor{rowshade}None (RGB only) & 30.0 & 16.1 & 54.4 & 24.8 & 62.3 & 50.9 & 70.3 & 70.3 \\
    \bottomrule
  \end{tabular}}
\end{minipage}
\end{center}

\paragraph{Camera uncertainty.}
RGB-only inference does not match ground-truth poses automatically: in RGB-only runs the agent also receives the $95\%$ uncertainty radius $\rcal$ of each predicted camera. Without this camera radius on the exact same predicted cameras, correctness on ReVSI-Active drops by $7.6$ points ($70.3$ to $62.7$), whereas \bench remains within its run-to-run variation ($\pm 1.3$, Table~\ref{tab:runs}), as shown in Table~\ref{tab:cam_radius}. Exposing camera uncertainty is thus central to closing the gap to posed exploration, bringing RGB-only \ours within roughly $2$ points of posed \ours across all five active benchmarks over three runs (Table~\ref{tab:runs}).

\begin{center}
\begin{minipage}{\linewidth}
  \captionsetup{hypcap=false}\captionof{table}{\textbf{RGB-only agent with and without the camera radius.} The $95\%$ radius $\rcal$ of each predicted camera is shown to the agent or hidden, using the same cameras and the Table~\ref{tab:active} protocol.}
  \label{tab:cam_radius}
  \centering\footnotesize
  \setlength{\tabcolsep}{6pt}\renewcommand{\arraystretch}{1.12}
  \begin{tabular}{lcccc}
    \toprule
    & \multicolumn{2}{c}{\textbf{\bench}} & \multicolumn{2}{c}{\textbf{ReVSI-Active}} \\
    \cmidrule(lr){2-3}\cmidrule(l){4-5}
    \textbf{Camera radius} & Corr. & SPL & Corr. & SPL \\
    \midrule
    \rowcolor{rowshade}Shown & 62.3 & 50.9 & 70.3 & 70.3 \\
    Hidden & 62.6 & 51.5 & 62.7 & 62.7 \\
    \bottomrule
  \end{tabular}
\end{minipage}
\end{center}

\subsection{Renderer Variation}
\label{sec:supp_renderers}
Table~\ref{tab:renderers} evaluates all $560$ simulated questions of \bench across three renderers (MuJoCo from Table~\ref{tab:active}, Filament, and Isaac RTX) with the same houses, start poses, and camera intrinsics. \ours's correctness varies by only $1.1$ points across renderers, maintaining a $25$--$31$ point margin over MemoryExplorer and Pred-EQA in every rendering condition.

\begin{center}
\begin{minipage}{\linewidth}
  \captionsetup{hypcap=false}\captionof{table}{\textbf{\bench (Sim, $560$ questions) under three renderers.} MuJoCo (Table~\ref{tab:active}), Filament, and Isaac RTX on the same houses, start poses, and cameras, scored under the Table~\ref{tab:active} rule (subtype macro, \%, with unanswered $=0$ for Pred-EQA and \ours and all episodes scored for MemoryExplorer$^{\dagger}$, which has no stop-to-answer decision).}
  \label{tab:renderers}
  \centering\footnotesize
  \setlength{\tabcolsep}{5pt}\renewcommand{\arraystretch}{1.12}
  \begin{tabular}{llcccc}
    \toprule
    \textbf{Method} & \textbf{Renderer} & \textbf{Corr.} & \textbf{SPL} & \textbf{Views}${\downarrow}$ & \textbf{Path (m)} \\
    \midrule
    MemoryExplorer$^{\dagger}$ & MuJoCo & 30.4 & 27.9 & 49.8 & 8.9 \\
     & Filament & 33.7 & 30.4 & 50.7 & 9.1 \\
     & Isaac RTX & 32.3 & 29.0 & 50.1 & 9.0 \\
    \midrule
    Pred-EQA & MuJoCo & 31.6 & 30.7 & 37.3 & 6.2 \\
     & Filament & 29.0 & 27.9 & 37.5 & 6.2 \\
     & Isaac RTX & 29.0 & 28.2 & 36.5 & 6.0 \\
    \midrule
    \rowcolor{rowshade}Ours & MuJoCo & 59.5 & 48.2 & 18.4 & 13.1 \\
    \rowcolor{rowshade} & Filament & 58.8 & 47.0 & 18.1 & 12.2 \\
    \rowcolor{rowshade} & Isaac RTX & 59.9 & 47.6 & 18.3 & 12.6 \\
    \bottomrule
  \end{tabular}
\end{minipage}
\end{center}

\subsection{Synonym Queries}
\label{sec:supp_openvocab}
\texttt{FIND(name)} accepts free text, so we test names other than the dataset labels on the box queries of Table~\ref{tab:ablation}. Each query whose category has a synonym ($4{,}666$ queries, $625$ of the $677$ categories) is asked again with the synonym, which for $191$ categories is a name never seen in training. With synonyms, \ours keeps $88\%$ of its mAP and returns $87.8\%$ of the boxes it found under the dataset label, at a median center shift of $1.3$\,cm. With names never seen in training, it keeps $78\%$ (Table~\ref{tab:openvocab}).

\begin{center}
\begin{minipage}{\linewidth}
  \captionsetup{hypcap=false}\captionof{table}{\textbf{Queries by synonym.} Columns report mAP@$0.25$ on fully visible and all objects (pooled over posed and RGB-only inputs), the share of dataset-label mAP retained on the same queries, the share of dataset-label boxes recovered at IoU $\ge 0.25$ with their median center shift, and the share of absent-category queries returning no box.}
  \label{tab:openvocab}
  \centering\footnotesize
  \setlength{\tabcolsep}{3.8pt}\renewcommand{\arraystretch}{1.12}
  \resizebox{\ifdim\width>\linewidth\linewidth\else\width\fi}{!}{%
  \begin{tabular}{lcccccc}
    \toprule
    \textbf{Query name} & \textbf{Queries} & \textbf{mAP (visible / all)} & \textbf{Kept (visible / all)} & \textbf{Boxes found again} & \textbf{Center shift} & \textbf{Absent: no box} \\
    \midrule
    Dataset labels & $4{,}666$ & $30.1 / 15.8$ & $100\% / 100\%$ & -- & -- & $64.8\%$ \\
    \rowcolor{rowshade}Synonyms, all & $4{,}666$ & $26.5 / 13.8$ & $88.1\% / 87.0\%$ & $87.8\%$ & $1.3$\,cm & $65.3\%$ \\
    \quad name seen in training ($434$ categories) & $3{,}320$ & $29.5 / 15.3$ & $91.6\% / 91.0\%$ & $90.1\%$ & $1.1$\,cm & $63.1\%$ \\
    \quad name never seen in training ($191$) & $1{,}346$ & $18.6 / \phantom{0}9.5$ & $78.0\% / 75.3\%$ & $80.3\%$ & $1.8$\,cm & $68.9\%$ \\
    \quad no word shared with the label & $2{,}976$ & $27.0 / 14.7$ & $83.5\% / 84.8\%$ & $86.8\%$ & $1.3$\,cm & $62.1\%$ \\
    \bottomrule
  \end{tabular}}
\end{minipage}
\end{center}

\clearpage
\subsection{Agent Model and Thinking Effort}
\label{sec:supp_agents}
The main experiments use one agent, Qwen3.8-27B at its highest thinking effort. We repeat the evaluations with the same model at low thinking effort and with thinking disabled, and with Gemma-4-26B-A4B~\cite{gemmateam2026gemma4}, a mixture-of-experts model of another family with about $4$B active parameters per token, with thinking enabled. \ours, the prompts, the agent loop and the budgets are unchanged. Qwen3.8-27B with thinking disabled uses its sampling preset for that mode (temperature $0.7$, top-$p$ $0.8$, presence penalty $1.5$), and Gemma-4 uses temperature $1.0$, top-$p$ $0.95$ and top-$k$ $64$.

Table~\ref{tab:agent_swap} evaluates \ours with each agent across all benchmarks of Tables~\ref{tab:active}--\ref{tab:grounding}. Grounding depends least on the agent since the boxes come from \ours, with IoU $0.25$ staying within $9$ points on both benchmarks. Even at low thinking effort, Qwen3.8-27B with \ours still outperforms every high-thinking Qwen3.8-27B baseline on \bench, ReVSI-Active, GOAT-Bench, ReVSI, VSI-Debiased, ScanRefer, and Multi3DRefer. Questions requiring viewpoint transformations (MindCube, MindCube-Alt) drop most when thinking is disabled and recover most of that loss at low effort, while Table~\ref{tab:agent_state} below shows that \ours provides substantial gains for every agent configuration compared to reasoning from images alone.

\begin{center}
\begin{minipage}{\linewidth}
  \captionsetup{hypcap=false}\captionof{table}{\textbf{\ours with other agents.} Metrics as in Tables~\ref{tab:active}--\ref{tab:grounding}, whose agent is the first row.}
  \label{tab:agent_swap}
  \centering\footnotesize
  \setlength{\tabcolsep}{4.2pt}\renewcommand{\arraystretch}{1.12}
  \resizebox{\ifdim\width>\linewidth\linewidth\else\width\fi}{!}{%
  \begin{tabular}{lccccccccccc}
    \toprule
    & \multicolumn{2}{c}{\textbf{\bench}} & \multicolumn{2}{c}{\textbf{ReVSI-Active}} & \multicolumn{2}{c}{\textbf{A-EQA}} & \multicolumn{3}{c}{\textbf{EXPRESS-Bench}} & \multicolumn{2}{c}{\textbf{GOAT-Bench}} \\
    \cmidrule(lr){2-3}\cmidrule(lr){4-5}\cmidrule(lr){6-7}\cmidrule(lr){8-10}\cmidrule(l){11-12}
    \textbf{Agent} & Corr. & SPL & Corr. & SPL & LLM-Match & LLM-SPL & $C$ & $C^{*}$ & $E_{\text{path}}$ & SR & SPL \\
    \midrule
    \rowcolor{rowshade}Qwen3.8-27B & 63.9 & 53.1 & 67.4 & 67.4 & 58.0 & 56.0 & 59.2 & 63.9 & 48.3 & 70.3 & 54.0 \\
    Qwen3.8-27B, low thinking effort & 55.5 & 50.6 & 60.5 & 60.5 & 49.6 & 48.5 & 51.9 & 57.5 & 43.9 & 64.3 & 49.5 \\
    Qwen3.8-27B, thinking disabled & 47.0 & 46.0 & 56.1 & 56.1 & 45.2 & 44.6 & 34.1 & 42.0 & 32.7 & 57.0 & 42.2 \\
    Gemma-4-26B-A4B & 55.8 & 48.0 & 57.0 & 56.9 & 45.9 & 43.6 & 43.7 & 50.0 & 34.3 & 61.9 & 44.7 \\
    \bottomrule
  \end{tabular}}

  \vspace{0.6em}
  \resizebox{\ifdim\width>\linewidth\linewidth\else\width\fi}{!}{%
  \begin{tabular}{lccccccccccc}
    \toprule
    & \multicolumn{7}{c}{\textbf{Passive QA}} & \multicolumn{2}{c}{\textbf{ScanRefer}} & \multicolumn{2}{c}{\textbf{Multi3DRefer}} \\
    \cmidrule(lr){2-8}\cmidrule(lr){9-10}\cmidrule(l){11-12}
    \textbf{Agent} & ReVSI & ReVSI$_{932}$ & VSI-D. & MindCube & MC-Alt & Real-3DQA & MMSI & IoU .25 & IoU .5 & IoU .25 & IoU .5 \\
    \midrule
    \rowcolor{rowshade}Qwen3.8-27B & 82.6 & 84.4 & 71.7 & 86.4 & 81.7 & 53.7 & 64.2 & 52.6 & 24.4 & 52.6 & 27.1 \\
    Qwen3.8-27B, low thinking effort & 78.6 & 81.5 & 68.8 & 82.3 & 73.1 & 50.6 & 59.2 & 49.4 & 23.4 & 50.3 & 26.3 \\
    Qwen3.8-27B, thinking disabled & 71.8 & 77.4 & 63.5 & 58.5 & 38.4 & 45.5 & 43.2 & 46.6 & 22.4 & 48.1 & 25.1 \\
    Gemma-4-26B-A4B & 71.5 & 66.7 & 63.4 & 74.8 & 65.8 & 42.6 & 50.9 & 43.8 & 21.3 & 44.1 & 24.8 \\
    \bottomrule
  \end{tabular}}
\end{minipage}
\end{center}

Table~\ref{tab:agent_state} compares each agent with \ours against the same agent on images alone (the first and fifth rows of Table~\ref{tab:infer}). With \ours, every agent answers more questions correctly from fewer views and a shorter path, and on the images alone it grounds almost nothing. With thinking disabled, the agent on the images alone takes four times the views of the agent with \ours. Gemma-4 with \ours is ahead of Qwen3.8-27B on the images alone in every column.

\begin{center}
\begin{minipage}{\linewidth}
  \captionsetup{hypcap=false}\captionof{table}{\textbf{Each agent with and without \ours.} With \ours (\cmark) and on the images alone (\xmark). Data and metrics as in Table~\ref{tab:infer}.}
  \label{tab:agent_state}
  \centering\footnotesize
  \setlength{\tabcolsep}{6pt}\renewcommand{\arraystretch}{1.12}
  \begin{tabular}{lcccccccc}
    \toprule
    & & \textbf{Passive} & \multicolumn{4}{c}{\textbf{Active}} & \multicolumn{2}{c}{\textbf{Grounding}} \\
    \cmidrule(lr){3-3}\cmidrule(lr){4-7}\cmidrule(l){8-9}
    \textbf{Agent} & \textbf{\ours} & \textbf{QA} & \textbf{Corr.} & \textbf{SPL} & \textbf{Path} & \textbf{Views} & \textbf{IoU .25} & \textbf{IoU .5} \\
    \midrule
    \rowcolor{rowshade}Qwen3.8-27B & \cmark & 84.0 & 65.9 & 60.4 & 5.4 & 12.8 & 53.2 & 25.2 \\
    & \xmark & 66.4 & 51.7 & 41.0 & 12.7 & 28.3 & 6.8 & 3.0 \\
    \midrule
    \rowcolor{rowshade}Qwen3.8-27B, low thinking effort & \cmark & 80.2 & 58.0 & 55.6 & 2.8 & 9.7 & 49.1 & 23.5 \\
    & \xmark & 59.3 & 48.0 & 40.6 & 9.9 & 21.5 & 3.5 & 2.2 \\
    \midrule
    \rowcolor{rowshade}Qwen3.8-27B, thinking disabled & \cmark & 71.6 & 51.5 & 51.1 & 1.0 & 7.9 & 48.1 & 22.4 \\
    & \xmark & 52.6 & 39.0 & 27.8 & 27.6 & 33.0 & 2.8 & 2.5 \\
    \midrule
    \rowcolor{rowshade}Gemma-4-26B-A4B & \cmark & 71.9 & 56.4 & 52.5 & 5.1 & 13.4 & 43.3 & 21.6 \\
    & \xmark & 46.2 & 38.7 & 31.7 & 12.6 & 27.1 & 3.3 & 3.0 \\
    \bottomrule
  \end{tabular}
\end{minipage}
\end{center}

\clearpage
\subsection{Inference Time}
\label{sec:timing}
We benchmark single-query and single-episode wall-clock latency after warm-up on idle H100 GPUs (Table~\ref{tab:times}). \ours itself is lightweight: encoding $32$ unposed views takes $1.0$\,s on a single H100 ($19.7$\,GB peak memory) and decoding takes $0.27$\,s per entity (Table~\ref{tab:ablation}), so frozen thinking-VLM inference accounts for $83\%$ of passive latency ($30.6$\,s VLM vs.\ $6.3$\,s \ours) and $71\%$ of active episode latency ($102$\,s VLM vs.\ $42$\,s \ours and simulator). Under the same frozen Qwen3.8-27B agent, \ours is $9.2\times$ faster than SpatialClaw passively ($36.9$\,s vs.\ $338$\,s across $50$ ReVSI questions, averaging $3.7$ vs.\ $16.7$ VLM calls) and $3.1\times$ faster than Pred-EQA actively ($144$\,s vs.\ $453$\,s across $16$ posed ReVSI-Active episodes), while matching 3D-Mem ($123$\,s) with $+21.9$ points higher correctness. The uncapped view counts mirror this gap (Fig.~\ref{fig:bars_views}), with \ours and 3D-Mem finishing most episodes within $16$ views while Pred-EQA uses more than $32$ views on a third of episodes in \bench and EXPRESS-Bench (vs.\ $7$--$8\%$ for \ours).

\begin{center}
\begin{minipage}{\linewidth}
  \captionsetup{hypcap=false}\captionof{table}{\textbf{End-to-end inference time.} $\ddagger$ marks methods using Qwen3.8-27B as the frozen thinking VLM agent. Calls: agent VLM calls per question. Tools: tool calls per question (for \ours, queries). Passive timings average $50$ ReVSI questions and active timings average $16$ posed ReVSI-Active episodes (including scene loading), while accuracy columns reproduce Tables~\ref{tab:active} and~\ref{tab:passive}.}
  \label{tab:times}
  \centering\footnotesize
  \setlength{\tabcolsep}{5pt}\renewcommand{\arraystretch}{1.12}
  \begin{tabular}{lcccc}
    \toprule
    \textbf{Passive QA} & \textbf{Calls} & \textbf{Tools} & \textbf{s / question} & \textbf{ReVSI} \\
    \midrule
    GeoThinker & 1 & -- & 1.7 & 54.3 \\
    SpatialStack & 1 & -- & 1.8 & 54.0 \\
    GS-Reasoner & 1 & -- & 16.2 & 57.6 \\
    SpatialClaw$^{\ddagger}$ & 16.7 & 10.9 & 338 & 74.5 \\
    \rowcolor{rowshade}Ours$^{\ddagger}$ & 3.7 & 1.8 & 36.9 \,($6.3$ \ours) & 82.6 \\
    \midrule
    \textbf{Active QA} & \textbf{Steps} & \textbf{s / step} & \textbf{s / episode} & \textbf{Corr.} \\
    \midrule
    MemoryExplorer & 4.3 & 3.5 & 17 & 22.5 \\
    EUC$^{\ddagger}$ & 8.6 & 0.4 & 8 & 30.3 \\
    3D-Mem$^{\ddagger}$ & 1.6 & 78 & 123 & 45.5 \\
    Pred-EQA$^{\ddagger}$ & 2.4 & 191 & 453 & 44.0 \\
    \rowcolor{rowshade}Ours$^{\ddagger}$ & 7.6 & 19 & 144 \,($42$ \ours + sim) & 67.4 \\
    \bottomrule
  \end{tabular}
\end{minipage}
\end{center}

\subsection{Run-to-Run Variation}
\label{sec:supp_runs}
Because the agent samples its tokens, repeated runs of the same evaluation can vary slightly. We run every evaluation of \ours in Tables~\ref{tab:active}--\ref{tab:grounding} three times (Table~\ref{tab:runs}). With poses, the standard deviation across runs is at most $1.1$ points (on A-EQA with $184$ questions) and at most $0.2$ points on 3D grounding. From RGB only, it is at most $1.7$ points. Tables~\ref{tab:active}--\ref{tab:grounding} report the first run, while the \bench half of the active columns in Table~\ref{tab:infer} averages two runs for the \ours rows.

\begin{center}
\begin{minipage}{\linewidth}
  \captionsetup{hypcap=false}\captionof{table}{\textbf{Run-to-run variation of \ours.} Values reported in Tables~\ref{tab:active}--\ref{tab:grounding} alongside the mean and standard deviation over three runs. Grounding is evaluated from $32$ unposed views.}
  \label{tab:runs}
  \centering\footnotesize
  \setlength{\tabcolsep}{4.2pt}\renewcommand{\arraystretch}{1.12}
  \resizebox{\ifdim\width>\linewidth\linewidth\else\width\fi}{!}{%
  \begin{tabular}{lcccccccccc}
    \toprule
    & \multicolumn{2}{c}{\textbf{\bench}} & \textbf{ReVSI-Active} & \multicolumn{2}{c}{\textbf{A-EQA}} & \multicolumn{3}{c}{\textbf{EXPRESS-Bench}} & \multicolumn{2}{c}{\textbf{GOAT-Bench}} \\
    \cmidrule(lr){2-3}\cmidrule(lr){4-4}\cmidrule(lr){5-6}\cmidrule(lr){7-9}\cmidrule(l){10-11}
    & Corr. & SPL & Corr. & LLM-Match & LLM-SPL & $C$ & $C^{*}$ & $E_{\text{path}}$ & SR & SPL \\
    \midrule
    Table~\ref{tab:active} & 63.9 & 53.1 & 67.4 & 58.0 & 56.0 & 59.2 & 63.9 & 48.3 & 70.3 & 54.0 \\
    \rowcolor{rowshade}Three runs & 64.1\,$\pm$\,0.5 & 53.4\,$\pm$\,0.3 & 66.6\,$\pm$\,0.7 & 56.7\,$\pm$\,1.1 & 54.9\,$\pm$\,1.1 & 59.3\,$\pm$\,0.5 & 64.1\,$\pm$\,0.6 & 48.0\,$\pm$\,0.4 & 70.8\,$\pm$\,0.9 & 53.8\,$\pm$\,0.8 \\
    \midrule
    Table~\ref{tab:active}, RGB only & 62.3 & 50.9 & 70.3 & 59.8 & 58.3 & 59.5 & 64.3 & 48.6 & 70.6 & 51.8 \\
    \rowcolor{rowshade}Three runs, RGB only & 63.5\,$\pm$\,1.3 & 52.5\,$\pm$\,1.7 & 68.7\,$\pm$\,1.4 & 58.7\,$\pm$\,1.0 & 56.5\,$\pm$\,1.7 & 58.5\,$\pm$\,1.0 & 63.4\,$\pm$\,1.1 & 48.0\,$\pm$\,0.8 & 70.4\,$\pm$\,0.5 & 51.4\,$\pm$\,0.6 \\
    \bottomrule
  \end{tabular}}

  \vspace{0.7em}
  \resizebox{\ifdim\width>\linewidth\linewidth\else\width\fi}{!}{%
  \begin{tabular}{lccccccccccc}
    \toprule
    & \multicolumn{7}{c}{\textbf{Passive QA}} & \multicolumn{2}{c}{\textbf{ScanRefer}} & \multicolumn{2}{c}{\textbf{Multi3DRefer}} \\
    \cmidrule(lr){2-8}\cmidrule(lr){9-10}\cmidrule(l){11-12}
    & ReVSI & ReVSI$_{932}$ & VSI-D. & MindCube & MC-Alt & Real-3DQA & MMSI & IoU .25 & IoU .5 & IoU .25 & IoU .5 \\
    \midrule
    Tables~\ref{tab:passive}, \ref{tab:grounding} & 82.6 & 84.4 & 71.7 & 86.4 & 81.7 & 53.7 & 64.2 & 52.6 & 24.4 & 52.6 & 27.1 \\
    \rowcolor{rowshade}Three runs & 82.5\,$\pm$\,0.3 & 84.1\,$\pm$\,0.3 & 71.9\,$\pm$\,0.7 & 87.3\,$\pm$\,0.9 & 82.3\,$\pm$\,0.7 & 54.1\,$\pm$\,0.4 & 64.2\,$\pm$\,0.1 & 52.4\,$\pm$\,0.2 & 24.3\,$\pm$\,0.1 & 52.6\,$\pm$\,0.1 & 27.2\,$\pm$\,0.1 \\
    \bottomrule
  \end{tabular}}
\end{minipage}
\end{center}

\clearpage
\section{Qualitative Examples and Failure Cases}
\label{sec:gallery}
Figures~\ref{fig:qual_ext_beep_sim}--\ref{fig:qual_ext_multi3drefer} show five examples for each of the $13$ benchmarks in Tables~\ref{tab:active}--\ref{tab:grounding} using a shared five-row outcome layout: row~1 shows an example where \ours and most baselines are correct, rows~2 and~3 where \ours is correct and most baselines are wrong, row~4 where \ours is wrong and most baselines are correct, and row~5 where every method is wrong. All views, paths, answers, and boxes come directly from the stored evaluation runs. Across the gallery, HM3D views (A-EQA, EXPRESS-Bench, GOAT-Bench) are re-rendered at the recorded poses, ground-truth camera poses are used for 2D/plan visualization only, all active comparisons share the same agent VLM, and the stored records of 3D-Mem do not log intermediate camera paths. Figures~\ref{fig:qual_more}, \ref{fig:qual_grounding_8v}, \ref{fig:qual_seg}, and~\ref{fig:qual_failures} additionally show a four-stage active progression, sparse $8$-view grounding, instance masks from the \tok{seg} token, and representative failure cases.

\subsection{Agent Traces}\label{sec:qual_trace}
Figures~\ref{fig:trace_beep_sim}--\ref{fig:trace_multi3drefer} follow one episode of each benchmark turn by turn, chosen among episodes answered correctly by \ours. The left column shows each agent action and a quoted sentence of its reasoning from the stored run. The right column shows the returned \ours output: a top-down plan with entity $95\%$ position regions, the walked path and new views after a move, and the key numbers in the reply.

\begin{center}
\begin{minipage}{\linewidth}\centering
  \includegraphics[width=\linewidth,height=.9\textheight,keepaspectratio]{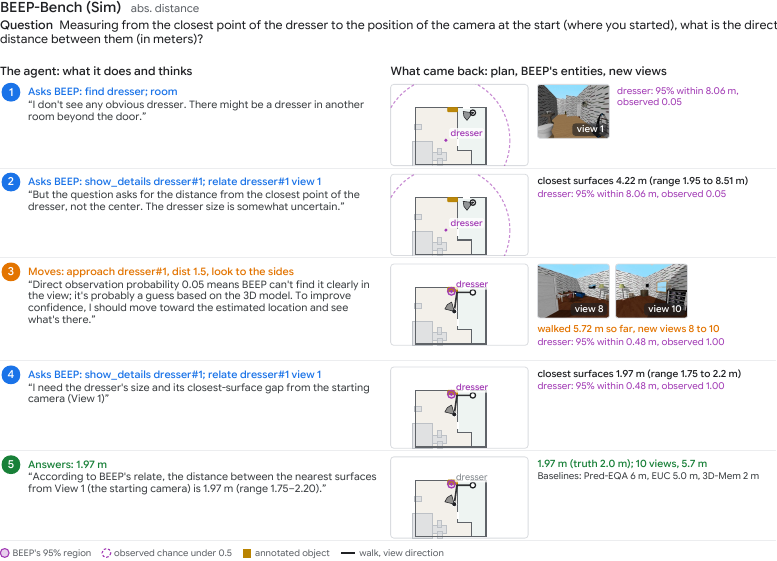}
  \captionsetup{hypcap=false}\captionof{figure}{\textbf{\bench (Sim): one episode, turn by turn.} \ours returns the dresser before any view has shown it, with an observed chance of $0.05$, a $95\%$ radius of $8.1$\,m, and a closest-surface distance of $4.22$\,m (range $1.95$ to $8.51$\,m). The agent notes this and walks $5.7$\,m toward the dresser, after which the observed chance reaches $1.00$, the radius shrinks to $0.48$\,m, and the range narrows to $1.75$ to $2.2$\,m. It answers $1.97$\,m (truth $2.0$\,m), while Pred-EQA and EUC answer $6$ and $5.0$\,m, and 3D-Mem $2$\,m.}
  \label{fig:trace_beep_sim}
\end{minipage}
\end{center}

\begin{center}
\begin{minipage}{\linewidth}\centering
  \includegraphics[width=\linewidth,height=.9\textheight,keepaspectratio]{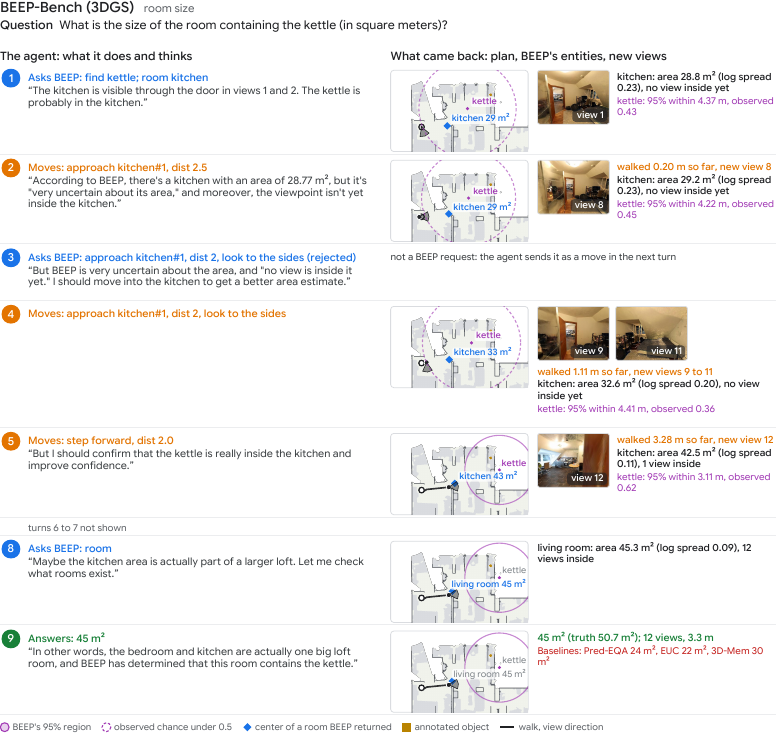}
  \captionsetup{hypcap=false}\captionof{figure}{\textbf{\bench (3DGS): one episode, turn by turn.} \ours first returns a kitchen of $28.8$\,m$^2$ that no view is inside yet. After the agent walks in, \ours returns one living room of $45.3$\,m$^2$ that holds all $12$ views, and the agent answers $45$\,m$^2$ (truth $50.7$\,m$^2$), while the baselines answer $24$, $22$, and $30$\,m$^2$.}
  \label{fig:trace_beep_3dgs}
\end{minipage}
\end{center}

\begin{center}
\begin{minipage}{\linewidth}\centering
  \includegraphics[width=\linewidth,height=.9\textheight,keepaspectratio]{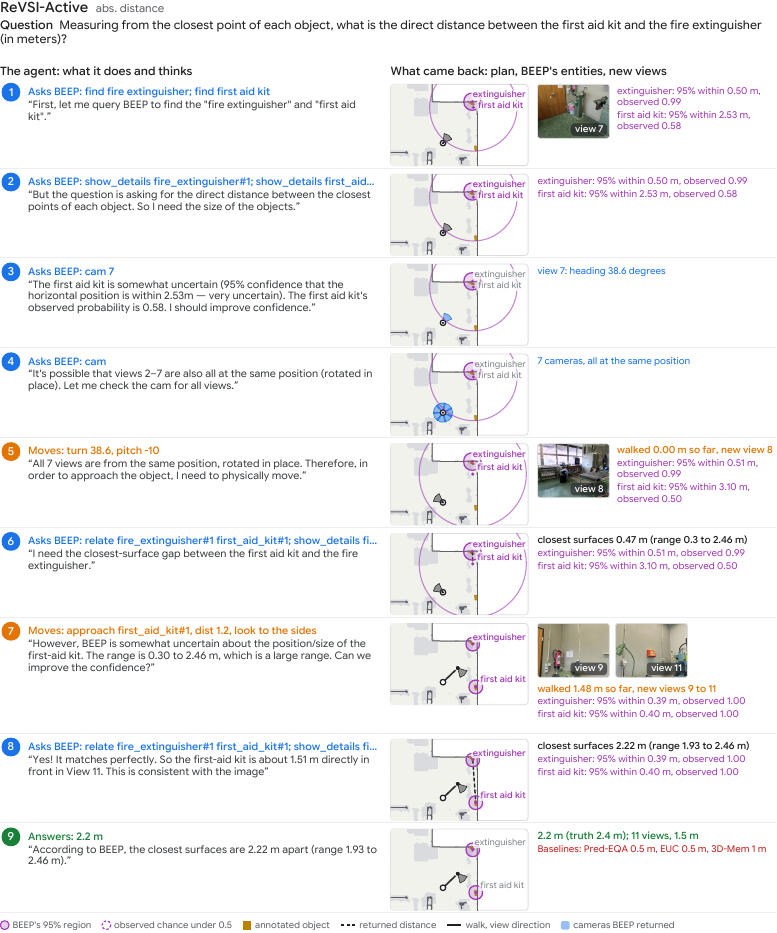}
  \captionsetup{hypcap=false}\captionof{figure}{\textbf{ReVSI-Active: one episode, turn by turn.} Before the approach, \ours returns a gap of $0.47$\,m between the two objects with a range of $0.3$ to $2.46$\,m. The agent notes the wide range and approaches the first aid kit. The gap becomes $2.22$\,m (range $1.93$ to $2.46$\,m) and it answers $2.2$\,m (truth $2.4$\,m), while the baselines answer $0.5$, $0.5$, and $1$\,m.}
  \label{fig:trace_revsi_active}
\end{minipage}
\end{center}

\begin{center}
\begin{minipage}{\linewidth}\centering
  \includegraphics[width=\linewidth,height=.9\textheight,keepaspectratio]{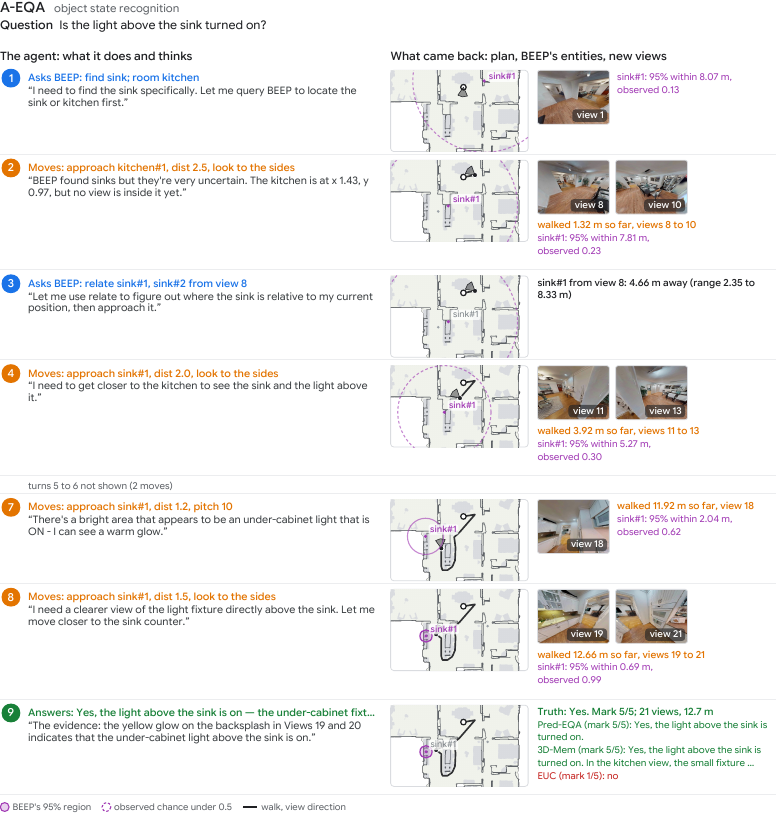}
  \captionsetup{hypcap=false}\captionof{figure}{\textbf{A-EQA: one episode, turn by turn.} \ours's first reply lists two sinks in a kitchen that no view shows yet, with \texttt{sink\#1} at observed chance $0.13$ and a $95\%$ region of $8.1$\,m (dashed in the plan). The agent notes the high uncertainty, walks toward the kitchen, and approaches \texttt{sink\#1}, shrinking \ours's region to $0.69$\,m at observed chance $0.99$. The agent looks at the light above it and answers yes (truth yes, $21$ views, $12.7$\,m). One of the three baselines answers wrongly.}
  \label{fig:trace_aeqa}
\end{minipage}
\end{center}

\begin{center}
\begin{minipage}{\linewidth}\centering
  \includegraphics[width=\linewidth,height=.9\textheight,keepaspectratio]{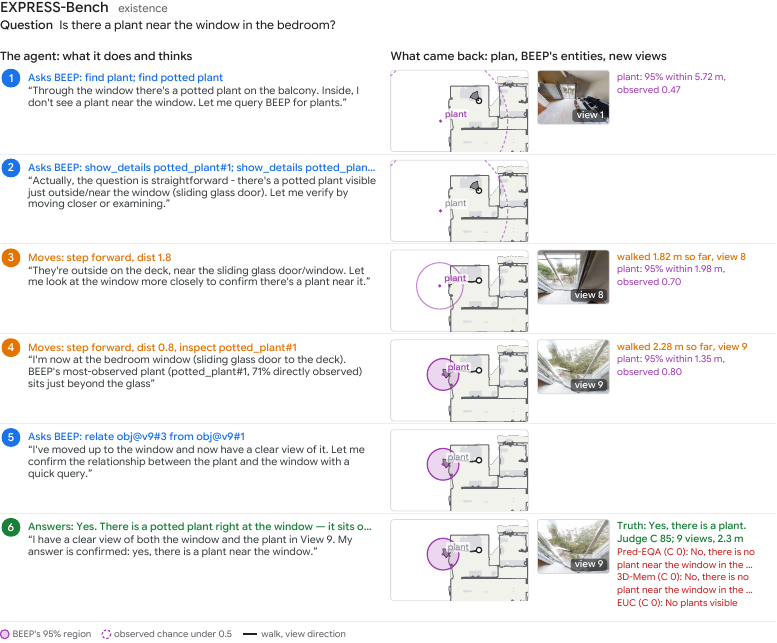}
  \captionsetup{hypcap=false}\captionof{figure}{\textbf{EXPRESS-Bench: one episode, turn by turn.} \ours's first reply lists \texttt{plant\#1} with observed chance $0.47$ and a $95\%$ region of $5.7$\,m (dashed in the plan). The agent sees a potted plant on the deck, walks to the bedroom window, and \ours's region shrinks to $1.35$\,m with observed chance $0.80$. The agent answers yes from view $9$ ($C = 85$, $9$ views, $2.3$\,m), while all three baselines answer no.}
  \label{fig:trace_express}
\end{minipage}
\end{center}

\begin{center}
\begin{minipage}{\linewidth}\centering
  \includegraphics[width=\linewidth,height=.9\textheight,keepaspectratio]{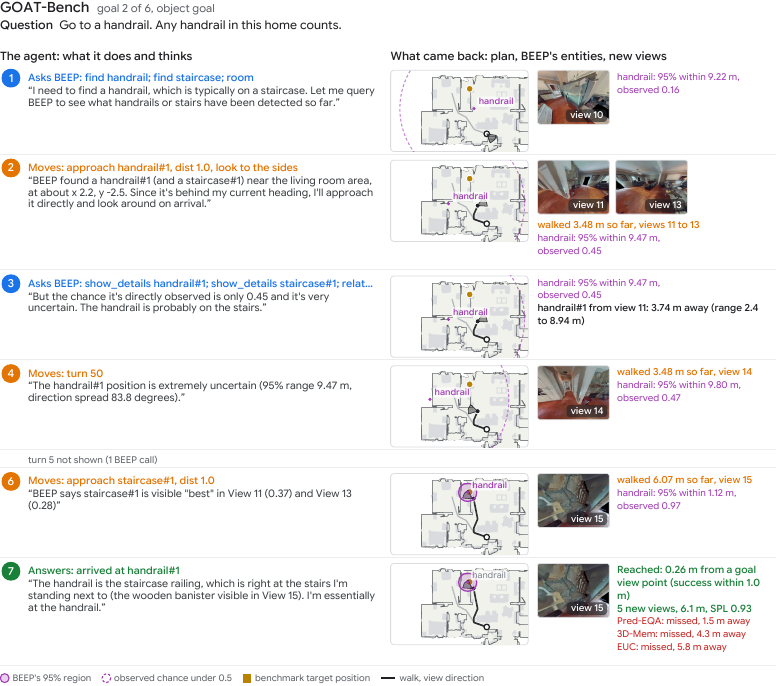}
  \captionsetup{hypcap=false}\captionof{figure}{\textbf{GOAT-Bench: one episode, turn by turn.} Goal $2$ of $6$: go to any handrail. \ours's first reply lists \texttt{handrail\#1} with observed chance $0.16$ and a $95\%$ region of $9.2$\,m (dashed in the plan). The agent notes its uncertain position and walks toward the stairs, shrinking \ours's region to $1.1$\,m at observed chance $0.97$. The agent stops $0.26$\,m from a handrail viewpoint after $5$ new views and $6.1$\,m, while all three baselines miss the goal.}
  \label{fig:trace_goat}
\end{minipage}
\end{center}

\begin{center}
\begin{minipage}{\linewidth}\centering
  \includegraphics[width=\linewidth,height=.9\textheight,keepaspectratio]{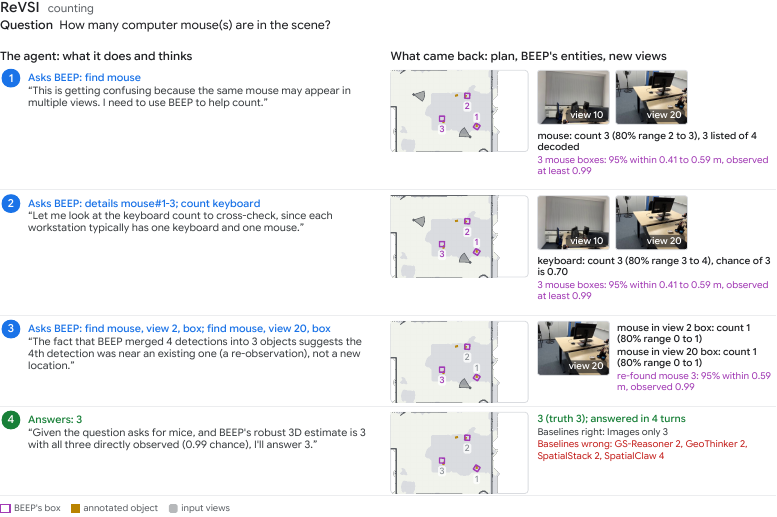}
  \captionsetup{hypcap=false}\captionof{figure}{\textbf{ReVSI: one episode, turn by turn.} Counting computer mice from $32$ unposed views. \ours lists $3$ mouse boxes out of $4$ decoded and counts $3$ ($80\%$ range $2$ to $3$). The agent checks the keyboard count ($3$, $80\%$ range $3$ to $4$) and two region queries confirming the third mouse, then answers $3$ (truth $3$). Baselines: GS-Reasoner $2$, GeoThinker $2$, SpatialStack $2$, Images only $3$, SpatialClaw $4$.}
  \label{fig:trace_revsi}
\end{minipage}
\end{center}

\begin{center}
\begin{minipage}{\linewidth}\centering
  \includegraphics[width=\linewidth,height=.9\textheight,keepaspectratio]{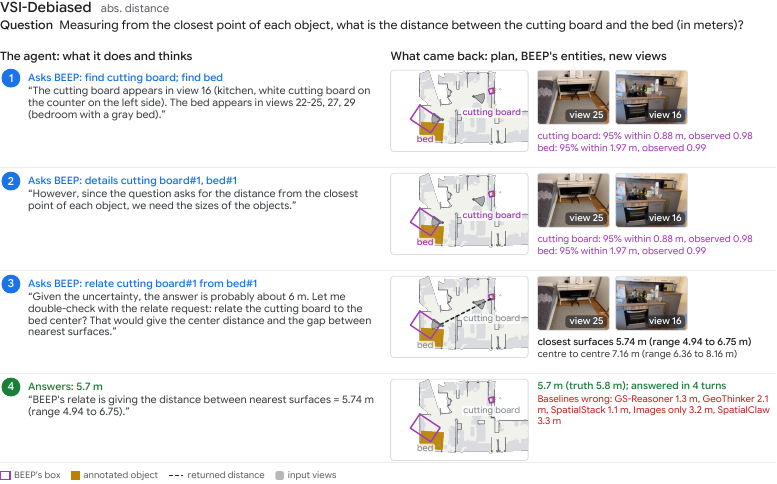}
  \captionsetup{hypcap=false}\captionof{figure}{\textbf{VSI-Debiased: one episode, turn by turn.} Distance between a cutting board and a bed from $32$ unposed views. \ours places both objects (the bed with a $95\%$ radius of $1.97$\,m) and \texttt{relate} returns a closest-surface gap of $5.74$\,m (range $4.94$ to $6.75$\,m). The agent answers $5.7$\,m (truth $5.8$\,m). Baselines: GS-Reasoner $1.3$\,m, GeoThinker $2.1$\,m, SpatialStack $1.1$\,m, Images only $3.2$\,m, SpatialClaw $3.3$\,m.}
  \label{fig:trace_vsideb}
\end{minipage}
\end{center}

\begin{center}
\begin{minipage}{\linewidth}\centering
  \includegraphics[width=\linewidth,height=.9\textheight,keepaspectratio]{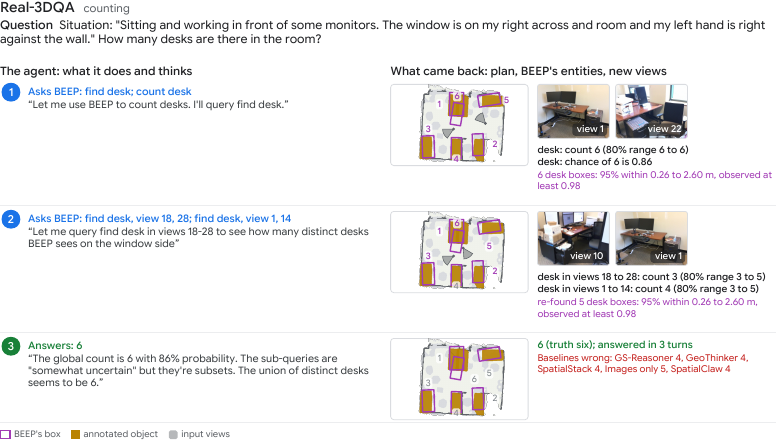}
  \captionsetup{hypcap=false}\captionof{figure}{\textbf{Real-3DQA: one episode, turn by turn.} Counting desks in an office from $32$ unposed views. \ours returns $6$ desk boxes and count $6$ ($80\%$ range $6$ to $6$, probability $0.86$). Two view-subset queries return $3$ and $4$ ($80\%$ ranges $3$ to $5$), and the agent keeps the whole-scene count and answers $6$ (truth $6$). Baselines: GS-Reasoner $4$, GeoThinker $4$, SpatialStack $4$, Images only $5$, SpatialClaw $4$.}
  \label{fig:trace_real3dqa}
\end{minipage}
\end{center}

\begin{center}
\begin{minipage}{\linewidth}\centering
  \includegraphics[width=\linewidth,height=.9\textheight,keepaspectratio]{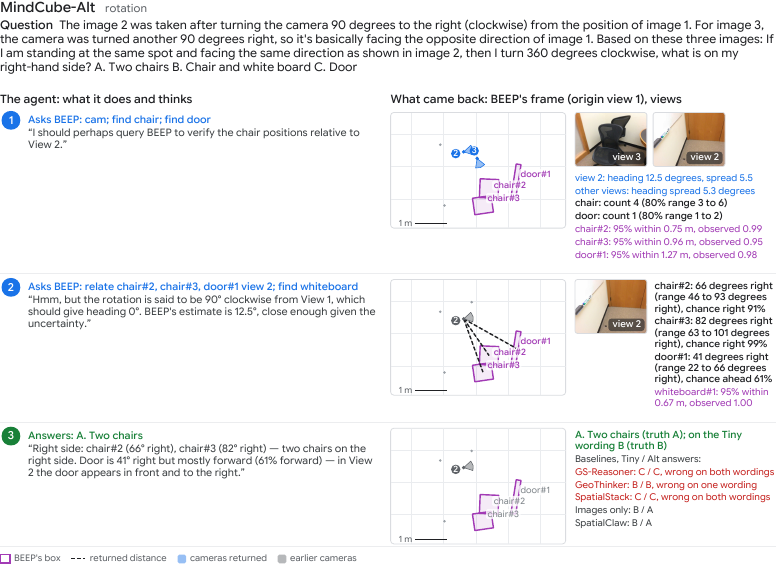}
  \captionsetup{hypcap=false}\captionof{figure}{\textbf{MindCube-Alt: one episode, turn by turn.} The agent queries cameras, chairs, and doors, reads view $2$'s heading as $12.5^\circ$ (spread $5.5^\circ$), and calls \texttt{relate} from view $2$: the chairs lie $66^\circ$ and $82^\circ$ to its right outside the frame, and the door $41^\circ$ to its right ($61\%$ ahead). It answers two chairs, right on both Tiny and Alt wordings, while three of five baselines miss at least one wording.}
  \label{fig:trace_mindcube}
\end{minipage}
\end{center}

\begin{center}
\begin{minipage}{\linewidth}\centering
  \includegraphics[width=\linewidth,height=.9\textheight,keepaspectratio]{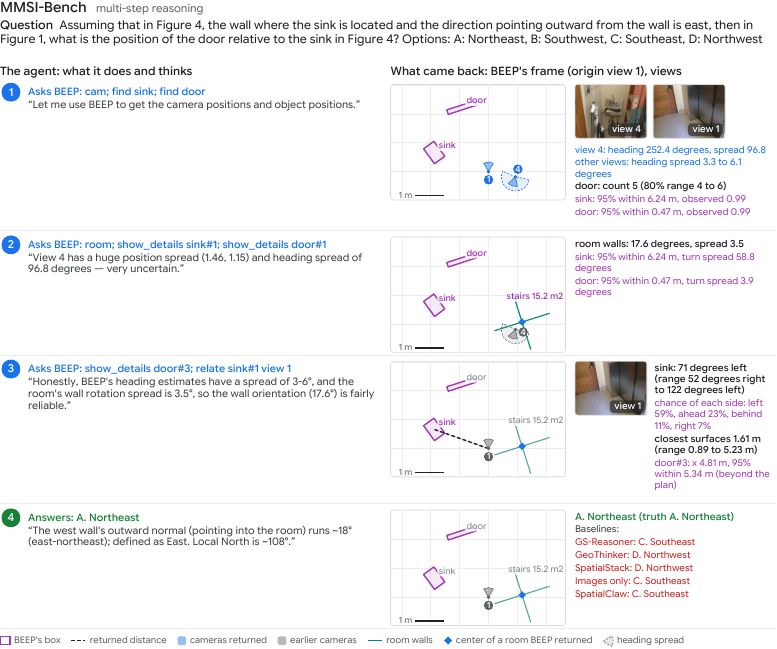}
  \captionsetup{hypcap=false}\captionof{figure}{\textbf{MMSI-Bench: one episode, turn by turn.} The agent queries cameras, sink, and doors, notices that view $4$ (showing the sink) has a wide heading spread of $96.8^\circ$, and instead uses the room's wall orientation ($17.6^\circ$, spread $3.5^\circ$) as the reference frame. It reads the door's direction from the sink in that frame and answers northeast (correct, while all five baselines are wrong).}
  \label{fig:trace_mmsi}
\end{minipage}
\end{center}

\begin{center}
\begin{minipage}{\linewidth}\centering
  \includegraphics[width=\linewidth,height=.9\textheight,keepaspectratio]{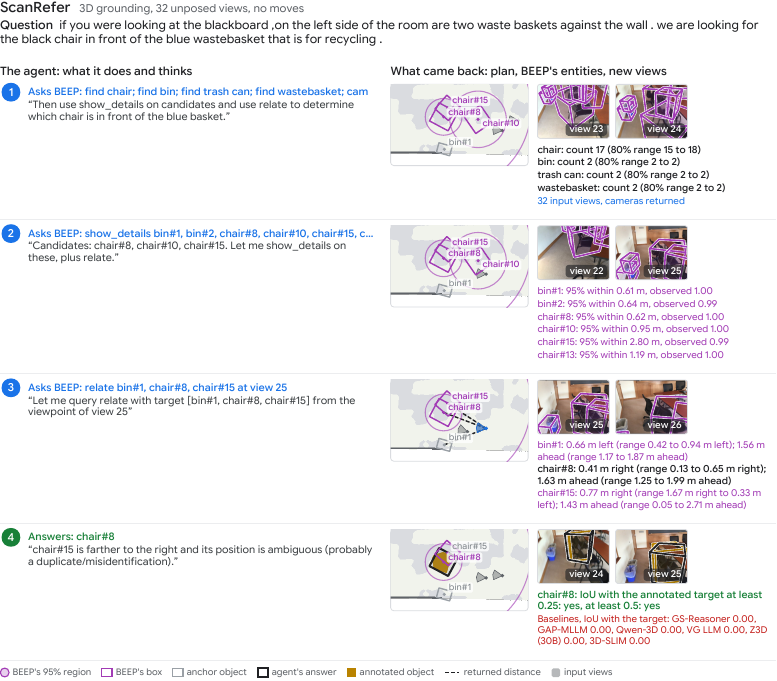}
  \captionsetup{hypcap=false}\captionof{figure}{\textbf{ScanRefer: one episode, turn by turn.} The agent queries chairs ($17$ listed) and bins, then checks the blue bin and two candidate chairs from view $25$. \texttt{chair\#8} lies $1.63$\,m ahead (range $1.25$ to $1.99$\,m), whereas \texttt{chair\#15} has a wide range ($0.05$ to $2.71$\,m). Selecting \texttt{chair\#8} passes IoU $0.25$ and $0.5$, while all six baselines score IoU $0.00$.}
  \label{fig:trace_scanrefer}
\end{minipage}
\end{center}

\begin{center}
\begin{minipage}{\linewidth}\centering
  \includegraphics[width=\linewidth,height=.9\textheight,keepaspectratio]{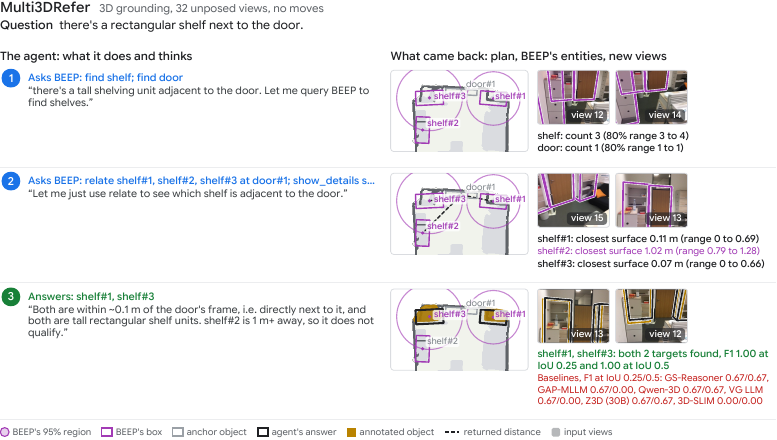}
  \captionsetup{hypcap=false}\captionof{figure}{\textbf{Multi3DRefer: one episode, turn by turn.} \ours counts $3$ shelves and one door, and \texttt{relate} calls from the door give closest-surface gaps of $0.11$, $1.02$, and $0.07$\,m for \texttt{shelf\#1}, \texttt{shelf\#2}, and \texttt{shelf\#3}. The agent returns the two shelves beside the door (F1 $1.00$ at IoU $0.25$ and $0.5$), while every baseline returns a single box (F1 $0.00$ to $0.67$ at IoU $0.25$).}
  \label{fig:trace_multi3drefer}
\end{minipage}
\end{center}

\subsection{Active QA and Navigation}\label{sec:qual_active}

\begin{center}
\begin{minipage}{\linewidth}\centering
  \includegraphics[width=\linewidth]{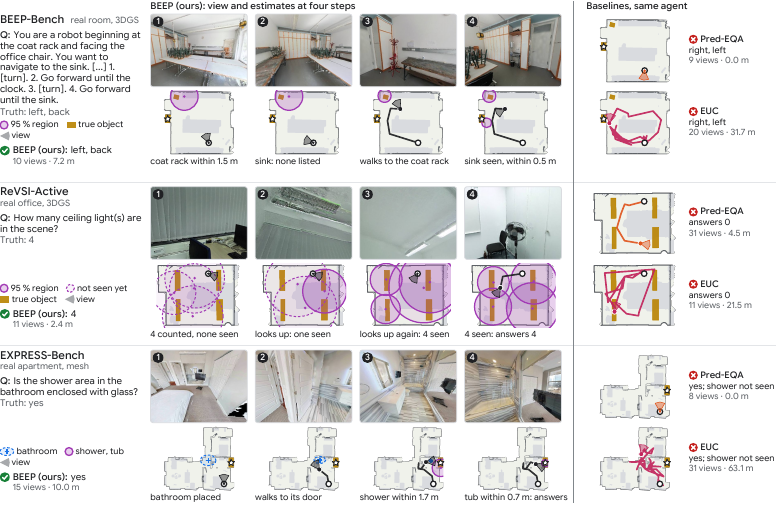}
  \captionsetup{hypcap=false}\captionof{figure}{\textbf{Four-stage active QA progression.} Each row shows four stages of one episode, with plans marking the camera path, view direction, and predicted $95\%$ position regions.}
  \label{fig:qual_more}
\end{minipage}
\end{center}
\noindent Figure~\ref{fig:qual_more} illustrates three active behaviors driven by \ours's beliefs. In \textbf{route planning} (top), the agent approaches a localized coat rack to resolve an initially unseen sink and answers correctly while Pred-EQA guesses from the start and EUC wanders. In \textbf{counting} (middle), \ours predicts four unobserved ceiling lights ($80\%$ range $2$--$5$) and prompts the agent to tilt upward to verify all four visually while both baselines answer $0$. In \textbf{visual verification} (bottom), \ours locates an unvisited bathroom so the agent walks in to confirm the shower and bathtub in the answer view, whereas both baselines answer without the target in view and score $0$.

\begin{center}
\begin{minipage}{\linewidth}\centering
  \includegraphics[width=\linewidth]{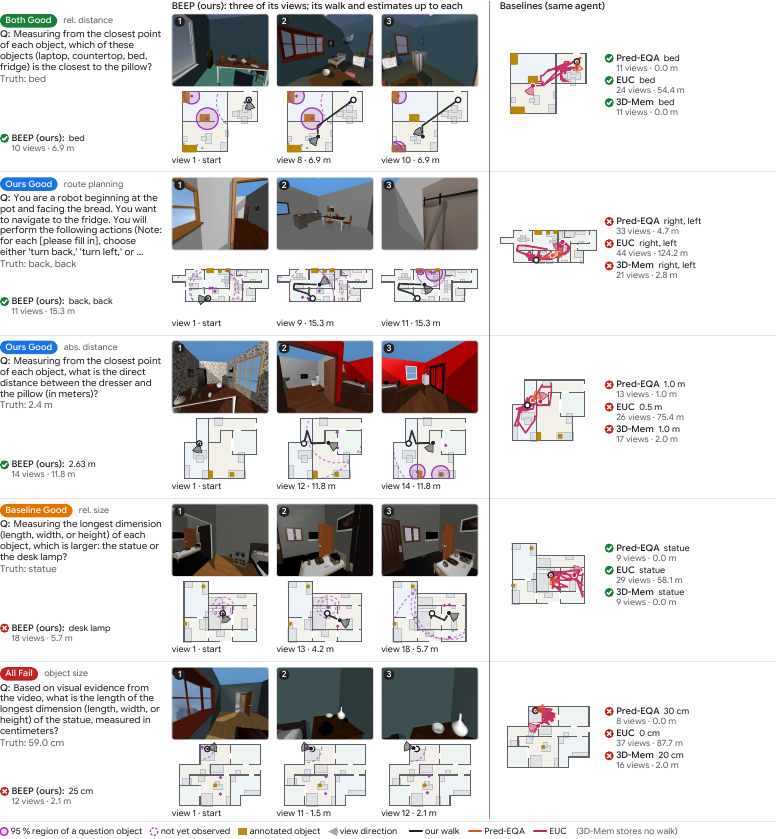}
  \captionsetup{hypcap=false}\captionof{figure}{\textbf{\bench (Sim): five examples by outcome.} Each row shows the question, three views of our agent (first, midpoint of walked distance, and last), and baseline comparisons. Each plan marks the walk up to that view, view direction, annotated objects, and \ours $95\%$ regions (dashed while unobserved). Right plan shows Pred-EQA and EUC walks.}
  \label{fig:qual_ext_beep_sim}
\end{minipage}
\end{center}
\begin{center}
\begin{minipage}{\linewidth}\centering
  \includegraphics[width=\linewidth]{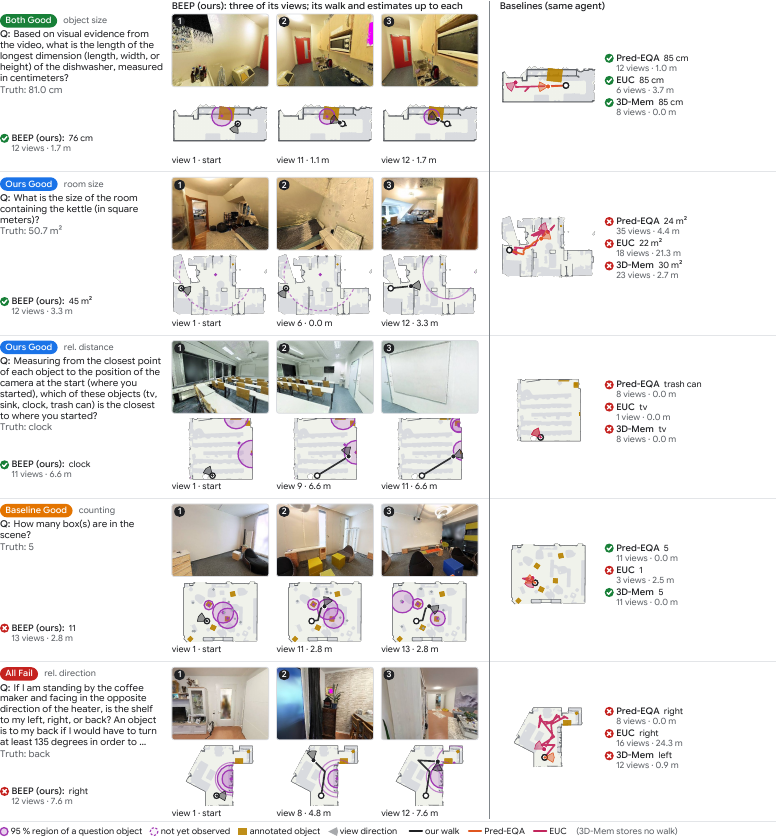}
  \captionsetup{hypcap=false}\captionof{figure}{\textbf{\bench (3DGS): five examples by outcome.} Layout follows Fig.~\ref{fig:qual_ext_beep_sim} on 3DGS reconstructions of ScanNet++ scenes.}
  \label{fig:qual_ext_beep_3dgs}
\end{minipage}
\end{center}
\begin{center}
\begin{minipage}{\linewidth}\centering
  \includegraphics[width=\linewidth]{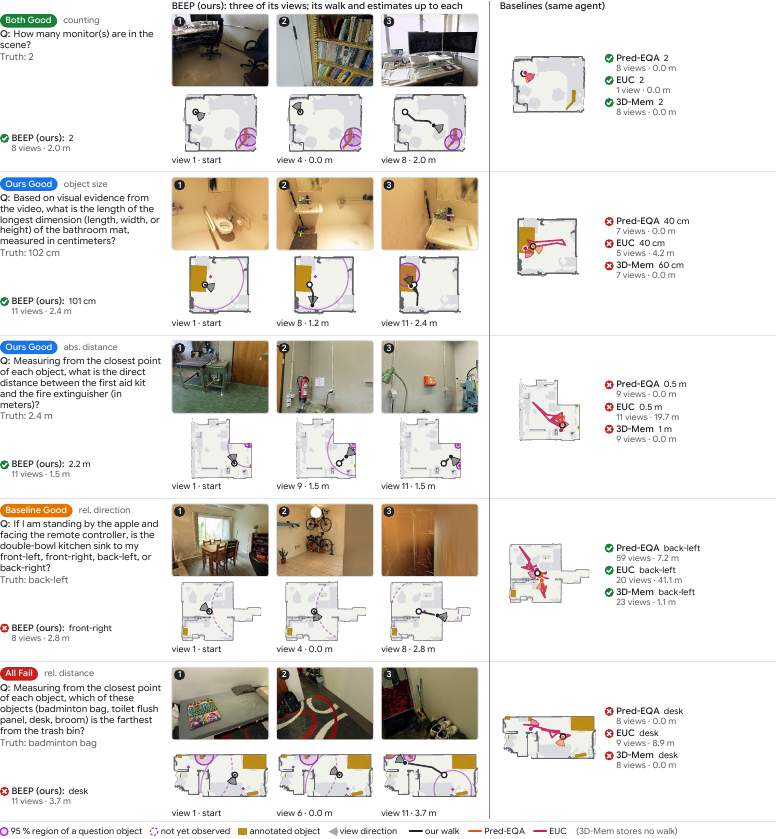}
  \captionsetup{hypcap=false}\captionof{figure}{\textbf{ReVSI-Active: five examples by outcome.} Layout follows Fig.~\ref{fig:qual_ext_beep_sim} on 3DGS reconstructions of ScanNet++ scenes.}
  \label{fig:qual_ext_revsi_active}
\end{minipage}
\end{center}
\begin{center}
\begin{minipage}{\linewidth}\centering
  \includegraphics[width=\linewidth]{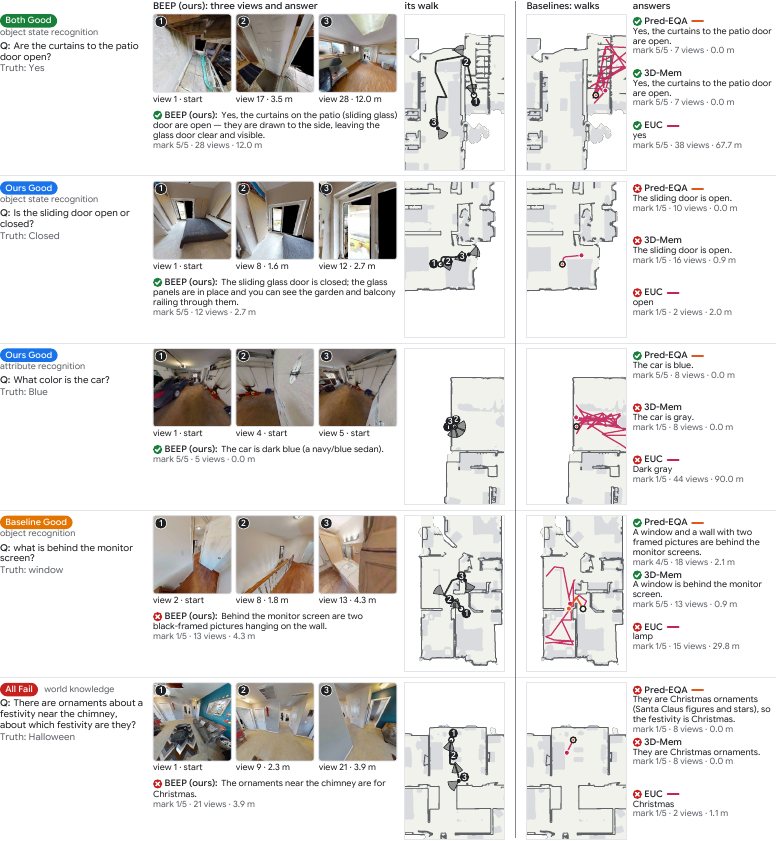}
  \captionsetup{hypcap=false}\captionof{figure}{\textbf{A-EQA: five examples by outcome.} Each row shows the question and reference answer, three agent views with distance walked, our answer, and the floor plan from start (white dot) with numbered view wedges. Right of the rule: Pred-EQA (orange) and EUC (crimson) walks with each baseline's answer, judge mark out of $5$, view count, and path length.}
  \label{fig:qual_ext_aeqa}
\end{minipage}
\end{center}
\begin{center}
\begin{minipage}{\linewidth}\centering
  \includegraphics[width=\linewidth]{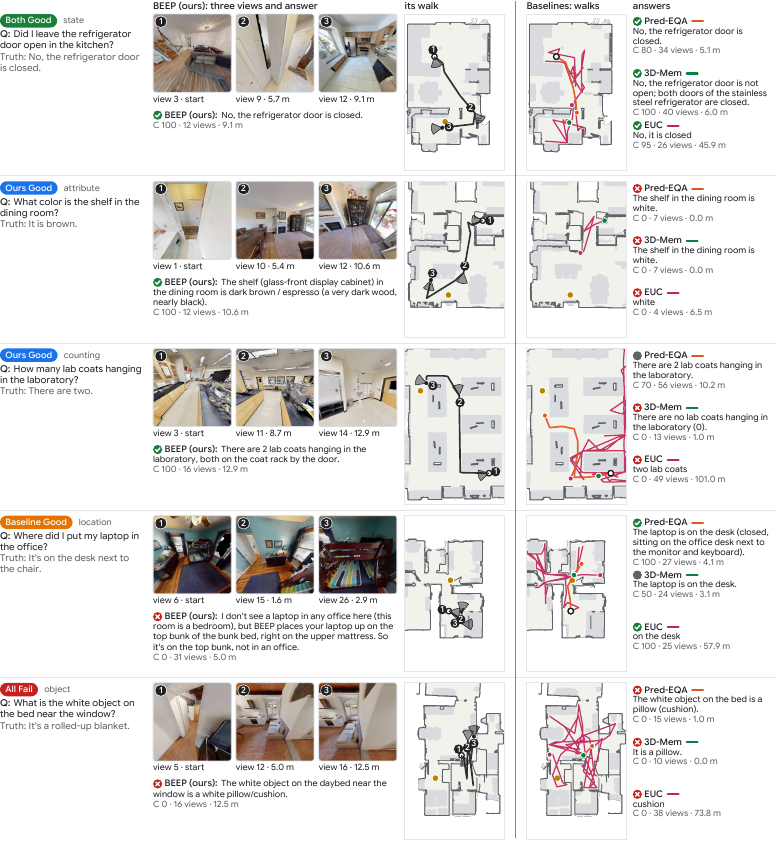}
  \captionsetup{hypcap=false}\captionof{figure}{\textbf{EXPRESS-Bench: five examples by outcome.} Layout follows Fig.~\ref{fig:qual_ext_aeqa}, with the third view showing the answer view, the benchmark target marked in gold, and 3D-Mem's final position in green. Right of the rule: each baseline's answer, grounded score $C$, view count, and path length (gray dot marks partial credit).}
  \label{fig:qual_ext_express}
\end{minipage}
\end{center}
\begin{center}
\begin{minipage}{\linewidth}\centering
  \includegraphics[width=\linewidth]{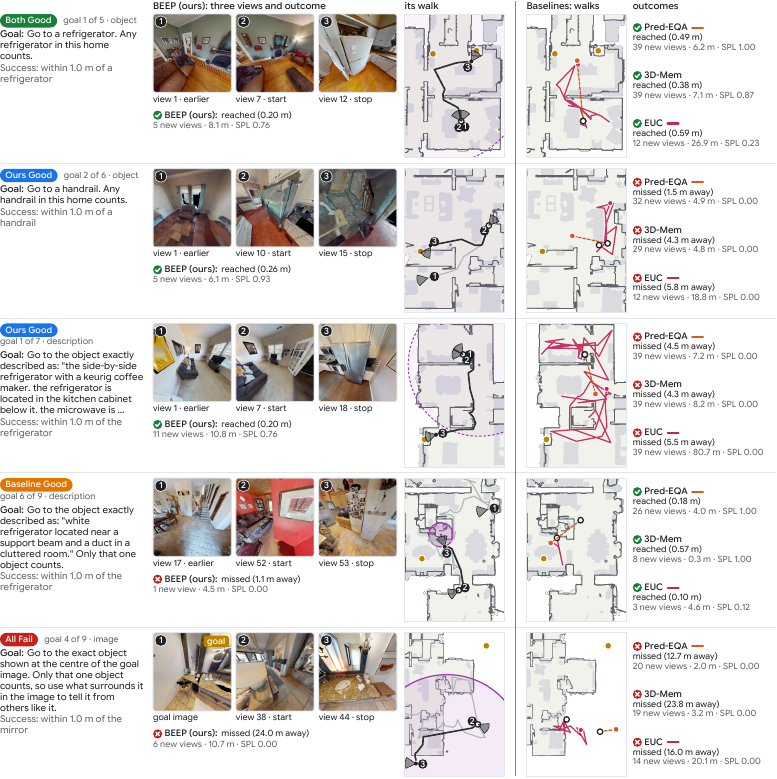}
  \captionsetup{hypcap=false}\captionof{figure}{\textbf{GOAT-Bench: five examples by outcome.} Each row shows one goal: goal image (or earlier view), goal start view, and stop view. The plan shows earlier-goal walks (gray), current-goal walk (black), goal objects (gold), and \ours's initial $95\%$ region for the target (purple, dashed if unobserved). Right of the rule: EUC steps (crimson) and Pred-EQA start-to-stop (orange dashed), with navmesh distance to the nearest goal viewpoint in parentheses. Baseline goal-1 view counts include their initial start-pose views (Sec.~\ref{sec:supp_active_metrics}).}
  \label{fig:qual_ext_goat}
\end{minipage}
\end{center}

\subsection{Passive QA}\label{sec:qual_passive}

\begin{center}
\begin{minipage}{\linewidth}\centering
  \includegraphics[width=\linewidth]{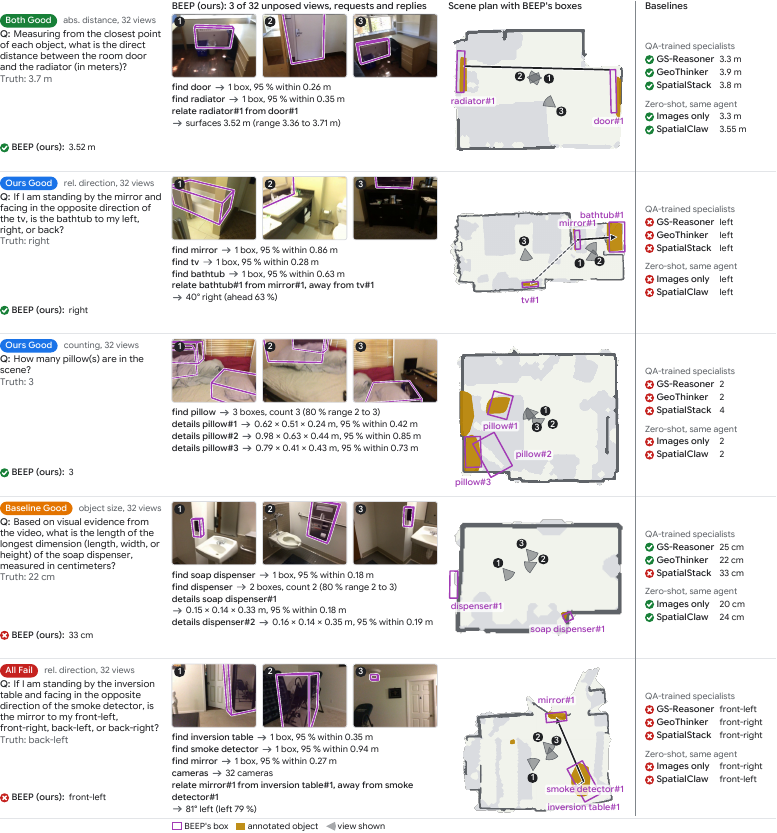}
  \captionsetup{hypcap=false}\captionof{figure}{\textbf{ReVSI from $32$ unposed RGB views: five examples by outcome.} Each row shows the question, three input views with \ours boxes (purple), agent requests and \ours replies, the floor plan with \ours boxes over annotated objects (gold), and baseline answers (check: correct, cross: wrong).}
  \label{fig:qual_ext_revsi}
\end{minipage}
\end{center}
\begin{center}
\begin{minipage}{\linewidth}\centering
  \includegraphics[width=\linewidth]{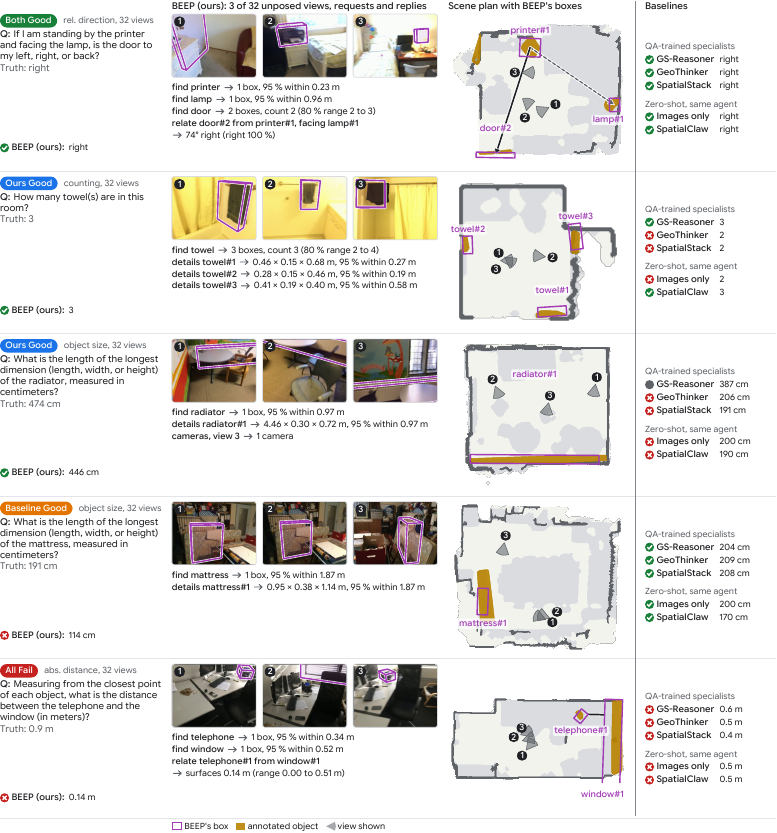}
  \captionsetup{hypcap=false}\captionof{figure}{\textbf{VSI-Debiased from $32$ unposed RGB views: five examples by outcome.} Layout follows Fig.~\ref{fig:qual_ext_revsi}, with annotated queried objects in gold and a gray dot denoting partial numeric credit.}
  \label{fig:qual_ext_vsideb}
\end{minipage}
\end{center}
\begin{center}
\begin{minipage}{\linewidth}\centering
  \includegraphics[width=\linewidth]{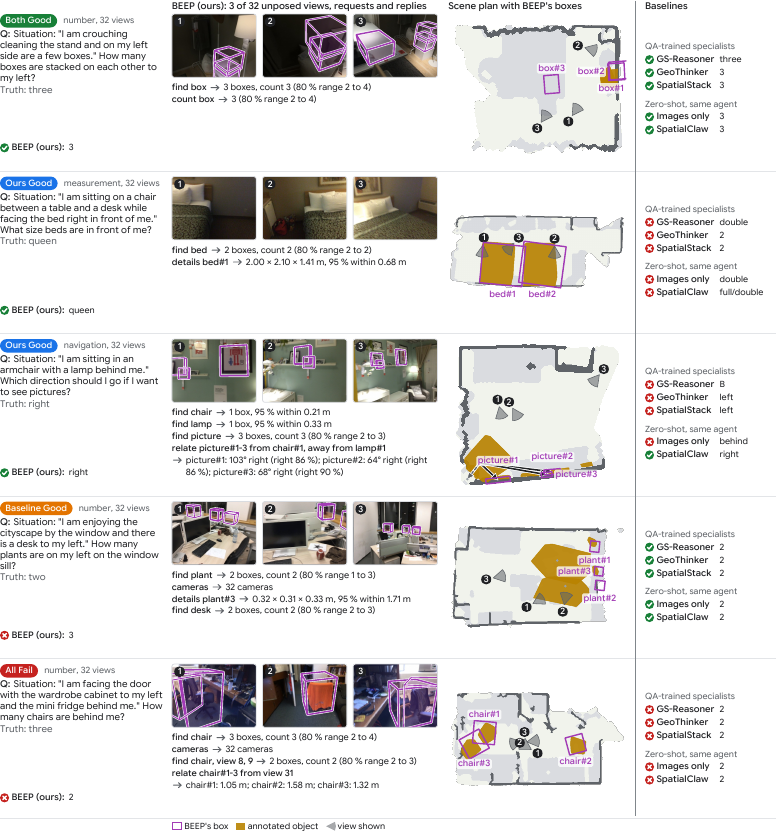}
  \captionsetup{hypcap=false}\captionof{figure}{\textbf{Real-3DQA from $32$ unposed RGB views: five examples by outcome.} Layout follows Fig.~\ref{fig:qual_ext_revsi}, with annotated queried objects in gold.}
  \label{fig:qual_ext_real3dqa}
\end{minipage}
\end{center}
\begin{center}
\begin{minipage}{\linewidth}\centering
  \includegraphics[width=\linewidth]{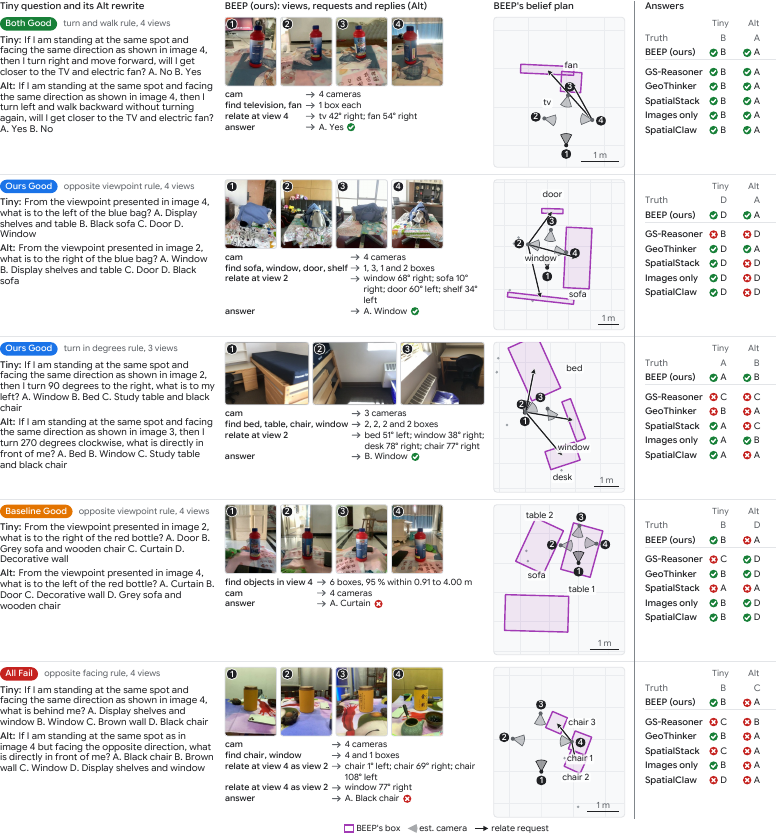}
  \captionsetup{hypcap=false}\captionof{figure}{\textbf{MindCube-Tiny and MindCube-Alt: five examples by outcome.} Each row pairs a MindCube-Alt rewrite with its MindCube-Tiny original on identical unposed views (shared preamble omitted), showing agent requests, \ours replies, a top-down plan of predicted cameras and boxes in view~1's metric frame, and every method's choice under both wordings.}
  \label{fig:qual_ext_mindcube}
\end{minipage}
\end{center}
\begin{center}
\begin{minipage}{\linewidth}\centering
  \includegraphics[width=\linewidth]{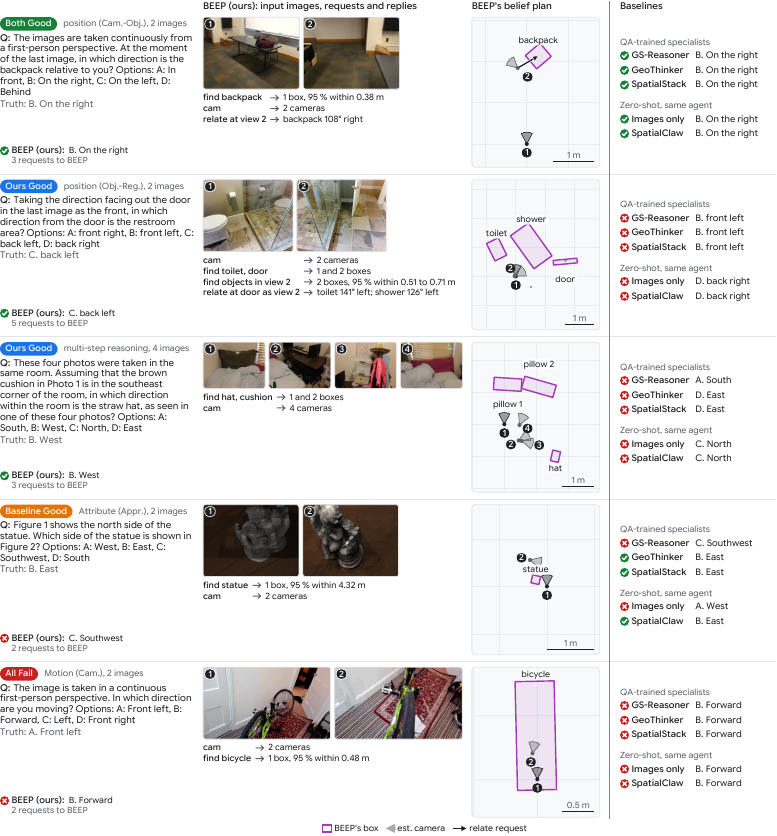}
  \captionsetup{hypcap=false}\captionof{figure}{\textbf{MMSI-Bench: five examples by outcome.} Each row shows the question and options, unposed input images, agent requests and \ours replies, a top-down plan of predicted cameras and boxes in view~1's metric frame, and baseline answers.}
  \label{fig:qual_ext_mmsi}
\end{minipage}
\end{center}

\subsection{3D Grounding}\label{sec:qual_ground}

\begin{center}
\begin{minipage}{\linewidth}\centering
  \includegraphics[width=\linewidth]{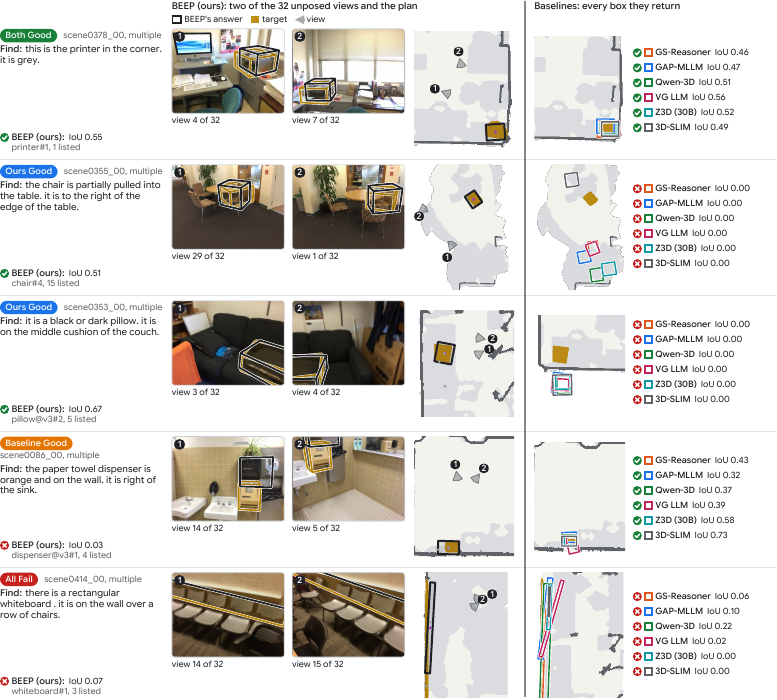}
  \captionsetup{hypcap=false}\captionof{figure}{\textbf{ScanRefer from $32$ unposed RGB views: five examples by outcome.} Each row shows the referring expression, two views with target (gold) and \ours's selected box (black), the floor plan with other listed candidates (purple) and the answer's $95\%$ region, and the floor plan with all six baselines' boxes (check: IoU $\ge 0.25$).}
  \label{fig:qual_ext_scanrefer}
\end{minipage}
\end{center}
\begin{center}
\begin{minipage}{\linewidth}\centering
  \includegraphics[width=\linewidth]{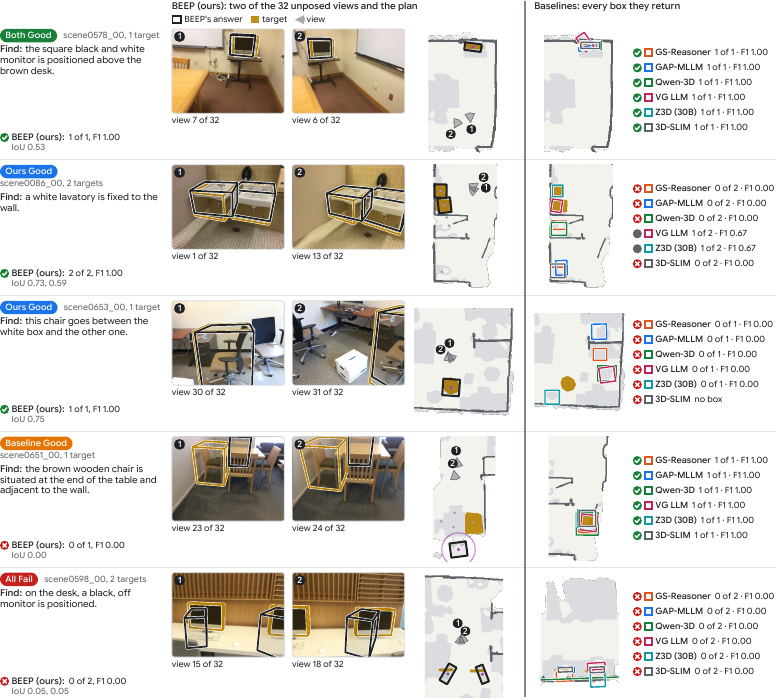}
  \captionsetup{hypcap=false}\captionof{figure}{\textbf{Multi3DRefer from $32$ unposed RGB views: five examples by outcome.} Layout follows Fig.~\ref{fig:qual_ext_scanrefer}, where expressions may refer to multiple objects (check: F1 $= 1$ at IoU $0.25$, cross: F1 $= 0$, gray dot: partial match).}
  \label{fig:qual_ext_multi3drefer}
\end{minipage}
\end{center}
\begin{center}
\begin{minipage}{\linewidth}\centering
  \includegraphics[width=\linewidth]{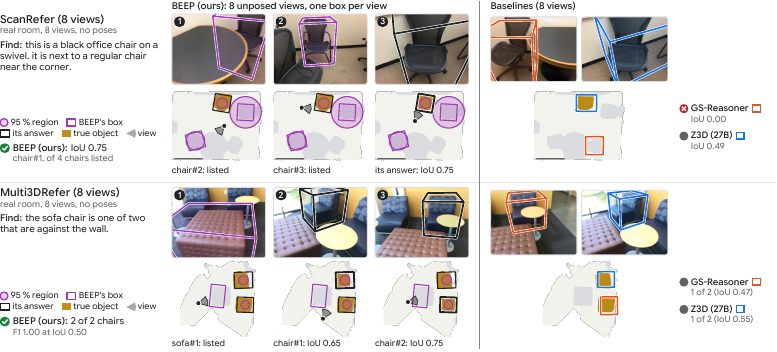}
  \captionsetup{hypcap=false}\captionof{figure}{\textbf{Grounding from $8$ unposed RGB views.} ScanRefer (top) and Multi3DRefer (bottom) from sparse $8$-view inputs without poses or depth, compared with GS-Reasoner and Z3D (Qwen3.8-27B).}
  \label{fig:qual_grounding_8v}
\end{minipage}
\end{center}
\noindent\textbf{Sparse $8$-view grounding (Fig.~\ref{fig:qual_grounding_8v}).} On ScanRefer (top), \ours decodes four chairs directly from eight RGB views and selects the black swivel office chair next to the corner chair (IoU $0.75$), whereas GS-Reasoner places its box on a different chair across the room (IoU $0.00$) and Z3D predicts a looser box (IoU $0.49$). On Multi3DRefer (bottom), for two sofa chairs against the wall, \ours returns both targets tightly (IoU $0.65$ and $0.75$, F1 $1.00$ at IoU $0.50$), while GS-Reasoner (IoU $0.47$) and Z3D (IoU $0.55$) each return only a single box (F1 $0.67$ at IoU $0.25$).

\subsection{Instance Masks from the \tok{seg} Token}\label{sec:qual_seg}
\begin{center}
\begin{minipage}{\linewidth}\centering
  \includegraphics[width=\linewidth]{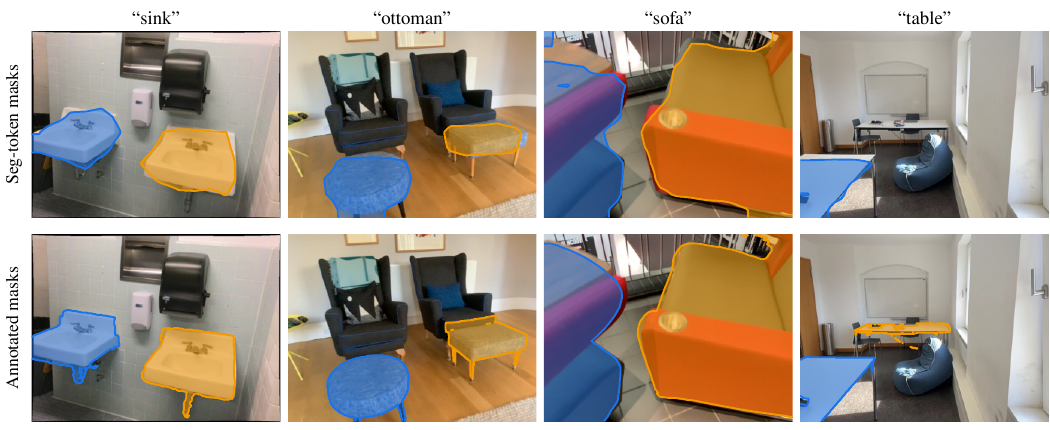}
  \captionsetup{hypcap=false}\captionof{figure}{\textbf{Masks from the \tok{seg} token.} Affinity of each returned entity for four held-out queries by name without input poses, thresholded at $0.5$, with one color per entity.}
  \label{fig:qual_seg}
\end{minipage}
\end{center}
\noindent The \tok{seg} affinity logits $A_{k,n}$ are supervised by instance masks at image-token resolution (Sec.~\ref{sec:app_loss}) and combined with box geometry during point assignment (Sec.~\ref{sec:app_fnc2}). Visualized directly, bilinearly upsampling $A_{k,n}$ from $12 \times 16$ image tokens to pixels and thresholding $\operatorname{sigmoid}(A_{k,n}) \ge 0.5$ segments each returned entity individually (Fig.~\ref{fig:qual_seg}, showing four held-out multi-instance queries). Objects of the same category receive distinct masks (sinks, ottomans, sofas), whereas thin or distant objects that occupy no image token (such as the far table in the last example) receive no mask.

\subsection{Failure Cases}
\label{sec:supp_failures}
Figure~\ref{fig:qual_failures} shows four failure modes across active QA, passive QA and 3D grounding.

\begin{center}
\begin{minipage}{\linewidth}\centering
  \includegraphics[width=\linewidth]{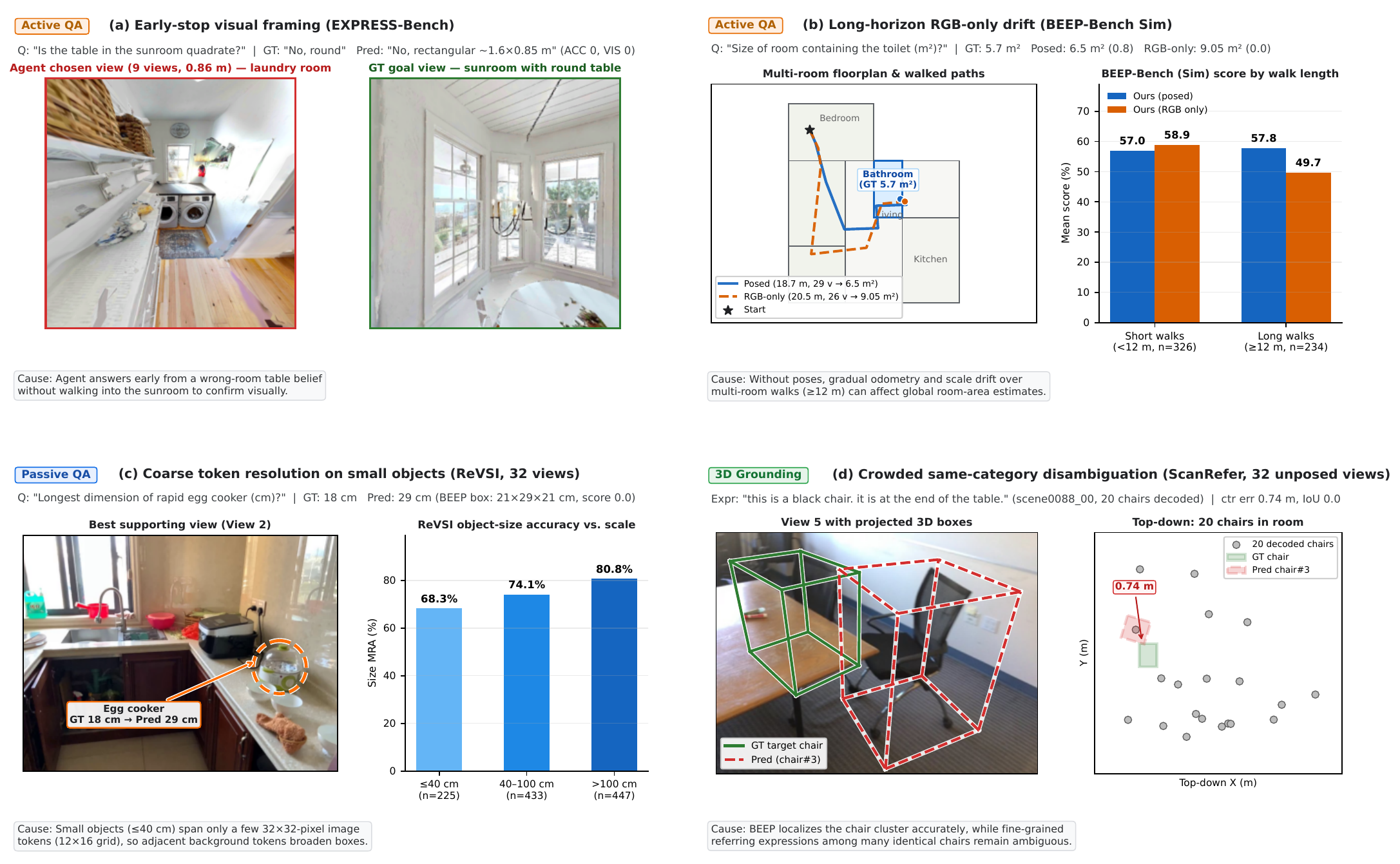}
  \captionsetup{hypcap=false}\captionof{figure}{\textbf{Failure modes across active QA, passive QA and 3D grounding.}
  \textbf{(a) Early-stop visual framing (EXPRESS-Bench):} the agent answers after $9$ views ($0.86$\,m) from the laundry room using a distant table belief without walking into the sunroom to confirm visually.
  \textbf{(b) Long-horizon RGB-only drift (\bench Sim):} over a $20.5$\,m multi-room walk, gradual pose-free drift inflates the bathroom area to $9.05\,\text{m}^2$ vs.\ $6.5\,\text{m}^2$ posed (GT $5.7\,\text{m}^2$).
  \textbf{(c) Coarse token resolution on small objects (ReVSI):} an $18$\,cm countertop egg cooker spans only a few $32\times 32$-pixel image tokens, broadening the refined box to $29$\,cm.
  \textbf{(d) Crowded same-category disambiguation (ScanRefer):} among $20$ decoded chairs, \ours localizes the cluster while the agent selects an adjacent chair $0.74$\,m from the target.}
  \label{fig:qual_failures}
\end{minipage}
\end{center}

\end{document}